\documentclass{article}
\usepackage{iclr2027_conference,times}   %

\usepackage{amsmath,amssymb,amsthm}
\usepackage{booktabs}
\usepackage{array}
\usepackage{graphicx}
\graphicspath{{figures/}}
\usepackage{float}     %
\usepackage{enumitem}
\usepackage{algorithm}
\usepackage{algpseudocode}
\usepackage{hyperref}
\usepackage{xcolor}
\newif\ifrevhl \revhlfalse
\newcommand{\rev}[1]{\ifrevhl{\color{blue}#1}\else#1\fi}
\newcommand{\revb}[1]{\ifrevhl{\color{magenta}#1}\else#1\fi}
\usepackage{url}
\AtBeginDocument{\renewcommand{\headrulewidth}{0pt}}

\newcommand{\Tr}{\operatorname{Tr}}

\newcommand{\leak}{\ell}

\theoremstyle{plain}
\newtheorem{proposition}{Proposition}
\theoremstyle{definition}
\newtheorem{definition}{Definition}

\iclrfinalcopy  %
\title{Which Geometry Predicts Generalization\\ Depends on What You Vary --- Activation or \\Optimizer?}
\author{Halima Akhter$^{1}$, Gangqing Hu$^{1}$, Gianfranco Doretto$^{2}$, Donald A. Adjeroh$^{1}$\\
{\normalfont $^{1}$West Virginia University, USA\quad $^{2}$University of Utah, USA}}

\usepackage{titlesec}

\titlespacing*{\subsection}{0pt}{1.0ex}{0.2ex}
\titlespacing*{\section}{0pt}{1.0ex}{0.2ex}
\AtBeginDocument{%
  \setlength{\abovedisplayskip}{3pt plus 1pt minus 1pt}%
  \setlength{\belowdisplayskip}{3pt plus 1pt minus 1pt}%
  \setlength{\abovedisplayshortskip}{1pt plus 1pt}%
  \setlength{\belowdisplayshortskip}{1pt plus 1pt}%
}
\begin{document}
\maketitle

\begin{abstract}
Recent work introduced R\'enyi sharpness, a reparameterization-invariant measure of
loss-Hessian geometry (Zhang et al., 2026), and reported that it correlates strongly and
consistently with the generalization gap, the difference between training and test accuracy.
That evidence, however, comes from varying the optimizer while the activation function is held
fixed. We invert this setup. We fix the optimizer to stochastic gradient descent (SGD), with a
transfer check under a sharpness-aware optimizer, and vary the activation function across seven
common functions. Across multiple datasets and architectures, we compare weight-space,
input-space, and activation-level measures by their signed Kendall rank correlation with the
activation-induced generalization gap. In this setting, R\'enyi sharpness is weak and changes
sign across architectures and datasets (mean Kendall $\tau$ of \revb{$+0.07$} in our main comparison).
In contrast, the input Jacobian, which measures how sensitive the output is to the input, and a
mechanistically motivated activation-level quantity are positively associated with the gap in
every setting of our main comparison (mean $\tau$ of \revb{$+0.63$ and $+0.82$}). This quantity, the
negative-branch leak, is the mean squared activation slope on negative pre-activations,
$\mathbb{E}_{z<0}[\varphi'(z)^2]$, where $\varphi(\cdot)$ is the activation and $z$ the pre-activation.
A controlled intervention that gates only the negative branch provides causal evidence that the
leak contributes to input sensitivity. Guided by this mechanism, we control the leak in two ways.
First, we reduce it directly by scaling down the activation's negative branch, with no added loss
term. This improves clean accuracy \rev{most for the high-leak activations} in our main setting, by up to $2.45$
points, and by up to $10.85$ points on a wide residual network (WRN-28-10). Second, we add a leak penalty
to the training loss, together with the established input-Jacobian penalty (Hoffman et al., 2019).
The leak term mainly affects clean accuracy, while the input-Jacobian term drives corruption
robustness. Which geometry predicts generalization depends on the axis along which models vary.
\end{abstract}

\section{Introduction}
\label{sec:intro}
Overparameterized deep networks generalize far better than classical theory predicts, and a large body
of work attributes this to the \emph{geometry} of the loss landscape at the solution, in particular to
the flatness of the minimum: flatter minima tend to generalize better~\citep{hochreiter1997flat,
keskar2017large}. This idea is now operational in sharpness-aware optimizers that steer optimization toward flat regions
and improve test accuracy: \emph{Sharpness-Aware Minimization for Efficiently Improving Generalization}
(SAM)~\citep{foret2021sharpness}, its scale-invariant variant \emph{ASAM: Adaptive Sharpness-Aware
Minimization for Scale-Invariant Learning of Deep Neural Networks} (ASAM)~\citep{kwon2021asam}, and
\emph{R\'enyi Sharpness: A Novel Sharpness That Strongly Correlates with Generalization} (RSAM)~\citep{renyi2026}. A known difficulty is that naive sharpness can be inflated or deflated purely by
rescaling the weights, as shown in \emph{Sharp Minima Can Generalize For Deep Nets}~\citep{dinh2017sharp};
this motivated reparameterization-invariant measures such as R\'enyi sharpness~\citep{renyi2026}, although even adaptive
sharpness can correlate weakly with generalization once training settings vary~\citep{andriushchenko2023modern}.

This literature largely studies \emph{weight-space} geometry, and the evidence for R\'enyi sharpness varies the \emph{optimizer} while holding the architecture fixed. The
activation function, an equally basic architectural choice that reshapes the loss landscape and the
input-to-output map, has received far less attention as a lever on generalization geometry. This raises a
natural question that the optimizer-centric view does not answer: if we hold the optimizer fixed and
change only the activation, which geometric quantity, if any, predicts the generalization differences
that may result?

Holding the optimizer fixed (plain SGD in our main experiments) and varying
the activation across seven common activation functions, we find that weight-space R\'enyi sharpness, the measure
proposed by \citet{renyi2026}, is a \emph{less consistent} predictor of the generalization gap under activation
variation than reported under optimizer variation. In its place, an \emph{activation-level} quantity tracks the activation-induced differences. We call it
the negative-branch leak: the mean squared activation slope on negative pre-activations. Intuitively, it
measures how much input variation the activation's negative side still passes through; it is zero for the
rectified linear unit (ReLU). A controlled intervention shows that reducing the leak
reduces input sensitivity, most clearly for the higher-leak activations.
Which geometry predicts generalization, then, depends on what one varies, the optimizer or the activation. The leak mechanism can be controlled in two ways. First, the leak is a property of the activation, so we
can reduce it \emph{directly} by scaling down the negative branch of a standard activation. This adds no loss
term. With the optimizer fixed, it can improve clean accuracy across activations, architectures, and
datasets, \rev{with the largest gains for the activations with the largest leak}. Second, keeping the
activation fixed, we can penalize the leak \emph{during training} through an enriched objective (cross-entropy plus a leak
penalty and an input-Jacobian penalty) whose two penalty terms play distinct roles: the leak term mainly
affects clean accuracy while the input-Jacobian term is the primary lever on robustness to common corruptions.

We answer this question along a causal ladder that forms the backbone of this work. First, at the level of
\emph{measurement}, we correlate each geometric quantity with the generalization gap across activations and
find that R\'enyi sharpness, which is reliable under optimizer variation~\citep{renyi2026}, is no longer reliable
here, while an activation-level quantity is (\S\ref{sec:kendall}). Second, at the level of a \emph{controlled intervention}, we
change only the negative branch of the activation (Eq.~\eqref{eq:gate}); the positive branch is unchanged up
to the common output standardization of Appendix~\ref{app:standardization}. This provides causal evidence
that the leak raises input sensitivity (\S\ref{sec:mechanism}). The same intervention is a penalty-free way to
reduce the leak and improve clean accuracy (\S\ref{sec:leakcontrol}). Third, at the level of a \emph{training intervention}, we place the leak, together with the established
input-Jacobian penalty, into the objective and control the same mechanism during optimization, exposing a trade-off between clean
accuracy and corruption robustness (\S\ref{sec:mainresult}--\S\ref{sec:robust}). Each rung tests, and then uses, the same
mechanism, and each builds on the previous one.

\textbf{Contributions.}

  \textbf{1. Axis-dependence of geometric predictors, with a causal mechanism.} With the optimizer fixed
  and the activation varied, R\'enyi sharpness is a less consistent predictor of the generalization gap than
  reported under optimizer variation~\citep{renyi2026}, whereas the activation-level negative-branch leak $\mathbb E_{z<0}[\varphi'(z)^2]$ (Def.~\ref{def:leak})
  tracks the activation-induced differences (Figure~\ref{fig:kendall}); a controlled gating intervention (the gate of Eq.~\eqref{eq:gate})
  that alters only the negative branch provides causal evidence that the leak raises input sensitivity
  (\S\ref{sec:mechanism}). We keep this first-derivative leak distinct from the activation's second
  derivative $\varphi''$, which enters the Hessian through a separate channel (\S\ref{sec:geometry}).

  \textbf{2. Reducing the negative-branch leak is a penalty-free architectural design lever.} With the optimizer
  fixed, scaling down an excessive negative-branch leak of a standard activation can improve clean accuracy
  across multiple activations, architectures, and datasets, without introducing an additional loss term or
  optimization objective (no change to the standard training procedure). \rev{The gain grows with the activation's leak,
  and a small validation-selected leak performs like the closed branch ($a{=}0$).} This is a design rule on the leak
  coefficient $a$ (the negative-branch scale), not a new activation (\S\ref{sec:leakcontrol}).

  \textbf{3. Mechanism-derived training objective.} Keeping the activation fixed, we introduce a leak
  penalty derived from the negative-branch mechanism and evaluate it alone, an established input-Jacobian
  penalty (\emph{Robust Learning with Jacobian Regularization}; \citealp{hoffman2019robust}) alone, and
  their combination. In clean-accuracy and corruption-robustness evaluations, these terms play distinct roles: the leak term
  primarily affects clean accuracy, whereas the input-Jacobian term drives the improvement on common
  corruptions, so the two act on complementary axes and can be combined (\S\ref{sec:method}, \S\ref{sec:robust}).

\subsection{Related Work}
\label{sec:related}
\textbf{Sharpness, flatness, and generalization.} Flat minima have long been linked to better generalization
\citep{hochreiter1997flat,keskar2017large}, an idea now built into sharpness-aware optimizers such as
SAM~\citep{foret2021sharpness} and its scale-invariant variant ASAM~\citep{kwon2021asam}. Because scale-sensitive sharpness can be inflated or deflated by reparameterization
\citep{dinh2017sharp}, recent work seeks reparameterization-invariant measures such as R\'enyi
sharpness \citep{renyi2026}, whose authors also propose the RSAM optimizer. We take R\'enyi sharpness as our
reference weight-space measure, and note that the evidence for it \citep{renyi2026} varies the \emph{optimizer}
while holding the architecture fixed.

\textbf{Activation functions and landscape geometry.} A separate line studies the activation function, whose
negative branch distinguishes ReLU from relatives with a non-zero negative branch
\citep{clevert2016elu,hendrycks2016gaussian,ramachandran2018swish,misra2020mish} and which recent work
continues to tune explicitly \citep{guo2024leaky,liu2025tunable}. The closest prior study of
activation-induced landscape geometry, \citet{bosman2023activation}, is limited to three activations in small
feed-forward networks.

\textbf{Input-space sensitivity and Jacobian regularization.} A third line characterizes generalization
through the input-to-output map, where a smaller input-Jacobian norm is associated with better generalization
\citep{novak2018sensitivity,sokolic2017robust} and is penalized during training as established prior art
\citep{hoffman2019robust,varga2017gradient}; we adopt this Jacobian penalty unchanged and do not claim it as
novel.

\textbf{This work.} Our setting differs from all three lines: we hold the optimizer fixed, vary the activation
across modern networks, and ask which geometric quantity tracks the resulting generalization differences, then
connect the negative-branch first derivative to input sensitivity as a quantity that can be controlled architecturally or penalized during training.
Appendix~\ref{app:relwork} expands each of these three lines of work in detail.

\section{Problem Setup and Measures}
\label{sec:measures}
We train a network $f_\theta$ with the cross-entropy (CE) loss on standard image classification and evaluate a range of geometric measures on the trained models, relating each to the
generalization gap; in the correlation study (\S\ref{sec:kendall}) we vary only the activation. Let $\theta$ denote the network parameters and $\varphi$ its elementwise activation; at
activation layer $l$, $z_l$ is the pre-activation, and $\varphi'$, $\varphi''$ are
the first and second derivatives of $\varphi$, respectively. We write $L_{\mathrm{CE}}(\theta)$ for this training cross-entropy loss, averaged over the training set. Three geometric measures are central to our analysis and defined here in full: the weight-space
R\'enyi sharpness of \citet{renyi2026}, input-space sensitivity via the input Jacobian, and activation-level behavior via the negative-branch leak.
Alongside these three, we evaluate standard weight-space baselines, including the Hessian trace, parameter norm,
Fisher--Rao norm, PAC-Bayes sharpness, and SAM/ASAM sharpness; these auxiliary measures enter the comparison
of Figure~\ref{fig:kendall} and are defined in Appendix~\ref{app:estimators}. All measures use the same trained
models, so the comparison is controlled. These three quantities live at three levels of the network:
weight-space curvature at the parameters $\theta$, input-space sensitivity at the network input $x$, and the
negative-branch leak at the internal pre-activations $z_l$ (which are distinct from the input $x$). A
schematic placing each quantity at its level is in Appendix~\ref{app:background}
(Figure~\ref{fig:geometry}).

\textbf{Hessian and its spectrum.} Let $H=\nabla^2_\theta L_{\mathrm{CE}}$ be the loss Hessian with eigenvalues
$\{\lambda_i\}$, computed on a fixed training subset (Appendix~\ref{app:estimators}). We never form $H$; we probe it with stochastic Lanczos quadrature (SLQ)~\citep{ubaru2017slq}.

\textbf{R\'enyi sharpness (weight space).} \citet{renyi2026} define the R\'enyi entropy of
the (absolute) spectrum and take its negative as the sharpness:
\begin{equation}
\mathcal{H}_\alpha \;=\; \frac{1}{1-\alpha}\,\log\!\frac{\Tr\!\big(|H|^{\alpha}\big)}{\Tr(H)^{\alpha}}
\;=\; \frac{1}{1-\alpha}\,\log\!\frac{\sum_i |\lambda_i|^{\alpha}}{\big(\sum_i \lambda_i\big)^{\alpha}} ,
\qquad \text{R\'enyi sharpness} = -\mathcal{H}_\alpha .
\label{eq:renyi}
\end{equation}
\citet{renyi2026} show that it is invariant to the cosmetic weight rescalings of \citet{dinh2017sharp}, unlike the trace or maximum eigenvalue. We report $\alpha\in\{0.5,1.5\}$ and use the signed trace $\Tr(H)$ in the denominator, following~\citet{renyi2026}\rev{, who find these two orders robust across datasets and models (their Section~4.1 and Appendix~K.4)}.

\textbf{Input Jacobian (input space).} The Frobenius norm of the input-to-output Jacobian,
\begin{equation}
\big\lVert \partial f/\partial x \big\rVert_F ,
\label{eq:jac}
\end{equation}
measured on held-out inputs. Higher values mean the map is more sensitive to input perturbations.

\begin{definition}[Negative-branch leak]
\label{def:leak}
For an activation $\varphi$ (\rev{in the intervention experiments, }the standardized activation of Appendix~\ref{app:standardization}\rev{; in the correlation grid of \S\ref{sec:kendall}, the activation in its standard form}), the \emph{negative-branch leak} is the mean squared activation slope on the
negative branch, layer-balanced across the set $\mathcal{A}$ of activation layers,
\begin{equation}
\leak \;=\; \frac{1}{|\mathcal{A}|}\sum_{l\in\mathcal{A}}\ \mathbb E_{z_l<0}\big[\varphi'(z_l)^2\big] ,
\label{eq:leak}
\end{equation}
where $z_l$ is the pre-activation at layer $l$, and each expectation is over held-out inputs with $z_l<0$.
\end{definition}
For the activations we study, ReLU has $\leak=0$ because its negative branch is flat; every other activation we study retains nonzero negative-branch derivatives and therefore has $\leak>0$. This is a
first-derivative quantity and is distinct from curvature. Appendix~\ref{app:actshapes} plots $\varphi$ and
$\varphi'$ for the seven activations \rev{(Fig.~\ref{fig:appacts})}; their negative-branch derivatives, and hence their leak, differ
substantially, so these are not simply smoothed copies of ReLU.

\textbf{Landscape roughness.} As a non-curvature geometry axis, we quantify the roughness of the
training-loss landscape. We sample the loss along random rays from the solution and compute the generalized
Hurst exponent with multifractal detrended fluctuation analysis \citep{kantelhardt2002mfdfa}; a lower exponent
indicates a rougher landscape (estimation details in Appendix~\ref{app:estimators}).

\textbf{Generalization gap.} We use the last-epoch train-minus-test accuracy,
$\mathrm{gap}=\mathrm{acc}_{\text{train}}-\mathrm{acc}_{\text{test}}$, \rev{as the primary target. \citet{renyi2026} use the
test-minus-train loss gap. Table~\ref{tab:kendall-targets} reports the correlations against the loss gap. It also reports both gaps with the training
accuracy and loss recomputed with the final network at inference, without data augmentation (``re-evaluated'' gaps). The conclusions are unchanged.} The rank-correlation analysis (\S\ref{sec:kendall}) uses the last-epoch checkpoint; all accuracy tables
(\S\ref{sec:leakcontrol}, \S\ref{sec:mechanism}--\S\ref{sec:robust} and their appendices) \rev{use the best-epoch checkpoint of each
run, except Table~\ref{tab:gatednat}, which uses the last epoch; Appendix~\ref{app:protocol} gives the full protocol and the
last-epoch version of Table~\ref{tab:leak-r18}}.

\section{Activation-Induced Geometry}
\label{sec:geometry}
\textbf{How the activation enters the Hessian.} Under the Gauss--Newton decomposition of the loss Hessian, the activation slope $\varphi'$ enters through the Gauss--Newton term and the activation curvature $\varphi''$ only through the residual (Appendix~\ref{app:background}, Eq.~\eqref{eq:gn}\rev{; Table~\ref{tab:objects} assigns each geometric object to its level}). Weight-space curvature, which R\'enyi sharpness summarizes, is therefore one channel through which the activation changes the geometry, and the next paragraph describes a second, input-space channel.

\textbf{Mechanism: leakage raises input sensitivity (tested in \S\ref{sec:mechanism}).} A rectifier gates negative pre-activations: for $z<0$ it emits a
constant, so $\varphi'(z)=0$ and input variation is not propagated through the activation. A nonzero negative-branch slope
instead allows input variation to propagate. \rev{The input-to-output Jacobian is a product of the activation factors
$\varphi'(z_l)$ and the learned linear maps between them (convolutions, normalization, residual paths). Changing the
negative branch changes the first factor directly, and training then adapts the second. The effect on input sensitivity is
therefore a property of the trained network, not of a single layer, and we measure it. We split
$\log\|\partial f/\partial x\|$ on trained ResNet-18/CIFAR-100 networks (two seeds, last epoch) into the gain of the activation layers and the gain of
all other layers (Appendix~\ref{app:jacdecomp}). Closing the branch raises the activation-layer gain, in part through the output
standardization described below. The learned layers lower their gain by more. The input Jacobian falls by $33$--$52\%$ for the
high-leak ELU and SELU and changes by less than $10\%$ for the lower-leak GELU, SiLU, and Mish. The leak thus raises input sensitivity
through what the network learns around it, not only through the activation's own slope.} Input sensitivity is a property of the input-to-output map, a different object
from the weight-space Hessian~\citep{novak2018sensitivity,sokolic2017robust}. The two therefore need not move together; \S\ref{sec:kendall} tests which one tracks the activation-induced gap.

\textbf{Gating as a controlled instrument.} To test the mechanism causally, we use a gate that changes
only the negative branch,
\begin{equation}
\varphi_a(z)=\begin{cases}\varphi(z), & z\ge 0,\\[2pt] \varphi(0)+a\big(\varphi(z)-\varphi(0)\big), & z<0,\end{cases}
\label{eq:gate}
\end{equation}
where $a\in[0,1]$ scales the negative branch only ($a{=}1$ recovers the base activation, $a{=}0$ shuts the branch
to the constant $\varphi(0)$, a rectifier-like function). Differentiating gives
$\varphi_a'(z)=\varphi'(z)$ for $z\ge0$ and $\varphi_a'(z)=a\,\varphi'(z)$ for $z<0$, so the negative-branch
slope scales linearly with $a$ and the leak as $\leak_a = a^2\leak\,\sigma_{\varphi_1}^2/\sigma_{\varphi_a}^2$ for a fixed pre-activation
distribution (the ratio is the standardization factor of Appendix~\ref{app:standardization}); because retraining shifts that distribution, we measure the leak rather than
assume this relation. We call $a$ the leak \emph{coefficient}: it controls how much leak an activation has, and is distinct from the leak $\leak$ itself (Def.~\ref{def:leak}), which is the quantity we measure and penalize. The coefficient $a$ therefore provides both a controlled intervention for testing this mechanism and a direct way to reduce the leak $\leak$. Either way this is a rule on the leak coefficient of an existing standard activation. In the networks we train from scratch, we also rescale each activation to a common output size, which we call \emph{standardizing}: each activation is affinely rescaled to output mean $0$ and variance $1$ under a standard-normal pre-activation, so that comparisons across activations are not confounded by how large their outputs are (defined precisely in Appendix~\ref{app:standardization}, Eq.~\eqref{eq:standardize}). Appendix~\ref{app:actshapes} (Fig.~\ref{fig:appgating}) illustrates the gate on a representative activation: lowering $a$ scales the negative-branch slope toward zero while leaving the positive branch unchanged (before standardization; after standardization the positive branch is additionally scaled by the common factor $\sigma_{\varphi_1}/\sigma_{\varphi_a}\ge1$, from $1.07$ for GELU to $1.63$ for SELU at $a{=}0$). This factor raises positive-branch slopes, so the input-Jacobian decrease under gating (\S\ref{sec:mechanism}) occurs despite the rescaling, not because of it \rev{(Appendix~\ref{app:jacdecomp})}.

\revb{\textbf{Why the negative branch.} The gate of Eq.~\eqref{eq:gate} scales only the negative branch. Proposition~\ref{prop:branch} shows that this
choice loses no generality: after standardization, any scaling of the positive branch, the negative branch, or the whole
function gives a gated activation.
\begin{proposition}[Scaling either branch reduces to the gate with $a=b_-/b_+$]\label{prop:branch}
Let $\varphi$ be a non-constant activation, $b_+>0$ and $b_-\ge0$. Let $\psi(z)=\varphi(0)+b_+\big(\varphi(z)-\varphi(0)\big)$ for $z\ge0$
and $\psi(z)=\varphi(0)+b_-\big(\varphi(z)-\varphi(0)\big)$ for $z<0$. After the standardization of Eq.~\eqref{eq:standardize}, $\psi$ is
the same function as the gated activation $\varphi_a$ of Eq.~\eqref{eq:gate} with $a=b_-/b_+$.
\end{proposition}
The proof is in Appendix~\ref{app:standardization}. Three consequences follow. Scaling the whole function ($b_+{=}b_-$) leaves the
standardized activation unchanged. Shrinking the positive branch is the same as amplifying the negative branch: halving the positive
branch ($b_+{=}\tfrac12$, $b_-{=}1$) is the same network as $a{=}2$. Amplifying the positive branch is the same as shrinking the
negative branch: doubling the positive branch ($b_+{=}2$, $b_-{=}1$) is the same network as $a{=}\tfrac12$. The gate of
Eq.~\eqref{eq:gate}, defined here for any $a\ge0$, is therefore the only free choice: shrinking the positive branch raises the leak
coefficient, and amplifying it lowers the leak coefficient. Section~\ref{sec:leakcontrol} tests both directions: $a{=}\tfrac12$, $a{=}2$, $a{=}3$, and the positive branch muted
($b_+{=}0$), which is the limit $a\to\infty$.}

\section{Controlling the Negative-Branch Leak}
\label{sec:leakcontrol}
We ask whether the negative-branch leak can be controlled directly at the activation level. We vary the leak
coefficient $a$ of Eq.~\eqref{eq:gate} while holding the optimizer, training schedule, and standardized output
size fixed, isolating the negative-branch intervention, and measure its effect on clean accuracy and corruption robustness
across activations, architectures, and datasets. This is not a new activation: $a{=}1$ recovers the original
activation, $a{=}0$ shuts the negative branch to a rectifier-like endpoint, and plain ReLU is the zero-leak
reference.

\textbf{Setup.} For each activation we sweep $a$ from $1$ (the original activation) toward $0$ (shut branch).
A single interior $a$ per setting is selected on a held-out validation split and applied to all activations in
that setting; \rev{the coefficient is never chosen on the test set (Appendix~\ref{app:protocol})}. The ResNet-18 gating runs use
weight decay $10^{-4}$; the other backbones use $5{\times}10^{-4}$.

\begin{table}[t]
\centering
\small
\setlength{\tabcolsep}{3.5pt}
\caption{\textbf{Negative-branch gating and clean test accuracy.}
Mean $\pm$ standard deviation (SD) over three seeds on CIFAR-100 (ResNet-18, SGD).
$a=1$ is the original activation, $a=0$ shuts down the negative branch,
and $0<a<1$ partially reduces it. $\Delta$ is relative to the $a=1$ baseline.
\rev{The interior coefficient $a=0.013$ is selected on a held-out validation split. Every cell is a mean over three
seeds, each trained for 200 epochs (best-epoch accuracy); training accuracy exceeds $99.9\%$ in every run. ReLU is ReLU without output standardization, trained with the same configuration as the gated runs (SGD, weight decay $10^{-4}$). Standardized ReLU gives $76.53\pm0.10$. Bold\,$\uparrow$
marks a value above $a=1$.} \revb{At $a{=}0$, gated ELU, SELU and LeakyReLU are the same function as standardized ReLU (SELU is a scaled ELU), so their differences at $a{=}0$ are seed variation; the change from $a{=}1$ to $a{=}0$ measures the cost of the leak within each activation.}}
\label{tab:leak-r18}
\begin{tabular}{lcccc}
\toprule
Activation & \shortstack{Test acc.\ (\%)\\$a{=}0$} & \shortstack{Test acc.\ (\%)\\$a{=}1$} & \shortstack{Test acc.\ (\%)\\\rev{$a{=}0.013$ (val.)}} & $\Delta$ (\%) \\
\midrule
GELU      & \rev{$76.65_{\scriptscriptstyle\pm0.13}$} & \rev{$76.88_{\scriptscriptstyle\pm0.12}$} & \rev{$76.51_{\scriptscriptstyle\pm0.33}$} & \rev{$-$0.37} \\
SiLU      & \rev{\textbf{\boldmath $76.47_{\scriptscriptstyle\pm0.69}$}\,$\uparrow$} & \rev{$76.33_{\scriptscriptstyle\pm0.09}$} & \rev{\textbf{\boldmath $76.65_{\scriptscriptstyle\pm0.17}$}\,$\uparrow$} & \rev{\textbf{\boldmath +0.32}\,$\uparrow$} \\
Mish      & \rev{\textbf{\boldmath $76.75_{\scriptscriptstyle\pm0.22}$}\,$\uparrow$} & \rev{$76.54_{\scriptscriptstyle\pm0.39}$} & \rev{\textbf{\boldmath $76.74_{\scriptscriptstyle\pm0.09}$}\,$\uparrow$} & \rev{\textbf{\boldmath +0.20}\,$\uparrow$} \\
ELU       & \textbf{\boldmath $76.67_{\scriptscriptstyle\pm0.33}$}\,$\uparrow$ & $75.27_{\scriptscriptstyle\pm0.17}$ & \rev{\textbf{\boldmath $76.80_{\scriptscriptstyle\pm0.25}$}\,$\uparrow$} & \rev{\textbf{\boldmath +1.53}\,$\uparrow$} \\
SELU      & \textbf{\boldmath $76.46_{\scriptscriptstyle\pm0.13}$}\,$\uparrow$ & $74.19_{\scriptscriptstyle\pm0.32}$ & \textbf{\boldmath $76.64_{\scriptscriptstyle\pm0.14}$}\,$\uparrow$ & \textbf{\boldmath +2.45}\,$\uparrow$ \\
LeakyReLU & \textbf{\boldmath $76.69_{\scriptscriptstyle\pm0.19}$}\,$\uparrow$ & $76.54_{\scriptscriptstyle\pm0.20}$ & \rev{\textbf{\boldmath $76.71_{\scriptscriptstyle\pm0.29}$}\,$\uparrow$} & \rev{\textbf{\boldmath +0.17}\,$\uparrow$} \\
\midrule
\emph{Average (6 activations)} & \rev{\textbf{76.62}\,$\uparrow$} & \rev{75.96} & \rev{\textbf{76.68}\,$\uparrow$} & \rev{\textbf{+0.72}\,$\uparrow$} \\
ReLU (ref) & \rev{$76.38_{\scriptscriptstyle\pm0.07}$} & n/a & n/a & n/a \\
\bottomrule
\end{tabular}
\end{table}

\textbf{Reducing the negative-branch leak often improves clean accuracy.} On ResNet-18/CIFAR-100
(Table~\ref{tab:leak-r18}\rev{; last-epoch values in Table~\ref{tab:leak-r18-last}}), reducing the leak often improves clean accuracy over the original activation
($a{=}1$), with the largest gains for the high-leak ELU (\rev{$+1.53$}) and SELU ($+2.45$)\rev{; for the lower-leak GELU, SiLU,
Mish, and LeakyReLU the change is within seed variation ($-0.37$ to $+0.32$), in line with their smaller leak. The gain
therefore grows with the activation's leak}; the mean improvement over the six standard activation functions is \rev{$+0.72$}. On CIFAR-10 the high-leak activations show the same gain at $a{=}0$
(ELU $+0.97$, SELU $+1.33$; Table~\ref{tab:gatednat}); the
accompanying input-Jacobian measurements are in Appendix~\ref{app:gated} (Table~\ref{tab:gatednat} for CIFAR-10, Table~\ref{tab:jac-c100} for CIFAR-100).

\revb{\textbf{ReLU is the zero-leak control.} We do not claim that a gated activation outperforms ReLU. ReLU has no leak, so the leak
account predicts that closing the negative branch brings an activation to the level of ReLU, not above it, and that at $a{=}1$ the
shortfall from ReLU grows with the leak. Both predictions hold. On ResNet-18, the six activations at $a{=}0$ ($76.46$ to $76.75$) are at
the level of ReLU ($76.38$; standardized ReLU $76.53$; Table~\ref{tab:leak-r18}). On WRN-28-10/CIFAR-100, at $a{=}1$ GELU, ELU and SELU
trail ReLU ($81.32$) by $2.62$, $8.57$ and $11.00$ points, in the order of their leak, and at $a{=}0$ all three are within $0.51$ points
of it (Table~\ref{tab:leak-xarch}).}

\revb{\textbf{Negative vs positive branch control.} By Proposition~\ref{prop:branch}, amplifying the positive branch twofold is the
gate at $a{=}\tfrac12$, halving it is $a{=}2$, and muting it ($b_+{=}0$) is the limit $a\to\infty$. We trained each case on
ResNet-18/CIFAR-100 with the configuration of Table~\ref{tab:leak-r18} (three seeds, best epoch; Table~\ref{tab:branch}). Lowering the
negative branch relative to the positive one improves accuracy for the high-leak activations: amplifying the positive branch ($a{=}\tfrac12$) raises
ELU from $75.27$ to $76.39$ and SELU from $74.19$ to $75.26$, and closing the negative branch ($a{=}0$) raises them to $76.67$ and
$76.46$. Raising the negative branch relative to the positive one lowers accuracy: halving the positive branch ($a{=}2$) lowers ELU to $73.66$
and SELU to $73.09$. Accuracy falls at each step as $a$ grows from $0$ to $1$ to $2$, by $3.01$ (ELU) and $3.37$ (SELU) points in
total, and stays at this level beyond $a{=}2$ ($a{=}3$: $73.75$, $73.25$; positive branch muted: $73.13$, $73.55$). For the
lower-leak GELU and SiLU, $a{=}2$ stays within $0.21$ points of $a{=}1$, in line with their smaller leak. Muting the positive branch of
GELU leaves only its small, non-monotonic negative branch to carry the signal, and the network fails to train. The two controls
therefore act in opposite directions: only lowering the negative branch relative to the positive one improves accuracy.} \revb{The same holds on three more settings (ResNet-18/CIFAR-10, ResNet-20/CIFAR-10 and CIFAR-100; ELU and SELU, three seeds;
Table~\ref{tab:branch-xarch}): amplifying the positive branch improves accuracy over $a{=}1$ in 5 of the 6 cases, halving it lowers
accuracy in 5 of 6, and muting it lowers accuracy in all 6.}

\rev{\textbf{A small leak and the closed branch perform alike.} Validation-based selection gives the same $a{=}0.013$ on
ResNet-18 for both CIFAR-10 and CIFAR-100. On CIFAR-10 a small leak at this value is within $0.25$ points of the closed
branch ($a{=}0$) for every activation, and both improve on the original high-leak ELU and SELU (Table~\ref{tab:gatednat}). On
ResNet-20 and WRN-28-10 the interior likewise offers no gain over the better of $a{=}0$ and $a{=}1$ (Appendix~\ref{app:gated}).
Removing most of the leak captures the gain; the exact residual value matters little. A finer grid of $a$ values evaluated on the
test set is reported for completeness in Appendix~\ref{app:asweep} (Table~\ref{tab:a-fine}).}

\textbf{The response is setting-dependent.} Repeating the $a{=}0$ versus $a{=}1$ intervention on CIFAR-100
across architectures, the effect is small and mixed on ResNet-20 but substantially larger on the wider
WRN-28-10 (GELU $+2.34$, \rev{ELU $+8.06$,} SELU $+10.85$; Table~\ref{tab:leak-xarch}), and complete shutoff can become unstable in \rev{deeper} settings. The
best leak setting should therefore be searched per setting rather than fixed; the full cross-architecture
grids are in Appendix~\ref{app:gated} (Table~\ref{tab:leak-xarch}). \revb{On CIFAR-100 the gain at $a{=}0$ grows with the leak of the
activation and, in our three architectures, with model size: ResNet-18 ($11.2$M parameters) is about $40$ times larger than ResNet-20
($0.28$M), and WRN-28-10 has $36.5$M. The gain is $+0.86$, $+2.27$ and $+10.85$ for SELU and $-0.02$, $+1.40$ and $+8.06$ for ELU on
ResNet-20, ResNet-18 and WRN-28-10 (Tables~\ref{tab:leak-r18} and~\ref{tab:leak-xarch}). One reading, consistent with the layer-wise
decomposition of Appendix~\ref{app:jacdecomp}, is that a larger network has more room to adapt its learned layers around the activation;
on WRN-28-10, ELU and SELU at $a{=}1$ also do not fit the training set, so there the gain includes better fitting. The architectures
also differ in width, weight decay and batch size, so we state this as an observation, not a rule.}

\textbf{A stability boundary.} Aggressively shutting the negative branch ($a{\to}0$) can destabilize
training: on ResNet-56 several seeds diverge, so $a{=}0$ has no valid value there. The $a{=}1$ baselines train stably, and our ReLU baseline reproduces the reference
configuration (Appendix~\ref{app:repro}\rev{, Table~\ref{tab:repro}}). We treat the ResNet-56 divergence as a boundary condition of the intervention, not a contradiction of the
mechanism; per-seed divergence is in Appendix~\ref{app:r56div}.

\textbf{The control transfers to a different optimizer.} The sweeps above use plain SGD. Repeating the $a$
intervention on ResNet-20/CIFAR-100 with the sharpness-aware RSAM~\citep{renyi2026} reproduces the SGD pattern
on the same backbone (Table~\ref{tab:leak-xarch}): SELU improves most ($+0.86$ under SGD, $+1.30$ under RSAM),
while GELU and ELU change by less than $0.3$ points under both optimizers. The effect therefore also appears
under RSAM. The optimizer-transfer results are in Appendix~\ref{app:rsamtransfer} \rev{(Table~\ref{tab:rsam-transfer})}.

\textbf{Shutting the leak \rev{has little effect on} corruption robustness.} On the standard corruption benchmarks (CIFAR-10-C and CIFAR-100-C; \citealp{hendrycks2019benchmarking}),
shutting the leak ($a{=}0$ versus $a{=}1$) \rev{changes mean corruption accuracy by less than $0.25$ points on average on both
CIFAR-10-C and CIFAR-100-C. The gains that do appear, for ELU and SELU on CIFAR-100-C, are in the two activations whose input Jacobian
falls most} (per-activation values in Appendix~\ref{app:cifar10c}\rev{, Table~\ref{tab:leak-mca}}). The robustness
gains in this work come from the input-Jacobian term. In the enriched objective of \S\ref{sec:method} the two
penalties play distinct roles, which we evaluate in \S\ref{sec:robust}: the leak penalty mainly affects clean
accuracy, while the input-Jacobian penalty drives corruption robustness.

\textbf{Takeaway.} Reducing the negative-branch leak can improve clean accuracy, but the best $a$ is
setting-dependent: \rev{the gain is largest for the high-leak activations, a small validation-selected leak performs like
the closed branch ($a{=}0$),} while aggressive shutoff can become unstable at depth. We therefore treat $a$ as a setting-specific control
rather than a universally optimal value. Because this lever requires only a change to the activation, it is
the simpler of the two controls we study; \S\ref{sec:method} asks whether the same mechanism can instead be
controlled during training, without changing the activation.

\section{Enriched Input-Space Regularization}
\label{sec:method}
\S\ref{sec:geometry} linked the negative-branch slope to input sensitivity through the input Jacobian,
and \S\ref{sec:leakcontrol} showed that this leak can be controlled directly by changing the activation. We
next ask whether this negative-branch leak can be controlled \emph{during training}, with the activation held
fixed, through a loss that penalizes input sensitivity:
\begin{equation}
L \;=\; L_{\text{CE}} \;+\; \lambda\,\big\lVert \partial f/\partial x\big\rVert_F^2
\;+\; \mu\,\frac{1}{|\mathcal{A}|}\sum_{l\in\mathcal{A}}\mathbb E_{z_l<0}\big[\varphi'(z_l)^2\big] .
\label{eq:loss}
\end{equation}
The objective has three components: the cross-entropy classification loss $L_{\text{CE}}$; an input-Jacobian
penalty $\lVert\partial f/\partial x\rVert_F^2$ (denoted $J$) weighted by $\lambda$, established prior art
\citep{hoffman2019robust} that we estimate during training with a single Rademacher projection (one
vector-Jacobian product, differentiated through during training); and a leak penalty. We weight the negative-branch leak defined in
Definition~\ref{def:leak} by $\mu$. This mechanism-derived term is computed analytically from $\varphi'(\cdot)$ with
no extra backward pass. \rev{We penalize the leak $\leak$ rather than the coefficient $a$ of Eq.~\eqref{eq:gate}. The coefficient $a$ is an
architectural constant, fixed before training and independent of the weights. The leak $\leak$ depends on the pre-activations
$z_l$ the network produces. Penalizing $\leak$ therefore lets training reduce the leak through the weights, with the activation
unchanged. The penalty applies to any activation and architecture and is compatible with any optimizer (Table~\ref{tab:main}).
It also targets the quantity the analysis measures. The architectural control ($a$) and the training-time control ($\leak$) act on one
mechanism by different routes.} The two penalties act on complementary axes: the leak penalty targets the activation-level mechanism
of \S\ref{sec:geometry}, while the input-Jacobian penalty is an established route to reducing input
sensitivity; \S\ref{sec:exp} reports the clean-accuracy and robustness roles they play in practice. We select $\lambda$ and $\mu$ with a
pre-specified hyperparameter search on a held-out validation split; the search space and selection protocol
are given in Appendix~\ref{app:hpo}. The enriched-loss training step is written out as pseudocode in
Appendix~\ref{app:hpo} (Algorithm~\ref{alg:step}).

\textbf{Ablation.} We isolate the roles of the two penalties with a four-way comparison of objectives:
\begin{equation}
\text{base}:\ L_{\text{CE}},\qquad
{+}J:\ L_{\text{CE}}+\lambda J,\qquad
{+}\ell:\ L_{\text{CE}}+\mu\,\leak,\qquad
{+}J{+}\ell:\ L_{\text{CE}}+\lambda J+\mu\,\leak .
\label{eq:ablation}
\end{equation}
Comparing $+J$ and $+\ell$ against the base model isolates each penalty's effect, and
$+J{+}\ell$ tests whether the clean-accuracy and robustness effects are retained together.
\S\ref{sec:robust} evaluates all four objectives on ResNet-20/CIFAR-100 (Table~\ref{tab:ablation}), and
\S\ref{sec:mainresult} evaluates the leak penalty across six optimizers (Table~\ref{tab:main}).

\section{Experiments}
\label{sec:exp}

\subsection{Setup}
\label{sec:setup}
We follow the training protocol of~\citet{renyi2026} for the main CIFAR experiments: SGD with momentum
$0.9$, learning rate $0.1$, weight decay $5\!\times\!10^{-4}$, a warmup-cosine schedule, $200$ epochs, and
batch size $128$ (WRN-28-10 uses $64$ to fit memory). We evaluate
ResNet-18/20/34/50/56 \citep{he2016resnet} and WRN-28-10 \citep{zagoruyko2016wide} on CIFAR-10 and CIFAR-100 \citep{krizhevsky2009cifar}; the correlation study (\S\ref{sec:kendall}) additionally includes TinyImageNet-200 \citep{le2015tinyimagenet} and a pretrained Vision Transformer, ViT-B/16 \citep{dosovitskiy2021vit}. Setups for the TinyImageNet, ResNet-50, and ViT runs are in Appendix~\ref{app:datasets}. The Kendall analysis of
\S\ref{sec:kendall} varies the seven standard activation functions (ReLU, LeakyReLU, GELU, SiLU, Mish, ELU, SELU) \rev{in their standard form; the output standardization of Appendix~\ref{app:standardization} is used in the intervention experiments},
while the controlled gating test of \S\ref{sec:mechanism} adds engineered Softplus variants as intervention
instruments. Dataset preprocessing and augmentation, the TinyImageNet optimization setting, the SLQ probe
and subset configuration, and our reproduction of the reference base configuration are detailed in
Appendices~\ref{app:estimators}, \ref{app:datasets}, \ref{app:hpo}, and \ref{app:repro}.

\subsection{Which geometry predicts activation-induced generalization?}
\label{sec:kendall}
\begin{figure}[!ht]
\centering
\includegraphics[width=\textwidth]{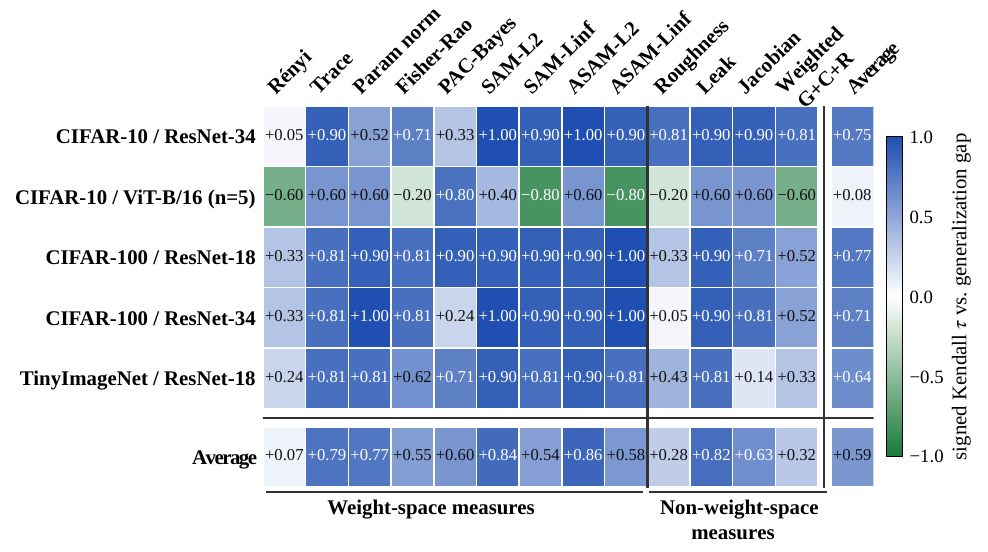}%
\caption{Signed Kendall $\tau$ between each geometric measure and the generalization gap under
\emph{activation} variation (blue positive, green negative). Left of the divider are weight-space measures
(including R\'enyi sharpness); right are landscape roughness, the input Jacobian, our activation-level
negative-branch leak, and the weighted G+C+R composite. Unlike the optimizer-variation setting
of~\citet{renyi2026}, R\'enyi sharpness is here weak and sign-inconsistent, while the leak and input Jacobian
are often strongly associated with the gap. For R\'enyi and for SAM/ASAM we plot the variant with the larger
$|\tau|$; selection details are in Appendix~\ref{app:estimators}. \rev{These five settings are those of Figure~3 of \citet{renyi2026}, so the two figures can be compared directly. Table~\ref{tab:kendall-full} extends the grid to 11 settings, and Figure~\ref{fig:kendall-lossgap} repeats it for the loss gap.} The ViT-B/16 row uses $n{=}5$ activation conditions, the others
$n{=}7$\rev{, with one trained model (seed 0) per activation. CIFAR-100/ResNet-18 is repeated with seeds 1 and 2 in
Appendix~\ref{app:sensitivity} (Table~\ref{tab:kendall-seeds-opt}, also under SAM and AdamW). Across seeds the gap of an activation varies by \revb{$0.25$} points (mean SD), against a spread of $5.04$ points across the seven activations}.}
\label{fig:kendall}
\end{figure}

Following the correlation protocol of~\citet{renyi2026}, we compute the signed Kendall
$\tau$ (Kendall's rank-correlation coefficient in $[-1,1]$; $|\tau|$ near $1$ means the measure orders
models almost exactly like the generalization gap) between each measure and the gap, but where their models
come from varying the optimizer, ours come from varying the \emph{activation} (the same trained models are
used for every measure). Figure~\ref{fig:kendall} reports the grid across settings. \revb{We take R\'enyi sharpness as the reference because it is the most recent measure reported to correlate strongly with the gap when the optimizer varies, and we reproduce that result with the same estimator (Table~\ref{tab:sixopt-tau}). The protocol is not specific to it: any measure computed from the same checkpoints can be added, and we report 13.} R\'enyi sharpness, the
measure proposed by \citet{renyi2026}, is \emph{less consistent} under activation variation: its sign changes
more frequently across architectures and datasets, in contrast to the strong, consistent correlation reported under
optimizer variation~\citep{renyi2026}. The mechanism-derived leak and the input Jacobian show stronger and more
consistent associations with the gap than R\'enyi sharpness, although across the broader grid of Table~\ref{tab:kendall-full} their strength and direction also vary. \revb{In the three settings where the leak and the input Jacobian are negative (ResNet-20 on CIFAR-10 and CIFAR-100, ResNet-56 on CIFAR-100), trace, Fisher--Rao, PAC-Bayes, SAM-$\ell_2$, ASAM-$\ell_2$ and ASAM-$\ell_\infty$ are negative as well, so these settings are difficult for the weight-space measures too.} \rev{Over all 11 settings of Table~\ref{tab:kendall-full} (73 models), we test the mean $\tau$ against the last-epoch accuracy gap.
The leak has mean \revb{$\tau={+}0.51$} (bootstrap 95\% interval over settings \revb{$[0.19, 0.78]$}), and the input Jacobian \revb{${+}0.37$} ($[0.03, 0.67]$).
Both are significant in a grid-level permutation test ($p<10^{-3}$). R\'enyi sharpness has \revb{${+}0.06$} (\revb{$[-0.16, 0.26]$}, \revb{$p=0.26$}).
Against the loss gap used by \citet{renyi2026}, \revb{R\'enyi sharpness has the lowest mean of the 13 measures
(${+}0.01$, $p=0.46$;} Table~\ref{tab:kendall-targets} and Figure~\ref{fig:kendall-lossgap}). Per-setting tests for all 13 measures are in
Tables~\ref{tab:kendall-persetting} and~\ref{tab:kendall-pvals}. When the activation varies (the activation axis), trace (\revb{${+}0.52$}) and
parameter norm (\revb{${+}0.60$}) are as strong as or stronger than the leak. \revb{We do not claim that the leak outperforms every weight-space measure on the activation axis; our comparison is with R\'enyi sharpness, and our claim concerns the axis of variation.} When the optimizer varies (the optimizer axis), they are not. On the 72 six-optimizer
models of Table~\ref{tab:sixopt-tau}, parameter norm reverses sign (${-}0.82$) and trace falls to ${+}0.29$. The leak (${+}0.48$) and the
input Jacobian (${+}0.70$) keep their sign and remain at least as strong. The same R\'enyi estimator recovers a strong association there (mean $\tau={+}0.67$,
$p<10^{-3}$), so the difference lies in the axis of variation, not in the estimator. On the activation axis, parameter norm follows the leak: within each setting it orders the activations almost as the leak does (mean Kendall $\tau$ between the two \revb{${+}0.65$} over the 11 settings, $p<10^{-3}$), and ReLU and LeakyReLU have the smallest norm in 9 of the 11 settings. In the linear predictor fit across both axes with all five measures, it receives a weight of $0.01$, against \revb{$0.57$} for the input Jacobian and \revb{$0.30$} for the leak (Table~\ref{tab:combined}). On the optimizer axis, SAM, ASAM, FSAM and SSAM enlarge the norm relative to SGD and reduce the gap in all four settings, so the sign of parameter norm is set by the factor that varies. In ResNet-18, -20, -34, -50 and -56, every convolution is followed directly by batch normalization, so rescaling its weights changes the parameter norm without changing the network's output, the leak or the input Jacobian. Like the global measure, layer-wise R\'enyi sharpness is weak on the
activation axis (mean \revb{$\tau={+}0.15$} over nine settings, \revb{$p=0.08$}; Table~\ref{tab:layerwise-renyi}). On CIFAR-100/ResNet-18, the leak and
the input Jacobian stay significant over three seeds and under SAM, while R\'enyi sharpness does not (Table~\ref{tab:kendall-seeds-opt}).
Under AdamW, the optimizer of \emph{Decoupled Weight Decay Regularization}~\citep{loshchilov2019decoupled}, the activation changes the gap less. There the input Jacobian and trace stay significant, and the leak does not. A single linear predictor, fit across both
axes and scored on held-out settings, gives the same picture (Table~\ref{tab:combined}). The leak (\revb{${+}0.48$}) and the input Jacobian
(${+}0.44$) predict on both axes, and R\'enyi sharpness only on the optimizer axis. The fitted weights favour the Jacobian over R\'enyi
sharpness (\revb{$0.61$} against $0.07$).} We make the scoped claim that \emph{which} geometry predicts
generalization depends on the axis of variation; we do \emph{not} claim input-space geometry beats
weight-space geometry in general. \revb{\textbf{Architecture axis.} With the same protocol, we also vary only the architecture, with the activation and SGD fixed: depth
(ResNet-20, -32, -44, -56 and -110) or width (WRN-16-$k$, $k\in\{1,2,4,8\}$), for each of the seven activations on CIFAR-10 and CIFAR-100
(126 models, 28 settings; Appendix~\ref{app:archaxis}).
Against the accuracy gap, the input Jacobian has the highest mean $\tau$ on both axes (${+}0.40$ across depth, ${+}0.64$ across width;
$\tau>0$ in 10 and 14 of the 14 settings). Trace and parameter norm change sign between the two axes: their means are negative across
depth (${-}0.16$, ${-}0.19$) and positive across width (${+}0.50$, ${+}0.60$). Against the loss gap, the leak has the highest mean across
depth (${+}0.62$, $\tau>0$ in all 12 settings where it is defined) and ${+}0.06$ across width. The architecture axis thus gives a third
case in which the measure that tracks the gap depends on the factor that varies.} Figure~\ref{fig:kendall} carries two aggregates: its final row reports each
measure's average $\tau$ across the five settings, and its final column reports each setting's average $\tau$
across all measures. The full numerical correlation grid is reported in
Appendix~\ref{app:sensitivity} (Table~\ref{tab:kendall-full}).

\subsection{The negative-branch leak raises input sensitivity: a controlled test}
\label{sec:mechanism}
The correlation above is suggestive but observational. To test the mechanism causally, we use the gate of
Eq.~\eqref{eq:gate}, which changes
\emph{only} the activation's negative branch (the positive branch is preserved up to the common output standardization of Appendix~\ref{app:standardization}): as $a$
closes the negative branch, the measured leak falls, and for the higher-leak activations the input Jacobian
also decreases substantially (on CIFAR-100, ELU from $169.8$ to $109.0$ and SELU from $224.8$ to $108.6$ when
the branch is shut; Table~\ref{tab:jac-c100}\rev{; reproduced on two further seeds with an independent Jacobian-vector-product estimator, Table~\ref{tab:jac-decomp}}), while clean-accuracy changes depend on the setting
(Appendix~\ref{app:gated}, Table~\ref{tab:gatednat}). Because the intervention targets the negative branch,
this provides causal evidence that reducing the negative-branch leak can reduce input sensitivity.

\textbf{Separating the leak from the slope jump.} Closing the branch changes two things at once: it lowers
the negative-branch leak and it introduces a slope jump at the origin. To separate them we use a parametric
Softplus \citep{dugas2000incorporating}, $\mathrm{softplus}_\beta(z)=\tfrac{1}{\beta}\log(1+e^{\beta z})$, a smooth
approximation to the rectifier whose shape parameter $\beta$ sets how sharply it bends at the origin and hence
the size of the negative-branch leak (larger $\beta$ gives a smaller leak; Appendix~\ref{app:actshapes}).
On ResNet-18/CIFAR-10 this gives two independent knobs on the leak, the shape parameter $\beta$ and the gate
coefficient $a$ of Eq.~\eqref{eq:gate} (Table~\ref{tab:grid}). Accuracy is strongly negatively associated with the
measured leak ($r{=}{-}0.96$ across the nine cells). At each fixed $a$, and hence fixed slope jump, lowering
the leak through $\beta$ still raises accuracy (at $a{=}1$: $93.17{\to}94.06{\to}94.49$). A joint fit of
accuracy on the leak and the slope jump attributes the effect to the leak ($t{=}{-}9.4$); the slope-jump
coefficient is small and of the opposite sign to its raw positive correlation ($t{=}{-}3.3$). The controlled
intervention therefore argues against the slope jump as an explanation for the accuracy change.

\begin{table}[t]
\centering
\small
\caption{\textbf{Leak versus slope-jump control (Softplus instrument, SGD).} ResNet-18/CIFAR-10, three-seed
mean$\pm$SD. The Softplus shape parameter $\beta$ and the gate coefficient $a$ both change the
negative-branch leak; test accuracy increases as the measured leak decreases even at fixed slope jump (each $a$; jump $=0.5(1{-}a)$ before standardization), and a joint fit attributes the change to the leak, not the jump.}
\label{tab:grid}
\begin{tabular}{cccc}
\toprule
$\beta$ & $a$ & Leak ($z{<}0$) & Test (\%)\\
\midrule
0.5 & 1.0 & $0.384$ & $93.17{\pm}0.07$\\
0.5 & 0.5 & $0.167$ & $94.09{\pm}0.19$\\
0.5 & 0.0 & $0.000$ & $94.68{\pm}0.21$\\
1.0 & 1.0 & $0.244$ & $94.06{\pm}0.10$\\
1.0 & 0.5 & $0.121$ & $94.55{\pm}0.08$\\
1.0 & 0.0 & $0.000$ & $94.96{\pm}0.09$\\
2.0 & 1.0 & $0.147$ & $94.49{\pm}0.16$\\
2.0 & 0.5 & $0.076$ & $94.68{\pm}0.07$\\
2.0 & 0.0 & $0.000$ & $94.76{\pm}0.05$\\
\bottomrule
\end{tabular}
\end{table}

The same effect holds for the standard activation functions, not only the Softplus instrument: gating the
negative branch of SiLU, Mish, ELU, and SELU toward a rectifier drives the leak to zero and substantially
lowers the input Jacobian, while the low-leak GELU is left approximately unchanged (Appendix~\ref{app:gated},
Table~\ref{tab:gatednat}).

\subsection{Leak regularization across optimizers}
\label{sec:mainresult}
The leak penalty is optimizer-agnostic, so we add it on top of plain SGD and each sharpness-aware optimizer
(GELU throughout, so the leak term is active and the base and $+\ell$ rows differ only by our loss).
Adding the leak penalty has its clearest clean-accuracy effect under plain SGD (mean \revb{$+0.08$}), improving three
of the four architecture--dataset pairs; under the sharpness-aware optimizers the effect is small and mixed, with gains on some
architecture--optimizer pairs and small drops on others. It is therefore an optimizer-agnostic training
penalty whose clean-accuracy benefit is largest for plain SGD rather than a universal improvement; we do not
use it as a robustness control, which is the role of the input-Jacobian term (\S\ref{sec:robust}).
The per-optimizer breadth (six optimizers on CIFAR-10 and CIFAR-100, ResNet-20/56) is reported in
Appendix~\ref{app:lossvariants} (Table~\ref{tab:main}).

\subsection{Input-Jacobian regularization and the combined objective}
\label{sec:robust}
While shutting the leak ($a{=}0$) does not improve corruption accuracy (Appendix~\ref{app:cifar10c}), the
input-Jacobian term is the robustness lever. Table~\ref{tab:ablation} is a component ablation on
ResNet-20/CIFAR-100 (SGD) that isolates the leak penalty ($\leak$) and the input-Jacobian penalty ($J$)
individually against the base model, and evaluates the architectural negative-branch gate ($a{=}0.026$) in
combination with them. The input-Jacobian
term carries the corruption-robustness gain (base $18.9$ to $22.1$ mCA) and the combined $J{+}\leak$ retains it
($22.3$), while the leak penalty alone is near-neutral on corruption; clean accuracy stays in the range $68.2$
to $70.0$. Adding the architectural negative-branch gate on top of the Jacobian term further improves
corruption robustness in this setting ($+a{+}J$ reaches $23.3$ and $+a{+}J{+}\leak$ $23.5$ mCA). The same
input-Jacobian gain holds on CIFAR-10-C (Appendix~\ref{app:cifar10c},
Table~\ref{tab:robust}). ResNet-18 results across ASAM, \emph{Fisher SAM: Information Geometry and Sharpness Aware Minimisation} (FSAM)~\citep{kim2022fishersam}, and RSAM are reported in
Appendix~\ref{app:lossvariants} (Table~\ref{tab:jac-r18-c}), with seed counts given in the caption.

\begin{table}[!ht]
\centering
\caption{\textbf{Component ablation on ResNet-20 / CIFAR-100 (SGD, GELU).} Each row adds components to the
base model: $a$ is the architectural negative-branch gate ($a{=}0.026$), $\leak$ the leak penalty, and $J$ the
input-Jacobian penalty, each at a validated penalty strength. Clean test accuracy and
CIFAR-100-C mean corruption accuracy (mCA; 13 corruptions $\times$ 5 severities), three-seed mean$\pm$standard error (SE).
Bold marks a gain over base larger than one SE.}
\label{tab:ablation}
\setlength{\tabcolsep}{8pt}
\begin{tabular}{lcc}
\toprule
Configuration & Clean (\%) & CIFAR-100-C mCA (\%) \\
\midrule
base                     & \revb{$69.79_{\scriptscriptstyle\pm0.18}$} & \revb{$18.87_{\scriptscriptstyle\pm0.19}$} \\
$+\leak$                 & \revb{$69.98_{\scriptscriptstyle\pm0.32}$} & \revb{$18.88_{\scriptscriptstyle\pm0.12}$} \\
$+a{+}\leak$             & $69.23_{\scriptscriptstyle\pm0.25}$ & \textbf{\boldmath $19.37_{\scriptscriptstyle\pm0.11}$} \\
$+J$                     & $69.03_{\scriptscriptstyle\pm0.14}$ & \textbf{\boldmath $22.12_{\scriptscriptstyle\pm0.23}$} \\
$+a{+}J$                 & $68.34_{\scriptscriptstyle\pm0.30}$ & \textbf{\boldmath $23.34_{\scriptscriptstyle\pm0.06}$} \\
$+J{+}\leak$             & $69.12_{\scriptscriptstyle\pm0.08}$ & \textbf{\boldmath $22.32_{\scriptscriptstyle\pm0.32}$} \\
$+a{+}J{+}\leak$         & $68.23_{\scriptscriptstyle\pm0.15}$ & \textbf{\boldmath $23.54_{\scriptscriptstyle\pm0.29}$} \\
\bottomrule
\end{tabular}
\end{table}
\section{Discussion and Limitations}
\textbf{Discussion.} Under activation variation with the optimizer held fixed, the geometric signal associated
with the generalization gap differs from the optimizer-varying picture of~\citet{renyi2026}: R\'enyi sharpness
becomes less consistent, while the negative-branch leak provides a controllable mechanism that gating connects
to input sensitivity. Which geometry predicts generalization therefore depends on which component of the model
is varied, not on a single universal predictor; Appendix~\ref{app:extdisc} gives the fuller interpretation. \rev{\textbf{Interpretation.}
Varying the optimizer changes where training ends in weight space, which Hessian-spectrum measures such as R\'enyi sharpness
summarize. Varying the activation changes how input variation propagates through the negative branch. Consistent with this,
R\'enyi sharpness has no significant association with the activation-induced gap under any of four targets. The leak and the
input Jacobian are significant under all four (Table~\ref{tab:kendall-targets}). The leak acts through what the network learns.
Closing the branch raises the activation-layer gain, but the learned layers lower theirs by more, so input sensitivity falls
(Appendix~\ref{app:jacdecomp}). For design, the leak's analytic value under a standard-normal pre-activation is computable before training, orders the activations as the measured leak does (Appendix~\ref{app:standardization}), and can guide the choice or modification of an
activation. The input Jacobian is the quantity to penalize during training for robustness (\S\ref{sec:robust}).} \textbf{Limitations.} Our evidence covers a set of standard activations, convolutional architectures with a
ViT setting, \revb{controlled depth and width sweeps,} and CIFAR-10, CIFAR-100, and TinyImageNet, so we do not claim a universal geometry predictor or a universally
optimal leak level. Aggressive negative-branch suppression can destabilize deeper settings such as ResNet-56,
which we treat as a setting-dependent stability boundary rather than a general failure. Appendix~\ref{app:limits}
details the scope, and Appendix~\ref{app:r56div} the stability boundary. \textbf{Future work.} Natural next steps are to characterize why the leak penalty interacts differently with
different optimizers, to understand the depth-dependent ResNet-56 stability boundary, and to test the mechanism
beyond the activations and datasets studied here; these directions are discussed in Appendix~\ref{app:limits}.

\section{Conclusion}
\label{sec:conclusion}
We studied generalization under activation variation rather than optimizer variation, and found that the
geometry associated with the generalization gap changes with this axis, relative to~\citet{renyi2026}: weight-space R\'enyi sharpness becomes
a less consistent predictor, while the activation-level negative-branch leak, causally connected to input
sensitivity through controlled gating, tracks the differences. Guided by this mechanism, we control the leak
both directly, through a leak-coefficient intervention on the activation, and during training, through an
enriched objective that adds the leak penalty to input-Jacobian regularization \rev{(Appendix~\ref{app:extended-conclusion})}.

\section*{Reproducibility Statement}
The experimental protocol, geometric-measure estimators, hyperparameter search, and full supporting results
needed to reproduce our experiments are documented in Appendices~\ref{app:estimators}, \ref{app:datasets},
\ref{app:hpo}, and~\ref{app:repro} (exceptions to the base configuration of \citet{renyi2026} are listed in
Table~\ref{tab:hpo-base}), and the source code, the software environment, and run instructions are
available from the authors upon request. \rev{The selected regularization strengths are in Table~\ref{tab:hpo-tuned}, and our reproduction of the base configuration is in Table~\ref{tab:repro}.}

\section*{LLM Usage Statement}
We used a large language model assistant only for grammatical and stylistic editing of the manuscript text.
All research ideas, methods, code, experiments, and interpretation of results are the authors' own, and the
authors reviewed and take full responsibility for all content.

\bibliographystyle{iclr2027_conference}
\bibliography{iclr2027_conference}

\appendix

\section{Detailed Related Work}
\label{app:relwork}
This appendix expands the condensed Related Work of \S\ref{sec:related}.

\textbf{Sharpness, flatness, and generalization.}
\label{sec:rw-sharpness}
The intuition that flat minima generalize better goes back to \citet{hochreiter1997flat} and was revived at
scale by \citet{keskar2017large}, who tied the large-batch generalization gap to convergence at sharper
minima, and by loss-landscape visualizations that made the flat-versus-sharp distinction concrete
\citep{li2018visualizing}. A large-scale study of which quantities predict the generalization gap has
found flatness-based measures among the most predictive \citep{jiang2020fantastic}.
The intuition is now operational in optimizers that explicitly seek flat regions: Sharpness-Aware
Minimization (SAM) minimizes the worst-case loss in a small ball around the weights
\citep{foret2021sharpness}, and ASAM makes that ball scale-invariant so the sharpness it targets is not
distorted by the network's parameterization \citep{kwon2021asam}; we additionally evaluate the Fisher-SAM (FSAM)
\citep{kim2022fishersam} and Sparse-SAM (SSAM) \citep{mi2022sparsesam} variants as sharpness-aware baselines.

A basic obstacle underlies this line
of work: flatness is not a well-defined property of the function a network computes. \citet{dinh2017sharp}
show that rescaling one layer up and the next layer down leaves the input-to-output map unchanged yet can make
its minimum appear arbitrarily sharp or flat, so any scale-sensitive sharpness can be inflated or deflated
by reparameterization alone. Consistent with this, a large-scale study finds that many classical sharpness
measures correlate only weakly, and sometimes with the wrong sign, with generalization once training
settings vary \citep{andriushchenko2023modern}. \citet{dinh2017sharp}'s result motivated reparameterization-aware notions of
flatness such as relative flatness \citep{petzka2021relative}. Related work addresses pathological
sharpness in wide networks through normalization \citep{karakida2019normalization}, and later work clarified
which Hessian components drive sharpness regularization \citep{dauphin2024neglected}. Beyond curvature, the \emph{roughness} of the landscape has been quantified with multifractal
detrended fluctuation analysis \citep{kantelhardt2002mfdfa}, recently applied to loss landscapes
\citep{ly2025multifractal,partohaghighi2025roughness}, which we include as an additional geometry axis. A recent reparameterization-invariant
measure is R\'enyi sharpness \citep{renyi2026}, the negative R\'enyi entropy of the loss-Hessian spectrum.
\citet{renyi2026} show that it is invariant to
the layerwise rescalings of \citet{dinh2017sharp}, unlike the trace or maximum eigenvalue. \citet{renyi2026}
propose RSAM, an optimizer that penalizes an approximation of R\'enyi sharpness, with accuracy gains over SAM and ASAM on
CIFAR and TinyImageNet; we include RSAM among our sharpness-aware baselines. Crucially for our study, their
evidence varies the \emph{optimizer} while the architecture is held fixed. We take R\'enyi sharpness as our
reference weight-space measure, recompute it on our own trained models with stochastic Lanczos quadrature
\citep{ubaru2017slq,yao2020pyhessian} rather than citing their numbers, and ask whether its strong correlation
survives when the source of variation is the activation.

\textbf{Activation functions and landscape geometry.}
\label{sec:rw-activations}
The rectified linear unit (ReLU) and its relatives differ mainly in how they treat negative
pre-activations. Softplus \citep{dugas2000incorporating}, the exponential linear unit (ELU)
\citep{clevert2016elu}, the scaled exponential linear unit (SELU) \citep{klambauer2017selu}, the Gaussian
error linear unit (GELU) \citep{hendrycks2016gaussian}, the sigmoid linear unit (SiLU, also called Swish)
\citep{ramachandran2018swish}, and Mish \citep{misra2020mish} all pass a nonzero, input-dependent signal on
the negative branch, whereas ReLU passes none and its leaky variant (LeakyReLU) \citep{maas2013rectifier} passes the negative
input with a small constant slope. Smoothing the rectifier has long been argued to ease optimization \citep{gulcehre2017mollifying}, and
recent work continues to tune the negative branch explicitly \citep{guo2024leaky,liu2025tunable}; \citet{guo2024leaky}
in particular relate the LeakyReLU slope to generalization, whereas we connect the negative-branch first derivative to
input-Jacobian sensitivity and control it either through the gate coefficient or through a training penalty. This
negative-branch behavior is exactly the property our analysis isolates. We treat the negative branch as a
controlled knob on the leak, not as a proposed activation: our gating scales an existing activation's
negative branch to isolate the leak, with plain ReLU as the zero-leak reference. The work most directly
related to ours is \citet{bosman2023activation}, who also treat the activation as a source of loss-landscape
variation, but their study differs in scope: it examines three activations (TanH, ReLU,
and ELU) in the hidden layer of single-hidden-layer feed-forward networks (the largest a 784-10-10 MNIST
network of under 8{,}000 weights), and characterizes the landscape with fitness-landscape walks through
weight space rather than evaluating geometry at trained solutions. We fix the optimizer, vary the activation across trained modern networks (ResNet-18/20/56,
WRN-28-10, and ViT-B/16), and ask which geometric quantity tracks the resulting generalization differences.

\textbf{Input-space sensitivity, Jacobian regularization, and robustness.}
\label{sec:rw-input}
A parallel line of work characterizes generalization through the \emph{input}-to-output map rather than the
weights: lower input sensitivity, measured by the Frobenius norm of the input Jacobian, is associated with
better generalization \citep{novak2018sensitivity,sokolic2017robust}. Penalizing this Jacobian norm during
training to reduce sensitivity is established prior art \citep{hoffman2019robust,varga2017gradient}; we
adopt it unchanged for the Jacobian term of our loss and do not claim it as novel. Our loss-side
contribution is instead the mechanism-derived negative-branch leak term, together with the characterization
of how the leak and Jacobian terms trade clean accuracy against robustness. We measure robustness with the
common-corruption benchmarks CIFAR-10-C and CIFAR-100-C \citep{hendrycks2019benchmarking}. Figure~\ref{fig:geometry}
(Appendix~\ref{app:background}) summarizes how weight-space, input-space, and activation-level geometry sit
within the network. Prior work links the activation's second derivative to adversarial robustness \citep{yu2026second}.
To our knowledge, no prior work connects the negative-branch \emph{first} derivative specifically to
input-Jacobian sensitivity. Controlling that derivative, architecturally or through a training penalty, is the
link this paper makes.

\section{Geometric Background: From Loss Landscapes to Activation-Level Quantities}
\label{app:background}
This appendix reviews the geometric objects used in the main text and separates the three levels our
analysis touches.

\begin{figure}[!ht]
\centering
\includegraphics[width=\textwidth]{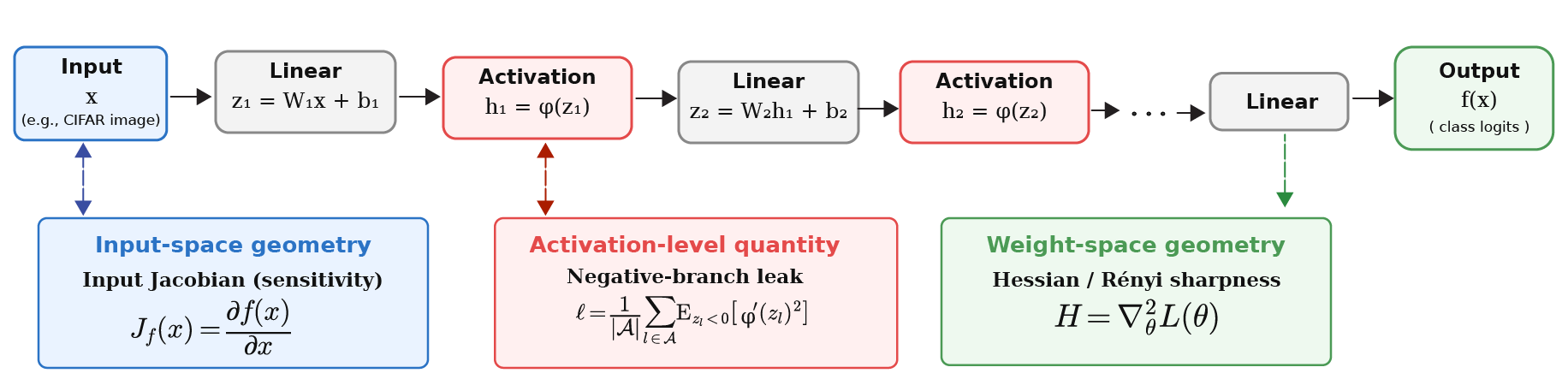}
\caption{The three geometry levels our analysis relates to the generalization gap, and where each lives in the
network. A network maps the input $x$ through affine layers (weights $\theta$) and activations $\varphi$ to
the output $f(x)$. Weight-space curvature (the Hessian and its R\'enyi sharpness) is a property of the weights
$\theta$; the input Jacobian $\lVert \partial f/\partial x\rVert_F$ measures sensitivity to the network input
$x$; and the negative-branch leak measures the activation slope $\varphi'(z_l)$ on the negative pre-activations
$z_l<0$. The pre-activation $z_l$ is internal to the network and is distinct from the network input $x$.}
\label{fig:geometry}
\end{figure}

Figure~\ref{fig:geometry} places each geometric quantity at the level it belongs to: weight-space curvature
at the parameters $\theta$, input-space sensitivity at the network input $x$, and the negative-branch leak at
the internal pre-activations $z_l$. The remainder of this section defines each object in turn.

\subsection{Weight-space curvature and the Hessian}
For parameters $\theta$, the loss Hessian $H=\nabla^2_\theta L_{\mathrm{CE}}$ describes
local curvature of the loss in parameter-space directions; its eigenvalues $\{\lambda_i\}$ are summarized by
the trace and by R\'enyi sharpness (Eq.~\eqref{eq:renyi}). Under the Gauss--Newton decomposition, the loss Hessian is
\begin{equation}
H \;=\; \underbrace{J_\theta^\top\!\big(\nabla^2_{\!f}L_{\mathrm{CE}}\big)J_\theta}_{G\ (\text{from slopes }\varphi')}
\;+\;\underbrace{R}_{(\text{contains all }\varphi''\text{ terms})},
\label{eq:gn}
\end{equation}
where $J_\theta=\partial f/\partial\theta$ is the parameter Jacobian, distinct from the input Jacobian
$\partial f/\partial x$ of Eq.~\eqref{eq:jac}, and $\nabla^2_f L_{\mathrm{CE}}$ is the loss Hessian in output space. The
Gauss--Newton term $G$ carries the activation slope $\varphi'$, while the residual $R$ collects the
parameter-wise second derivatives, including every term in the activation curvature $\varphi''$.

\subsection{Activation derivatives and curvature}
For a scalar activation $\varphi$, the slope $\varphi'$ and the curvature
$\varphi''$ are properties of the function shape. \emph{Activation curvature} $\varphi''$ is distinct from
\emph{weight-space curvature} $H$: the former is a property of the activation, the latter of the trained
loss surface. They are related through the residual term $R$ in the Gauss--Newton decomposition
(Eq.~\eqref{eq:gn}) but are not the same object.
Figure~\ref{fig:appacts} plots $\varphi$, $\varphi'$, and $\varphi''$ for the seven activations.

\subsection{Distinguishing the geometric levels}
Table~\ref{tab:objects} summarizes the objects and the level each belongs to.

\begin{table}[h]\centering
\caption{The geometric objects and the level each belongs to.}
\label{tab:objects}
\begin{tabular}{lll}
\toprule
Object & Meaning & Space / level \\
\midrule
$H=\nabla^2_\theta L_{\mathrm{CE}}$ & loss curvature w.r.t.\ parameters & weight space ($\theta$) \\
$\partial f/\partial x$ & network sensitivity to input & input space ($x$) \\
$z_l$ & input to the activation at layer $l$ & activation level (internal) \\
$\varphi'(z_l)$ & activation slope & activation level \\
$\varphi''(z_l)$ & activation curvature & activation level \\
$\leak$ & mean squared negative-branch slope & activation level \\
$a$ & coefficient controlling the negative branch & activation intervention \\
\bottomrule
\end{tabular}
\end{table}

\section{Activation Functions and Negative-Branch Gating}
\label{app:actshapes}
\begin{figure}[!ht]
\centering
\includegraphics[width=\linewidth]{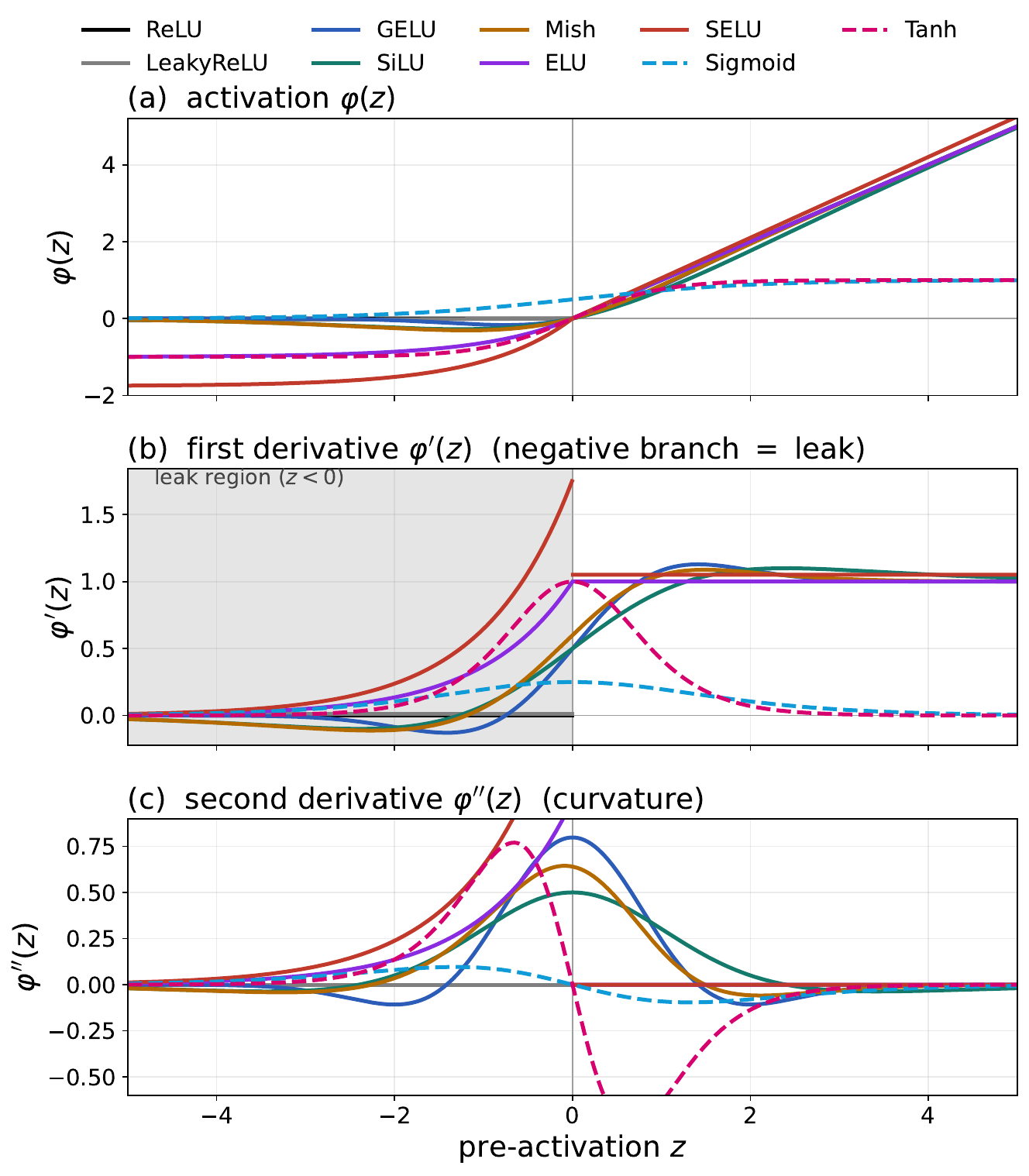}
\caption{The seven activations studied, plus sigmoid and tanh (dashed) for visual context; sigmoid and tanh
are not part of the quantitative activation set ($n{=}7$). \textbf{(a)} $\varphi(z)$. \textbf{(b)} $\varphi'(z)$, with the
negative branch ($z<0$) shaded; this is where the leak is measured. \textbf{(c)} $\varphi''(z)$, the
activation curvature. The line is broken at $z{=}0$ for activations whose first or second derivative is discontinuous there
(ReLU, LeakyReLU, SELU: first derivative; ELU: second derivative). Curves show the exact library activations before output standardization (Appendix~\ref{app:standardization}), with the first derivative taken by
automatic differentiation and the second derivative from it. ReLU and LeakyReLU have zero and constant negative-branch slope respectively,
while the smooth activations carry an input-dependent slope (largest for SELU, consistent with its largest
measured leak in Table~\ref{tab:gatednat}).}
\label{fig:appacts}
\end{figure}

The negative-branch leak of Def.~\ref{def:leak} is a property of the activation's shape, so we plot the
functions directly. Figure~\ref{fig:appacts} shows $\varphi(z)$, its first derivative $\varphi'(z)$, and its second derivative
$\varphi''(z)$ for the seven activations we study, together with sigmoid and tanh for visual context (these
two are not part of the quantitative activation set). The derivative panel is the one that connects to the leak
$\leak=\tfrac{1}{|\mathcal{A}|}\sum_l\mathbb E_{z_l<0}[\varphi'(z_l)^2]$: ReLU is flat ($\varphi'=0$) on the
negative branch, LeakyReLU carries a small constant slope, and the smooth activations carry an
input-dependent slope whose magnitude grows from GELU/SiLU/Mish through ELU to SELU. This ordering matches
the measured leak values in Table~\ref{tab:gatednat} (SELU largest, GELU smallest), so the negative branches
differ substantially rather than being smoothed copies of ReLU.

\begin{figure}[!ht]
\centering
\includegraphics[width=\linewidth]{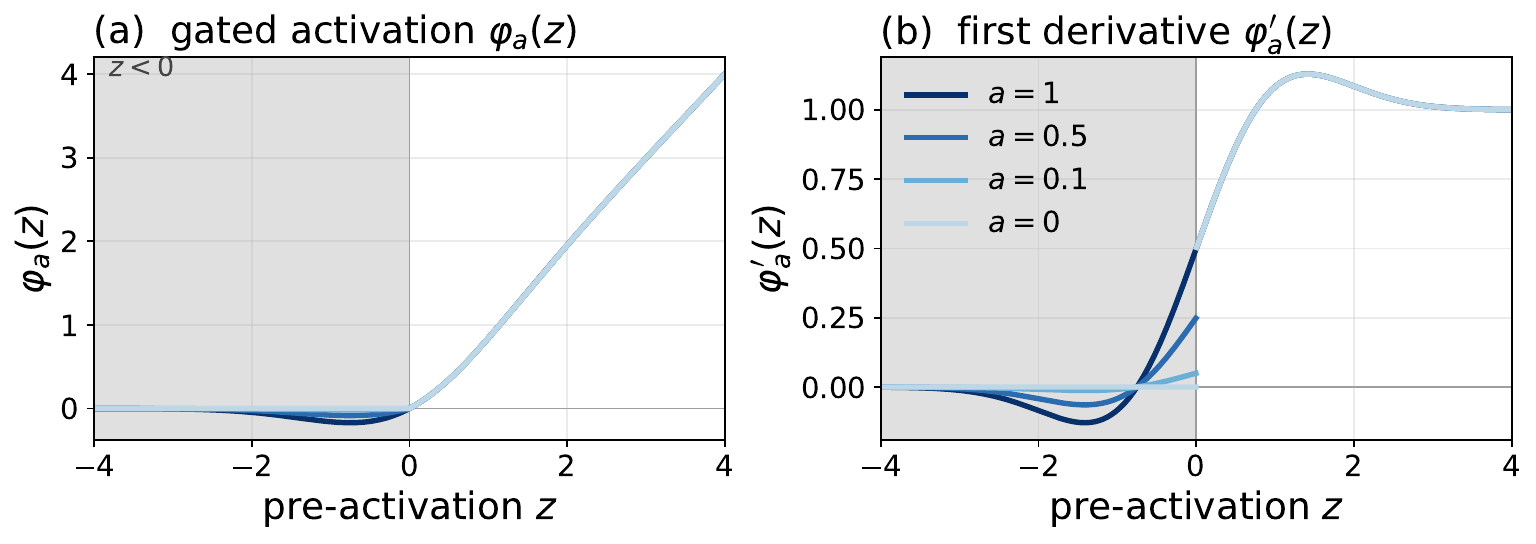}
\caption{The gate of Eq.~\eqref{eq:gate} on GELU at $a\in\{1,0.5,0.1,0\}$. \textbf{(a)} $\varphi_a(z)$ and
\textbf{(b)} $\varphi_a'(z)$: lowering $a$ scales the negative branch (shaded, $z<0$) toward the zero-leak
rectifier while leaving the positive branch unchanged (before output standardization).}
\label{fig:appgating}
\end{figure}

Figure~\ref{fig:appgating} illustrates the gating intervention of Eq.~\eqref{eq:gate} on GELU as a
representative activation. As the coefficient $a$ falls from $1$ to $0$, the negative branch flattens to the
zero-leak rectifier while the positive branch is left unchanged (before output standardization); the corresponding derivative panel shows
$a$ scaling the negative-branch slope $\varphi_a'(z)=a\,\varphi'(z)$ toward zero, together with the slope
jump at the origin, $\varphi'(0)(1-a)=0.5(1-a)$ for GELU, that the mechanism analysis separates from the leak.

\paragraph{Softplus instrument.} The leak-versus-slope-jump control of \S\ref{sec:mechanism} uses a parametric
Softplus, $\mathrm{softplus}_\beta(z)=\tfrac{1}{\beta}\log\!\big(1+e^{\beta z}\big)$, with value
$\mathrm{softplus}_\beta(0)=\tfrac{1}{\beta}\log 2$ at the origin. The shape parameter $\beta$ controls the
negative-branch leak (and also reshapes the positive branch near the origin): larger $\beta$ sharpens the function toward the rectifier, so the leak decreases as
$\beta$ grows. Gating with the coefficient $a$ of Eq.~\eqref{eq:gate} scales the negative branch relative to
this origin value, giving a second, independent route to reduce the leak. Varying $\beta$ and $a$ separately
is what distinguishes the leak from the slope jump at the origin in Table~\ref{tab:grid}.

\subsection{Output standardization}
\label{app:standardization}
In the networks we train from scratch (the ResNets and WRN-28-10), every activation is wrapped so that the size of its outputs is fixed, which removes
differences in activation-output size as a confound when we compare activations or vary the gate coefficient $a$. The pretrained ViT-B/16 is used without this output standardization\rev{, and the correlation grid of \S\ref{sec:kendall} uses the activations in their standard form}. Let $g$
be the scalar activation to be wrapped (the raw activation $\varphi$, or, under the intervention, the gated
activation $g_a$ of Eq.~\eqref{eq:gate}). The standardized activation is the fixed affine map
\begin{equation}
\tilde g(z) \;=\; \frac{g(z)-\mu_g}{\sigma_g},\qquad
\mu_g=\mathbb E_{Z\sim\mathcal N(0,1)}\!\big[g(Z)\big],\quad
\sigma_g=\sqrt{\operatorname{Var}_{Z\sim\mathcal N(0,1)}\!\big[g(Z)\big]},
\label{eq:standardize}
\end{equation}
so that $\tilde g(Z)$ has mean $0$ and variance $1$ when the pre-activation $Z$ is standard normal. Three
points make the operation precise. \textbf{(i) What is standardized.} The first two moments (mean and
standard deviation) of the activation \emph{output}, so the standardized output has unit variance and zero
mean under a standard-normal pre-activation. \textbf{(ii) Over what and when.} The moments are analytic
expectations over $Z\sim\mathcal N(0,1)$, not empirical statistics of the data; they are computed once at
build time by $200$-node Gauss--Hermite quadrature (deterministic; accurate to about $10^{-3}$ for activations with a slope jump at zero, and to $\sim\!10^{-8}$ for smooth activations) and stored as fixed
buffers. They are not learnable and are not running batch statistics, so $\mu_g,\sigma_g$ do not change
during training, and standardization is applied elementwise at every activation layer.
\textbf{(iii) Order relative to gating.} Standardization is applied \emph{after} gating: the network uses
$\tilde g_a(z)=(g_a(z)-\mu_{g_a})/\sigma_{g_a}$, and the moments $\mu_{g_a},\sigma_{g_a}$ are recomputed for
each $a$. The gate itself leaves the positive branch of the base activation exactly unchanged
($g_a(z)=\varphi(z)$ for $z\ge0$; Eq.~\eqref{eq:gate}). The subsequent standardization then applies a single
common affine rescaling to the whole function, so across different $a$ the positive branch is preserved up to
this shared, $a$-dependent rescaling that holds the output moments at mean $0$ and variance $1$. This rescaling multiplies the positive-branch slope by $\sigma_{\varphi_1}/\sigma_{\varphi_a}\ge 1$, ranging at $a{=}0$ from $1.07$ (GELU) through $1.14$ (SiLU, Mish) and $1.35$ (ELU) to $1.63$ (SELU), and $1.00$ for LeakyReLU. The
negative-branch leak is therefore the only property deliberately varied while the output size is matched
across $a$. The leak measured on the trained \rev{gated, standardized} networks \rev{of Table~\ref{tab:gatednat}} matches its analytic $\mathcal N(0,1)$ value within about $0.01$ (at most $3\%$) for every activation (Table~\ref{tab:gatednat})\rev{, although the pre-activations themselves are not standard normal (Appendix~\ref{app:jacdecomp}). In the correlation grid of \S\ref{sec:kendall}, the measured leak orders the seven activations the same way in every setting (ReLU${=}$LeakyReLU${<}$GELU${<}$SiLU${<}$Mish${<}$ELU${<}$SELU). Its value varies with the trained network: for SELU it ranges from $1.08$ to $2.74$ across the 11 settings}.

\revb{\textbf{Proof of Proposition~\ref{prop:branch}.} If $h=c_0+s\,g$ with $s>0$, then $\mu_h=c_0+s\,\mu_g$ and $\sigma_h=s\,\sigma_g$
in Eq.~\eqref{eq:standardize}, so $\tilde h=\tilde g$: standardization removes any positive scaling and any shift. With $a=b_-/b_+$,
$\psi=(1-b_+)\,\varphi(0)+b_+\,\varphi_a$. For $z\ge0$, $\varphi_a(z)=\varphi(z)$ and the right side is
$\varphi(0)+b_+(\varphi(z)-\varphi(0))=\psi(z)$. For $z<0$, $\varphi_a(z)=\varphi(0)+a(\varphi(z)-\varphi(0))$ and the right side is
$\varphi(0)+b_+a(\varphi(z)-\varphi(0))=\varphi(0)+b_-(\varphi(z)-\varphi(0))=\psi(z)$. So $\psi$ is a positive scaling ($s=b_+$) plus a
shift of $\varphi_a$, and $\tilde\psi=\tilde\varphi_a$. $\square$ In our implementation, the standardized activation with the positive
branch halved and the standardized gate at $a{=}2$ agree to machine precision for ELU, SELU and GELU, and scaling the whole function
changes the standardized output by less than $10^{-6}$.}

\section{Geometric Measures and Estimation Details}
\label{app:estimators}

This section records the estimators used for the geometry comparison in Figure~\ref{fig:kendall}. All
measures are evaluated on the same trained checkpoints for a given dataset and architecture. The correlation
analysis uses signed Kendall's $\tau$ across the standard activation functions, with $n=7$ activations unless marked otherwise.

\subsection{Weight-space measures}
\label{app:weightestimators}
The Hessian trace and R\'enyi sharpness are both estimated from the Hessian spectrum with stochastic Lanczos quadrature (SLQ)
\citep{ubaru2017slq}, using $50$ Lanczos draws of $15$ steps each on a fixed $2000$-example training subset (Hessian batch size $128$, augmentation off). A Lanczos draw that fails the eigendecomposition step is skipped rather than used as
a numerical value. The comparison also includes the parameter norm $\lVert\theta\rVert_2^2$, the Fisher--Rao norm $(\mathrm{depth}{+}1)^2\,\mathbb E_x[(\theta^\top\nabla_\theta L_{\mathrm{CE}})^2]$, and PAC-Bayes sharpness $\lVert\theta\rVert_2^2/(4\sigma^2)$ with $\sigma$ from a magnitude search (all three following the catalogue of \citealp{jiang2020fantastic}), and
the loss increase under SAM and ASAM perturbations. The $\ell_2$ and $\ell_\infty$ variants differ in the perturbation ball used for the
one-step worst-case ascent: the $\ell_2$ step is $\epsilon=\rho\,\nabla L_{\mathrm{CE}}/\lVert\nabla L_{\mathrm{CE}}\rVert_2$ and the $\ell_\infty$
step is $\epsilon=\rho\,\operatorname{sign}(\nabla L_{\mathrm{CE}})$, where $\rho$ is the radius; ASAM uses
the scale-invariant forms $\epsilon=\rho\,T_\theta^2\,\nabla L_{\mathrm{CE}}/\lVert T_\theta\nabla L_{\mathrm{CE}}\rVert_2$ and
$\epsilon=\rho\,|\theta|\operatorname{sign}(\nabla L_{\mathrm{CE}})$ with $T_\theta=|\theta|$. For a given radius, the measure is the resulting loss increase
$L_{\mathrm{CE}}(\theta{+}\epsilon)-L_{\mathrm{CE}}(\theta)$.

The radius $\rho$ ranges over the thirteen-point grid from $10^{-6}$ to $1.0$ used by \citet{renyi2026}. Because
the SAM/ASAM radius and the R\'enyi order $\alpha\in\{0.5,1.5\}$ are free settings of these baseline measures,
we report each of them at the value (radius, or $\alpha$) that gives the strongest rank correlation $|\tau|$ with
the generalization gap in each setting. \rev{\citet{renyi2026} likewise report the order $\alpha$ that gives the highest correlation (their Section~5.2).} This selection favors the weight-space baselines, since our leak and
input-Jacobian measures have no such free parameter to tune; even so, the leak tracks the gap more consistently
than the best-tuned R\'enyi sharpness.

\subsection{Input-space and activation-level measures}
\label{app:inputestimators}
For the geometry comparison, the input-Jacobian quantity in Eq.~\eqref{eq:jac} is computed exactly as the Frobenius norm of the logit-input Jacobian for each input (the square root of the summed squared gradients over all output logits and input dimensions), averaged over $400$ held-out inputs (training instead uses a single Rademacher probe per step, \S\ref{sec:method}). The negative-branch leak in
Eq.~\eqref{eq:leak} uses the analytic first derivative of each of the seven activations (and the Softplus instrument) and averages the
squared derivative over negative pre-activations on $200$ held-out inputs, with equal weighting across activation layers.

\subsection{Landscape roughness and the composite measure}
\label{app:roughness}
Landscape roughness is the generalized Hurst exponent $h(2)$ of loss profiles sampled along $6$ random
rays from the trained solution ($512$ points per ray, radius $0.4$, loss evaluated on $1000$ training examples), estimated by order-$1$ multifractal detrended fluctuation analysis over $18$ scales with $q\in\{-5,-3,-2,-1,2,3,5\}$; a lower $h(2)$ indicates a rougher landscape. The weighted G+C+R
quantity combines the loss-gradient norm ($G$), R\'enyi sharpness at $\alpha{=}0.5$ ($C$), and the roughness $h(2)$ ($R$) by ordinary least squares. Its weights are fit with leave-one-out
cross-validation and the reported $\tau$ is computed over the held-out predictions, because the correlation set contains only a small number
of activation conditions.

\section{Experimental Protocol and Additional Settings}
\label{app:datasets}
The main experiments use CIFAR-10 and CIFAR-100, with TinyImageNet included in the geometry-correlation
breadth. Architectures include ResNet-18, ResNet-20, ResNet-34, ResNet-56, and WRN-28-10 in the reported
experiments. The base stochastic-gradient training configuration follows that of \citet{renyi2026}:
momentum $0.9$, initial learning rate $0.1$, weight decay $5\times10^{-4}$, a 10-epoch linear warm-up followed
by cosine decay, 200 epochs, and batch size 128. WRN-28-10 uses batch size 64. The ResNet-18 gating runs use
weight decay $1\times10^{-4}$, as recorded in Table~\ref{tab:hpo-base}.

\rev{Performance tables report the best-epoch checkpoint (Appendix~\ref{app:protocol}).} The geometry/generalization correlation uses the
last-epoch train-minus-test generalization gap\rev{; the loss gap of \citet{renyi2026} and the re-evaluated gaps (training accuracy and loss recomputed with the final network at inference, without data augmentation) are in Table~\ref{tab:kendall-targets}}. Gate
coefficients and loss strengths are selected using held-out validation data\rev{, never on the test set}. CIFAR-10-C and CIFAR-100-C robustness is reported as mean corruption accuracy
over 13 corruptions and five severities for the checkpoints evaluated in the robustness experiments.

\textbf{Additional architectures and datasets.} TinyImageNet-200 uses ResNet-18 at $64{\times}64$ resolution
with the TinyImageNet recipe of \citet{renyi2026} (learning rate $0.2$, weight decay $1\times10^{-4}$, batch size $128$,
$200$ epochs). ResNet-50 uses the same CIFAR recipe as the other from-scratch ResNets (learning rate $0.1$,
weight decay $5\times10^{-4}$, batch size $128$). The Vision Transformer is a torchvision ViT-B/16 pretrained on
ImageNet-1K and fine-tuned for $20$ epochs (learning rate $0.01$, weight decay $5\times10^{-4}$, batch size
$128$) on CIFAR images upsampled to $224{\times}224$ with CIFAR normalization, following \citet{renyi2026}. For
the cross-activation correlation rows, the encoder-MLP GELU is replaced by each candidate activation, used
without standardization (\S\ref{sec:geometry}). The ViT-B/16 and
CIFAR-10/ResNet-50 correlation rows use $n{=}5$ activations (ReLU, LeakyReLU, GELU, SiLU, Mish), the others
$n{=}7$ (adding ELU and SELU).

\section{Full Geometry-Correlation Results}
\label{app:sensitivity}
Figure~\ref{fig:kendall} presents the compact main-paper comparison. Table~\ref{tab:kendall-full} gives the
broader signed Kendall's $\tau$ results across the available dataset and architecture settings. Each
coefficient ranks a geometric measure against the generalization gap across activation conditions. Positive
and negative signs therefore encode direction, not merely correlation strength.

\begin{table*}[t]
\centering
\scriptsize
\setlength{\tabcolsep}{1.9pt}
\caption{\textbf{Full activation-induced geometry correlation grid.} Signed Kendall's $\tau$ between each
measure and the last-epoch generalization gap. The standard convolutional-network rows use seven standard
activation functions ($n=7$); rows with a different activation count are marked. R\'enyi is the weight-space
measure of \citet{renyi2026}. G+C+R is the leave-one-out-cross-validated weighted gradient, curvature, and roughness
composite. \rev{The grid reports all 13 measures of Figure~\ref{fig:kendall} on all 11 settings (73 models). Columns: Hessian trace,
parameter norm, Fisher--Rao norm (F--R), PAC-Bayes flatness (PAC-B.), SAM and ASAM sharpness in $\ell_2$ and $\ell_\infty$ (SAM$_2$,
SAM$_\infty$, ASAM$_2$, ASAM$_\infty$), landscape roughness (Rough.), the leak, and the input Jacobian (Jac.). For R\'enyi and SAM/ASAM the
variant with the larger $|\tau|$ is shown (Appendix~\ref{app:estimators}). The last row is the mean over the 11 settings.
Table~\ref{tab:kendall-targets} gives grid-level tests for four generalization targets, and Table~\ref{tab:kendall-pvals} the exact
per-setting $p$-values for all 13 measures. Table~\ref{tab:kendall-persetting} adds Spearman's $\rho$ and bootstrap intervals for all 13 measures. Appendix~\ref{app:protocol} describes the grid protocol.}}
\label{tab:kendall-full}
\ifrevhl\color{blue}\fi
\begin{tabular}{l*{13}{r}}
\toprule
Setting & R\'enyi & Trace & Param. & F--R & PAC-B. & SAM$_2$ & SAM$_\infty$ & ASAM$_2$ & ASAM$_\infty$ & Rough. & Leak & Jac. & G+C+R\\
\midrule
CIFAR-10 / ResNet-34 & \revb{${+}0.05$} & \revb{${+}0.90$} & ${+}0.52$ & \revb{${+}0.71$} & \revb{${+}0.33$} & \revb{${+}1.00$} & ${+}0.90$ & ${+}1.00$ & ${+}0.90$ & ${+}0.81$ & \revb{${+}0.90$} & \revb{${+}0.90$} & \revb{${+}0.81$}\\
CIFAR-10 / ViT-B/16 ($n=5$) & \revb{${-}0.60$} & ${+}0.60$ & \revb{${+}0.60$} & \revb{${-}0.20$} & \revb{${+}0.80$} & \revb{${+}0.40$} & \revb{${-}0.80$} & ${+}0.60$ & \revb{${-}0.80$} & ${-}0.20$ & ${+}0.60$ & ${+}0.60$ & \revb{${-}0.60$}\\
CIFAR-100 / ResNet-18 & \revb{${+}0.33$} & \revb{${+}0.81$} & ${+}0.90$ & \revb{${+}0.81$} & \revb{${+}0.90$} & \revb{${+}0.90$} & \revb{${+}0.90$} & \revb{${+}0.90$} & \revb{${+}1.00$} & \revb{${+}0.33$} & ${+}0.90$ & \revb{${+}0.71$} & \revb{${+}0.52$}\\
CIFAR-100 / ResNet-34 & \revb{${+}0.33$} & ${+}0.81$ & ${+}1.00$ & \revb{${+}0.81$} & \revb{${+}0.24$} & \revb{${+}1.00$} & \revb{${+}0.90$} & \revb{${+}0.90$} & \revb{${+}1.00$} & ${+}0.05$ & \revb{${+}0.90$} & \revb{${+}0.81$} & \revb{${+}0.52$}\\
TinyImageNet / ResNet-18 & \revb{${+}0.24$} & ${+}0.81$ & ${+}0.81$ & \revb{${+}0.62$} & ${+}0.71$ & ${+}0.90$ & ${+}0.81$ & ${+}0.90$ & ${+}0.81$ & \revb{${+}0.43$} & ${+}0.81$ & ${+}0.14$ & \revb{${+}0.33$}\\
CIFAR-10 / ResNet-20 & ${+}0.52$ & ${-}0.43$ & ${+}0.05$ & ${-}0.24$ & ${-}0.24$ & ${-}0.33$ & ${-}0.24$ & ${-}0.24$ & ${-}0.24$ & ${-}0.33$ & ${-}0.24$ & ${-}0.43$ & ${+}0.52$\\
CIFAR-10 / ResNet-50 ($n=5$) & ${+}0.40$ & ${+}1.00$ & ${+}0.80$ & ${+}0.60$ & ${-}0.40$ & ${+}0.80$ & ${-}0.80$ & ${+}0.80$ & ${+}0.80$ & ${+}0.80$ & ${+}0.60$ & ${+}0.80$ & ${+}0.40$\\
CIFAR-10 / ResNet-56 & ${-}0.14$ & ${+}0.90$ & ${+}0.62$ & ${+}0.52$ & ${+}0.52$ & ${+}0.81$ & ${+}0.71$ & ${+}0.81$ & ${+}0.81$ & ${-}0.24$ & ${+}0.81$ & ${+}0.33$ & ${+}0.24$\\
CIFAR-10 / WRN-28-10 & ${-}0.33$ & ${+}0.81$ & ${+}0.81$ & ${+}0.90$ & ${+}0.43$ & ${+}0.81$ & ${+}0.71$ & ${+}0.81$ & ${+}0.81$ & ${+}0.71$ & ${+}0.90$ & ${+}1.00$ & ${+}0.71$\\
CIFAR-100 / ResNet-20 & ${-}0.33$ & ${-}0.33$ & ${-}0.14$ & ${-}0.43$ & ${-}0.71$ & ${-}0.71$ & ${-}0.71$ & ${-}0.81$ & ${-}0.81$ & ${-}0.71$ & ${-}0.43$ & ${-}0.14$ & ${+}0.90$\\
CIFAR-100 / ResNet-56 & ${+}0.24$ & ${-}0.14$ & ${+}0.62$ & ${-}0.33$ & ${-}0.05$ & ${-}0.24$ & ${+}0.24$ & ${-}0.62$ & ${-}0.33$ & ${+}0.52$ & ${-}0.14$ & ${-}0.71$ & ${+}0.43$\\
\midrule
Mean over 11 settings & \revb{${+}0.06$} & \revb{${+}0.52$} & \revb{${+}0.60$} & \revb{${+}0.34$} & \revb{${+}0.23$} & \revb{${+}0.49$} & \revb{${+}0.24$} & ${+}0.46$ & \revb{${+}0.36$} & \revb{${+}0.20$} & \revb{${+}0.51$} & \revb{${+}0.37$} & \revb{${+}0.44$}\\
\bottomrule
\end{tabular}
\end{table*}

The broader grid reinforces the setting dependence visible in the main figure. No measure has a fixed sign
or uniformly large magnitude across every row. The activation-level leak and input Jacobian are strong in
several settings, while some ResNet-20 and ResNet-56 settings produce weak or reversed relationships for
multiple measures. This is why the main claim is scoped to activation-induced variation in the evaluated
settings rather than stated as a universal ordering of geometric measures.

\begin{table}[!ht]
\ifrevhl\color{blue}\fi
\centering
\small
\setlength{\tabcolsep}{4pt}
\caption{\textbf{Grid-level correlation under four generalization targets.} Mean Kendall $\tau$ of each of the 13 measures over the 11
settings of Table~\ref{tab:kendall-full} (73 models, one model per activation, last-epoch checkpoint). In parentheses is the one-sided permutation $p$-value of the mean, from
5{,}000 permutations of the gaps within each setting. For G+C+R the composite is refit on every permutation. Accuracy and loss gaps use the
last-epoch training log. The re-evaluated gaps recompute training accuracy and loss with the final network at inference, without data augmentation. For R\'enyi
sharpness and SAM/ASAM, each setting uses the variant with the larger $|\tau|$ against that target. Per-setting values for the loss gap are in
Figure~\ref{fig:kendall-lossgap}.}
\label{tab:kendall-targets}
\begin{tabular}{lcccc}
\toprule
Measure & Acc.\ gap & Loss gap & Re-evaluated acc.\ gap & Re-evaluated loss gap\\
\midrule
R\'enyi sharpness & \revb{${+}0.06$} (\revb{0.263}) & \revb{${+}0.01$} (\revb{0.458}) & \revb{${+}0.06$} (\revb{0.300}) & \revb{${+}0.02$} (\revb{0.409})\\
Trace & \revb{${+}0.52$} (\revb{${<}0.001$}) & ${+}0.30$ (0.002) & \revb{${+}0.56$} (\revb{${<}0.001$}) & ${+}0.40$ (${<}0.001$)\\
Parameter norm & \revb{${+}0.60$} (\revb{${<}0.001$}) & \revb{${+}0.51$} (\revb{${<}0.001$}) & \revb{${+}0.63$} (\revb{${<}0.001$}) & \revb{${+}0.60$} (\revb{${<}0.001$})\\
Fisher--Rao & \revb{${+}0.34$} (\revb{${<}0.001$}) & \revb{${+}0.15$} (\revb{0.064}) & \revb{${+}0.38$} (\revb{${<}0.001$}) & \revb{${+}0.26$} (\revb{0.007})\\
PAC-Bayes (flat) & \revb{${+}0.23$} (\revb{0.011}) & \revb{${+}0.18$} (\revb{0.036}) & \revb{${+}0.25$} (\revb{0.006}) & \revb{${+}0.21$} (\revb{0.018})\\
SAM-$\ell_2$ & \revb{${+}0.49$} (\revb{${<}0.001$}) & \revb{${+}0.19$} (\revb{0.031}) & \revb{${+}0.52$} (\revb{${<}0.001$}) & \revb{${+}0.25$} (\revb{0.008})\\
SAM-$\ell_\infty$ & \revb{${+}0.24$} (\revb{0.010}) & \revb{${+}0.15$} (\revb{0.067}) & \revb{${+}0.28$} (\revb{0.003}) & \revb{${+}0.11$} (\revb{0.136})\\
ASAM-$\ell_2$ & ${+}0.46$ (${<}0.001$) & \revb{${+}0.19$} (\revb{0.029}) & \revb{${+}0.51$} (\revb{${<}0.001$}) & \revb{${+}0.30$} (\revb{0.001})\\
ASAM-$\ell_\infty$ & \revb{${+}0.36$} (\revb{${<}0.001$}) & \revb{${+}0.07$} (\revb{0.241}) & \revb{${+}0.40$} (\revb{${<}0.001$}) & \revb{${+}0.13$} (\revb{0.096})\\
Roughness & \revb{${+}0.20$} (\revb{0.029}) & \revb{${+}0.18$} (\revb{0.036}) & \revb{${+}0.20$} (\revb{0.026}) & \revb{${+}0.18$} (\revb{0.038})\\
Leak & \revb{${+}0.51$} (\revb{${<}0.001$}) & \revb{${+}0.32$} (\revb{${<}0.001$}) & ${+}0.55$ (${<}0.001$) & \revb{${+}0.41$} (\revb{${<}0.001$})\\
Input Jacobian & \revb{${+}0.37$} (\revb{${<}0.001$}) & \revb{${+}0.17$} (\revb{0.041}) & \revb{${+}0.38$} (\revb{${<}0.001$}) & \revb{${+}0.26$} (\revb{0.004})\\
G+C+R & \revb{${+}0.44$} (\revb{${<}0.001$}) & \revb{${+}0.29$} (\revb{${<}0.001$}) & \revb{${+}0.42$} (\revb{${<}0.001$}) & ${+}0.31$ (${<}0.001$)\\
\bottomrule
\end{tabular}
\end{table}

\begin{figure}[!ht]
\centering
\includegraphics[width=0.78\textwidth]{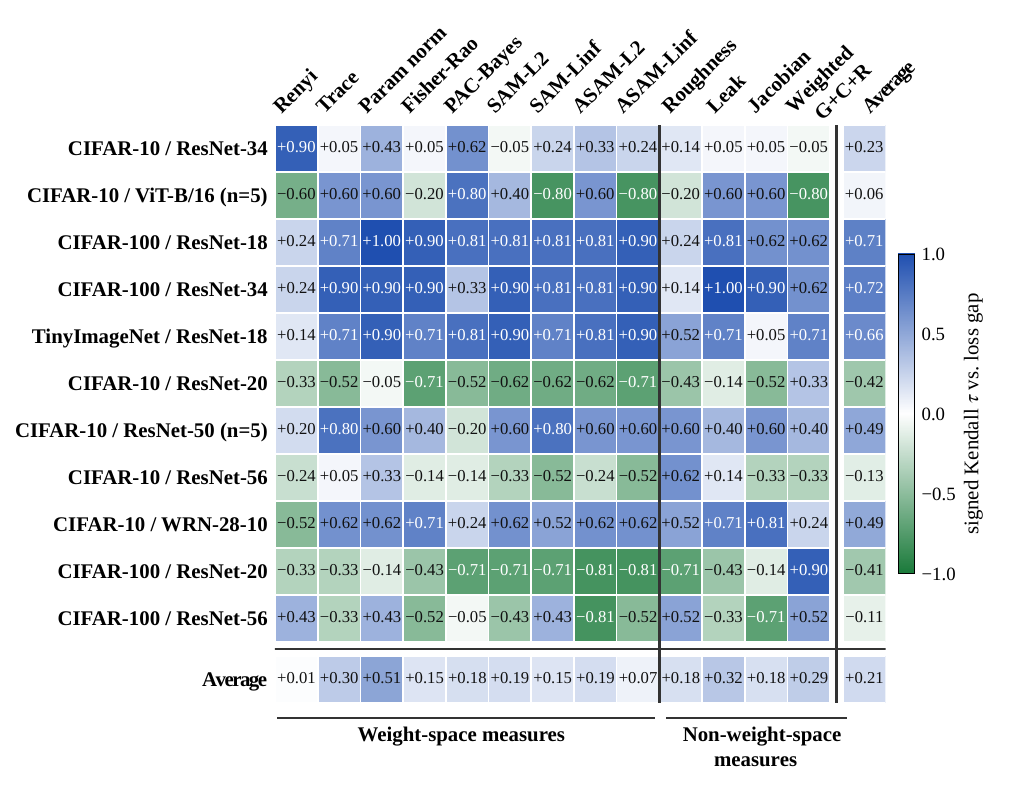}%
\caption{\rev{\textbf{Correlation grid against the loss gap.} Signed Kendall $\tau$ between each measure and the loss gap (test loss minus
training loss, last epoch, one model per activation) under activation variation, for all 11 settings of Table~\ref{tab:kendall-full} and the 13 measures of
Figure~\ref{fig:kendall}, in the same layout as Figure~\ref{fig:kendall}. The final row is each measure's mean over the settings, and the final
column each setting's mean over the measures. For R\'enyi and SAM/ASAM the variant with the larger $|\tau|$ against the loss gap is shown.
\revb{R\'enyi sharpness has the lowest mean of the 13 measures (${+}0.01$).}}}
\label{fig:kendall-lossgap}
\end{figure}

\begin{table}[!ht]
\centering
\small
\setlength{\tabcolsep}{3.5pt}
\ifrevhl\color{blue}\fi
\caption{\textbf{Seeds and optimizers on the activation axis} (CIFAR-100/ResNet-18, seven activations, last-epoch accuracy gap).
Kendall $\tau$ with the exact permutation $p$ over all $7!$ orderings in parentheses. SGD seed 0 is the CIFAR-100/ResNet-18 row of
Table~\ref{tab:kendall-full}. Across the three SGD seeds the gap of an activation varies by \revb{$0.25$} points (mean SD), against a spread of $5.04$ points across the seven activations, so the ranking is driven by the activation, not by the seed. SAM uses $\rho{=}0.05$; AdamW uses learning rate $10^{-3}$ and weight decay $0.05$. Under AdamW the activation
changes the gap little (the seven gaps span $2.1$ points, against about $5$ under SGD), so the ranking is less determined.}
\label{tab:kendall-seeds-opt}
\begin{tabular}{lccccc}
\toprule
Setting & R\'enyi & Leak & Jacobian & Trace & Param.\\
\midrule
SGD, seed 0 & \revb{${+}0.33$} (\revb{0.19}) & ${+}0.90$ (0.001) & \revb{${+}0.71$} (\revb{0.015}) & \revb{${+}0.81$} (\revb{0.005}) & ${+}0.90$ (0.001)\\
SGD, seed 1 & ${+}0.33$ (0.19) & ${+}1.00$ (${<}0.001$) & ${+}0.62$ (0.035) & ${+}0.90$ (0.001) & ${+}0.81$ (0.005)\\
SGD, seed 2 & ${+}0.52$ (0.07) & ${+}0.81$ (0.005) & ${+}0.81$ (0.005) & ${+}0.52$ (0.07) & ${+}0.52$ (0.07)\\
\emph{SGD, mean} & \revb{${+}0.40$} & ${+}0.90$ & \revb{${+}0.71$} & \revb{${+}0.75$} & ${+}0.75$\\
\midrule
SAM & ${+}0.52$ (0.07) & ${+}1.00$ (${<}0.001$) & ${+}0.81$ (0.005) & ${+}0.81$ (0.005) & ${+}0.81$ (0.005)\\
AdamW & ${-}0.33$ (0.88) & ${+}0.05$ (0.50) & ${+}0.62$ (0.035) & ${+}0.71$ (0.015) & ${+}0.14$ (0.39)\\
\bottomrule
\end{tabular}
\end{table}

\begin{table}[!ht]
\centering
\small
\setlength{\tabcolsep}{3.5pt}
\ifrevhl\color{blue}\fi
\caption{\textbf{Positive control: the optimizer axis.} The 72 six-optimizer models of Table~\ref{tab:main} (SGD, SAM, ASAM, RSAM,
FSAM, SSAM; GELU; three seeds), measured with the same estimators as the activation grid (last-epoch checkpoints). Each group holds the six models of one
architecture, dataset and seed, which differ only in the optimizer. Columns 2--5: Kendall $\tau$ against the accuracy gap, mean over the
three seeds. Last two columns: mean over all 12 groups, with the two-sided permutation $p$ (gaps shuffled within groups). R\'enyi sharpness
recovers the strong association reported by \citet{renyi2026}. On the activation axis the same estimator gives \revb{${+}0.06$}
(Table~\ref{tab:kendall-targets}). R\'enyi sharpness is shown at $\alpha{=}1.5$, the stronger of the two orders here; $\alpha{=}0.5$ gives a mean of ${+}0.19$ (accuracy gap) and ${+}0.16$ (loss gap).}
\label{tab:sixopt-tau}
\begin{tabular}{lcccccc}
\toprule
Measure & \shortstack{CIFAR-10\\ResNet-20} & \shortstack{CIFAR-10\\ResNet-56} & \shortstack{CIFAR-100\\ResNet-20} & \shortstack{CIFAR-100\\ResNet-56} & Acc.\ gap & Loss gap\\
\midrule
R\'enyi sharpness ($\alpha{=}1.5$) & ${+}0.64$ & ${+}0.78$ & ${+}0.51$ & ${+}0.73$ & ${+}0.67$ (${<}0.001$) & ${+}0.66$ (${<}0.001$)\\
Input Jacobian & ${+}0.87$ & ${+}0.51$ & ${+}0.91$ & ${+}0.51$ & ${+}0.70$ (${<}0.001$) & ${+}0.69$ (${<}0.001$)\\
Leak & ${+}0.51$ & ${+}0.60$ & ${+}0.56$ & ${+}0.24$ & ${+}0.48$ (${<}0.001$) & ${+}0.47$ (${<}0.001$)\\
Trace & ${+}0.07$ & ${-}0.29$ & ${+}0.78$ & ${+}0.60$ & ${+}0.29$ (0.007) & ${+}0.30$ (0.004)\\
Param.\ norm & ${-}0.87$ & ${-}0.78$ & ${-}0.87$ & ${-}0.78$ & ${-}0.82$ (${<}0.001$) & ${-}0.86$ (${<}0.001$)\\
\bottomrule
\end{tabular}
\end{table}

\begin{table}[!ht]
\centering
\small
\setlength{\tabcolsep}{3.5pt}
\ifrevhl\color{blue}\fi
\caption{\textbf{One predictor across both axes.} A linear predictor of the last-epoch gap is fit on 14 settings and scored on the
held-out setting by Kendall $\tau$ (leave-one-setting-out, 15 settings, 145 models). \emph{Activation axis} (11 settings): the settings of
Table~\ref{tab:kendall-full}. They are trained with SGD, and the activation varies over ReLU, LeakyReLU, GELU, SiLU, Mish, ELU and SELU (the
first five for ViT-B/16 and ResNet-50); 73 models. \emph{Optimizer axis} (4 settings): ResNet-20 and ResNet-56 on CIFAR-10 and CIFAR-100 with
GELU. The optimizer varies over SGD, SAM, ASAM, RSAM, FSAM and SSAM, with three seeds each (18 models per setting; Table~\ref{tab:sixopt-tau}).
Within each setting the features and the gap are standardized, so only the ordering within a setting is used. Columns give the mean
held-out $\tau$ over the 11 activation settings, the 4 optimizer settings, and all 15 settings. The one-sided permutation $p$ for all 15
settings shuffles the gaps within settings and repeats the whole procedure $1{,}000$ times ($p{=}0.001$ is the smallest attainable value).
Weights are the coefficients of the fit on all 15 settings (accuracy gap; standardized features). The Jacobian enters as $\log\|J\|_F$.
R\'enyi sharpness is shown for both $\alpha$. Combinations use $\alpha{=}1.5$, the variant that predicts on the optimizer axis
(Table~\ref{tab:sixopt-tau}); with $\alpha{=}0.5$ every combination changes by at most $0.06$. The leak and the input Jacobian predict on
both axes; trace weakens on the optimizer axis, and parameter norm reverses sign between them. \revb{The rows below the second rule combine further measures: every combination that contains the input Jacobian predicts on both axes (${+}0.42$ to ${+}0.45$ over all 15 settings), while the weight-space measures combined without it do not (Trace + Param.\ norm ${+}0.04$, $p{=}0.378$; R\'enyi + Trace + Param.\ norm ${+}0.03$, $p{=}0.423$).}}
\label{tab:combined}
\resizebox{\textwidth}{!}{%
\begin{tabular}{lccccccl}
\toprule
& \multicolumn{3}{c}{Accuracy gap} & \multicolumn{3}{c}{Loss gap} & \\
\cmidrule(lr){2-4}\cmidrule(lr){5-7}
Measures combined & Activation (11) & Optimizer (4) & All 15 ($p$) & Activation (11) & Optimizer (4) & All 15 ($p$) & Weights (acc.\ gap)\\
\midrule
R\'enyi sharpness ($\alpha{=}0.5$) & ${+}0.15$ & ${+}0.16$ & \revb{${+}0.15$} (\revb{0.061}) & \revb{${+}0.19$} & ${+}0.14$ & \revb{${+}0.18$} (\revb{0.026}) & R \revb{$0.25$}\\
R\'enyi sharpness ($\alpha{=}1.5$) & \revb{${-}0.05$} & ${+}0.58$ & \revb{${+}0.12$} (\revb{0.118}) & \revb{${-}0.15$} & ${+}0.58$ & \revb{${+}0.04$} (\revb{0.430}) & R $0.25$\\
Trace & \revb{${+}0.52$} & ${+}0.22$ & \revb{${+}0.44$} (\revb{0.001}) & ${+}0.30$ & ${+}0.25$ & \revb{${+}0.28$} (\revb{0.001}) & T $0.30$\\
Parameter norm & \revb{${-}0.60$} & ${+}0.71$ & \revb{${-}0.25$} (\revb{0.975}) & \revb{${-}0.51$} & ${+}0.76$ & \revb{${-}0.17$} (\revb{0.890}) & P ${-}0.13$\\
Input Jacobian & ${+}0.37$ & ${+}0.63$ & ${+}0.44$ (0.001) & \revb{${+}0.17$} & ${+}0.64$ & \revb{${+}0.30$} (\revb{0.001}) & J \revb{$0.63$}\\
Leak & \revb{${+}0.51$} & ${+}0.40$ & \revb{${+}0.48$} (\revb{0.001}) & \revb{${+}0.32$} & ${+}0.42$ & \revb{${+}0.35$} (\revb{0.001}) & L \revb{$0.42$}\\
\midrule
R\'enyi + Jacobian & \revb{${+}0.36$} & \revb{${+}0.63$} & \revb{${+}0.43$} (\revb{0.001}) & \revb{${+}0.17$} & ${+}0.66$ & \revb{${+}0.30$} (\revb{0.001}) & R \revb{$0.07$}, J \revb{$0.61$}\\
Jacobian + Leak & \revb{${+}0.33$} & \revb{${+}0.66$} & \revb{${+}0.42$} (\revb{0.001}) & \revb{${+}0.13$} & \revb{${+}0.69$} & \revb{${+}0.28$} (\revb{0.002}) & J \revb{$0.56$}, L \revb{$0.17$}\\
R\'enyi + Jacobian + Leak & \revb{${+}0.34$} & \revb{${+}0.65$} & \revb{${+}0.42$} (\revb{0.001}) & \revb{${+}0.12$} & \revb{${+}0.70$} & \revb{${+}0.27$} (\revb{0.002}) & R \revb{${-}0.02$}, J \revb{$0.56$}, L \revb{$0.18$}\\
All five & \revb{${+}0.33$} & \revb{${+}0.55$} & \revb{${+}0.39$} (\revb{0.001}) & \revb{${+}0.13$} & ${+}0.58$ & \revb{${+}0.25$} (\revb{0.003}) & R \revb{${-}0.02$}, J \revb{$0.57$}, L \revb{$0.30$}, T \revb{${-}0.16$}, P \revb{$0.01$}\\
\midrule
\revb{Trace + Jacobian} & \revb{${+}0.37$} & \revb{${+}0.64$} & \revb{${+}0.45$ (0.001)} & \revb{${+}0.17$} & \revb{${+}0.62$} & \revb{${+}0.29$ (0.001)} & \revb{T $0.06$, J $0.61$}\\
\revb{Trace + Jacobian + Leak} & \revb{${+}0.37$} & \revb{${+}0.59$} & \revb{${+}0.43$ (0.001)} & \revb{${+}0.17$} & \revb{${+}0.62$} & \revb{${+}0.29$ (0.001)} & \revb{T ${-}0.15$, J $0.56$, L $0.29$}\\
\revb{Param.\ norm + Jacobian + Leak} & \revb{${+}0.34$} & \revb{${+}0.63$} & \revb{${+}0.42$ (0.001)} & \revb{${+}0.14$} & \revb{${+}0.69$} & \revb{${+}0.29$ (0.001)} & \revb{P ${-}0.01$, J $0.55$, L $0.17$}\\
\revb{Trace + Param.\ norm} & \revb{${-}0.06$} & \revb{${+}0.32$} & \revb{${+}0.04$ (0.378)} & \revb{${-}0.21$} & \revb{${+}0.40$} & \revb{${-}0.05$ (0.704)} & \revb{T $0.32$, P ${-}0.17$}\\
\revb{R\'enyi + Trace + Param.\ norm} & \revb{${-}0.07$} & \revb{${+}0.30$} & \revb{${+}0.03$ (0.423)} & \revb{${-}0.27$} & \revb{${+}0.40$} & \revb{${-}0.09$ (0.813)} & \revb{R $0.07$, T $0.29$, P ${-}0.14$}\\
\bottomrule
\end{tabular}}
\end{table}

\begin{table}[!ht]
\centering
\small
\setlength{\tabcolsep}{3pt}
\ifrevhl\color{blue}\fi
\caption{\textbf{Layer-wise R\'enyi sharpness on the activation axis.} For every convolution and linear layer, the R\'enyi sharpness of
that layer's Hessian block (the layer-wise quantity of \citet{renyi2026}), estimated by stochastic Lanczos quadrature on the same
2{,}000 training images as the global measure (last-epoch checkpoints). The estimator matches an exact Hessian and PyHessian~\citep{yao2020pyhessian} on small networks. 63 models (the nine
settings of Table~\ref{tab:kendall-full} with all seven activations). Per setting: Kendall $\tau$ of the layer-averaged R\'enyi sharpness
with the exact two-sided permutation $p$, the share of layers with a significant positive per-layer $\tau$ ($p<0.05$), and global R\'enyi
$\tau$ from Table~\ref{tab:kendall-full}. The last row gives the mean over settings with the one-sided grid-level permutation $p$. As for the global measure, $\alpha\in\{0.5,1.5\}$ is the one with the larger $|\tau|$ in each
setting, which favours R\'enyi sharpness. On the same nine settings
the mean $\tau$ of the leak is \revb{${+}0.49$} (accuracy gap) and \revb{${+}0.28$} (loss gap). For the input Jacobian it is \revb{${+}0.29$} and \revb{${+}0.08$}, for trace ${+}0.46$ and \revb{${+}0.21$}, and for parameter norm ${+}0.58$ and \revb{${+}0.49$}.}
\label{tab:layerwise-renyi}
\begin{tabular}{lccccccc}
\toprule
& & \multicolumn{3}{c}{Accuracy gap} & \multicolumn{3}{c}{Loss gap}\\
\cmidrule(lr){3-5}\cmidrule(lr){6-8}
Setting & Layers & Layer-avg.\ $\tau$ ($p$) & Sig.\ layers & Global $\tau$ & Layer-avg.\ $\tau$ ($p$) & Sig.\ layers & Global $\tau$\\
\midrule
CIFAR-10 / ResNet-34 & 37 & ${+}0.24$ (0.562) & \revb{0\%} & \revb{${+}0.05$} & \revb{${+}0.71$} (\revb{0.030}) & \revb{16\%} & \revb{${+}0.91$}\\
CIFAR-100 / ResNet-18 & 21 & \revb{${+}0.43$} (\revb{0.239}) & \revb{5\%} & \revb{${+}0.33$} & \revb{${-}0.33$} (\revb{0.381}) & \revb{5\%} & \revb{${+}0.24$}\\
CIFAR-100 / ResNet-34 & 37 & \revb{${+}0.71$} (\revb{0.030}) & \revb{3\%} & \revb{${+}0.33$} & \revb{${+}0.62$} (\revb{0.069}) & \revb{3\%} & \revb{${+}0.24$}\\
TinyImageNet / ResNet-18 & 21 & ${+}0.33$ (0.381) & 14\% & \revb{${+}0.24$} & ${+}0.24$ (0.562) & 0\% & \revb{${+}0.14$}\\
CIFAR-10 / ResNet-20 & 22 & ${-}0.33$ (0.381) & 0\% & ${+}0.52$ & ${-}0.62$ (0.069) & 0\% & ${-}0.33$\\
CIFAR-10 / ResNet-56 & 58 & ${-}0.71$ (0.030) & 0\% & ${-}0.14$ & ${-}0.24$ (0.562) & 0\% & ${-}0.24$\\
CIFAR-10 / WRN-28-10 & 29 & ${+}1.00$ (${<}0.001$) & 41\% & ${-}0.33$ & ${+}0.81$ (0.011) & 34\% & ${-}0.52$\\
CIFAR-100 / ResNet-20 & 22 & ${-}0.52$ (0.136) & 0\% & ${-}0.33$ & ${-}0.52$ (0.136) & 0\% & ${-}0.33$\\
CIFAR-100 / ResNet-56 & 58 & ${+}0.24$ (0.562) & 5\% & ${+}0.24$ & ${+}0.24$ (0.562) & 9\% & ${+}0.43$\\
\midrule
Mean over 9 settings & & \revb{${+}0.15$} (\revb{0.08}) & \revb{8\%} & \revb{${+}0.10$} & \revb{${+}0.10$} (\revb{0.18}) & \revb{7\%} & \revb{${+}0.06$}\\
\bottomrule
\end{tabular}
\end{table}

\begin{table*}[!ht]
\centering
\scriptsize
\setlength{\tabcolsep}{2.2pt}
\ifrevhl\color{blue}\fi
\caption{\textbf{Per-setting Spearman's $\rho$ and bootstrap intervals for all 13 measures} (last-epoch accuracy gap, one model per
activation). Each cell gives Spearman's $\rho$ (top) and a bootstrap 95\% interval for Kendall's $\tau$ (bottom). The bootstrap resamples the
models with replacement, with 4{,}000 draws. The $\tau$ values are those of Table~\ref{tab:kendall-full}, and the exact permutation $p$-values are in
Table~\ref{tab:kendall-pvals}. Panel (a) holds the weight-space measures, panel (b) roughness, the leak, the input Jacobian and the G+C+R
composite. For G+C+R, $\rho$ and the interval are computed on its leave-one-out predictions. R\'enyi sharpness and SAM/ASAM use the variant of
Table~\ref{tab:kendall-full}. Column abbreviations as in Table~\ref{tab:kendall-full}.}
\label{tab:kendall-persetting}
(a) Weight-space measures\\[2pt]
\begin{tabular}{l*{9}{c}}
\toprule
Setting & R\'enyi & Trace & Param. & F--R & PAC-B. & SAM$_2$ & SAM$_\infty$ & ASAM$_2$ & ASAM$_\infty$\\
\midrule
CIFAR-10 / ResNet-34 & \shortstack{\revb{${+}0.29$}\\\revb{$[{-}1,.60]$}} & \shortstack{\revb{${+}0.96$}\\\revb{$[.56,1]$}} & \shortstack{\revb{${+}0.68$}\\\revb{$[{-}.29,1]$}} & \shortstack{\revb{${+}0.86$}\\\revb{$[.18,1]$}} & \shortstack{\revb{${+}0.50$}\\\revb{$[{-}.43,1]$}} & \shortstack{\revb{${+}1.00$}\\\revb{$[1,1]$}} & \shortstack{${+}0.96$\\$[.56,1]$} & \shortstack{${+}1.00$\\$[1,1]$} & \shortstack{${+}0.96$\\$[.56,1]$}\\
CIFAR-10 / ViT-B/16 ($n=5$) & \shortstack{\revb{${-}0.70$}\\\revb{$[{-}1,.14]$}} & \shortstack{${+}0.70$\\$[{-}.14,1]$} & \shortstack{\revb{${+}0.70$}\\\revb{$[{-}.50,1]$}} & \shortstack{\revb{${-}0.30$}\\\revb{$[{-}1,1]$}} & \shortstack{\revb{${+}0.90$}\\\revb{$[.00,1]$}} & \shortstack{\revb{${+}0.40$}\\\revb{$[{-}.50,1]$}} & \shortstack{\revb{${-}0.90$}\\\revb{$[{-}1,.00]$}} & \shortstack{\revb{${+}0.70$}\\\revb{$[{-}.50,1]$}} & \shortstack{\revb{${-}0.90$}\\\revb{$[{-}1,.00]$}}\\
CIFAR-100 / ResNet-18 & \shortstack{\revb{${+}0.43$}\\$[{-}.53,1]$} & \shortstack{\revb{${+}0.89$}\\\revb{$[.29,1]$}} & \shortstack{${+}0.96$\\$[.56,1]$} & \shortstack{\revb{${+}0.93$}\\\revb{$[.29,1]$}} & \shortstack{\revb{${+}0.96$}\\\revb{$[.56,1]$}} & \shortstack{\revb{${+}0.96$}\\\revb{$[.56,1]$}} & \shortstack{\revb{${+}0.96$}\\\revb{$[.56,1]$}} & \shortstack{\revb{${+}0.96$}\\\revb{$[.47,1]$}} & \shortstack{\revb{${+}1.00$}\\\revb{$[1,1]$}}\\
CIFAR-100 / ResNet-34 & \shortstack{\revb{${+}0.46$}\\\revb{$[{-}.53,1]$}} & \shortstack{${+}0.89$\\$[.29,1]$} & \shortstack{${+}1.00$\\$[1,1]$} & \shortstack{\revb{${+}0.93$}\\\revb{$[.29,1]$}} & \shortstack{\revb{${+}0.36$}\\\revb{$[{-}.76,1]$}} & \shortstack{\revb{${+}1.00$}\\\revb{$[1,1]$}} & \shortstack{\revb{${+}0.96$}\\\revb{$[.56,1]$}} & \shortstack{\revb{${+}0.96$}\\\revb{$[.56,1]$}} & \shortstack{\revb{${+}1.00$}\\\revb{$[1,1]$}}\\
TinyImageNet / ResNet-18 & \shortstack{\revb{${+}0.36$}\\\revb{$[{-}.76,1]$}} & \shortstack{${+}0.89$\\$[.25,1]$} & \shortstack{${+}0.93$\\$[.29,1]$} & \shortstack{\revb{${+}0.75$}\\$[{-}.20,1]$} & \shortstack{${+}0.86$\\$[.22,1]$} & \shortstack{${+}0.96$\\$[.56,1]$} & \shortstack{${+}0.89$\\$[.29,1]$} & \shortstack{${+}0.96$\\$[.49,1]$} & \shortstack{${+}0.89$\\$[.27,1]$}\\
CIFAR-10 / ResNet-20 & \shortstack{${+}0.75$\\$[{-}.20,1]$} & \shortstack{${-}0.57$\\$[{-}1,.29]$} & \shortstack{${+}0.14$\\$[{-}.78,.76]$} & \shortstack{${-}0.21$\\$[{-}1,.41]$} & \shortstack{${-}0.32$\\$[{-}.88,.54]$} & \shortstack{${-}0.32$\\$[{-}1,.41]$} & \shortstack{${-}0.25$\\$[{-}1,.44]$} & \shortstack{${-}0.25$\\$[{-}1,.50]$} & \shortstack{${-}0.25$\\$[{-}1,.43]$}\\
CIFAR-10 / ResNet-50 ($n=5$) & \shortstack{${+}0.40$\\$[{-}.50,1]$} & \shortstack{${+}1.00$\\$[1,1]$} & \shortstack{${+}0.90$\\$[.00,1]$} & \shortstack{${+}0.80$\\$[.00,1]$} & \shortstack{${-}0.60$\\$[{-}1,.50]$} & \shortstack{${+}0.90$\\$[.00,1]$} & \shortstack{${-}0.90$\\$[{-}1,.00]$} & \shortstack{${+}0.90$\\$[.00,1]$} & \shortstack{${+}0.90$\\$[.00,1]$}\\
CIFAR-10 / ResNet-56 & \shortstack{${-}0.11$\\$[{-}.88,.41]$} & \shortstack{${+}0.96$\\$[.56,1]$} & \shortstack{${+}0.75$\\$[{-}.21,1]$} & \shortstack{${+}0.71$\\$[{-}.20,1]$} & \shortstack{${+}0.79$\\$[{-}.14,1]$} & \shortstack{${+}0.89$\\$[.29,1]$} & \shortstack{${+}0.86$\\$[.18,1]$} & \shortstack{${+}0.93$\\$[.29,1]$} & \shortstack{${+}0.93$\\$[.29,1]$}\\
CIFAR-10 / WRN-28-10 & \shortstack{${-}0.50$\\$[{-}1,.47]$} & \shortstack{${+}0.93$\\$[.29,1]$} & \shortstack{${+}0.93$\\$[.29,1]$} & \shortstack{${+}0.96$\\$[.47,1]$} & \shortstack{${+}0.54$\\$[{-}.53,1]$} & \shortstack{${+}0.93$\\$[.29,1]$} & \shortstack{${+}0.86$\\$[.25,1]$} & \shortstack{${+}0.93$\\$[.29,1]$} & \shortstack{${+}0.93$\\$[.29,1]$}\\
CIFAR-100 / ResNet-20 & \shortstack{${-}0.43$\\$[{-}1,.71]$} & \shortstack{${-}0.43$\\$[{-}1,.70]$} & \shortstack{${-}0.21$\\$[{-}.76,.56]$} & \shortstack{${-}0.54$\\$[{-}1,.25]$} & \shortstack{${-}0.82$\\$[{-}1,{-}.11]$} & \shortstack{${-}0.79$\\$[{-}1,.06]$} & \shortstack{${-}0.79$\\$[{-}1,.00]$} & \shortstack{${-}0.89$\\$[{-}1,{-}.29]$} & \shortstack{${-}0.89$\\$[{-}1,{-}.29]$}\\
CIFAR-100 / ResNet-56 & \shortstack{${+}0.29$\\$[{-}.41,1]$} & \shortstack{${-}0.32$\\$[{-}.88,1]$} & \shortstack{${+}0.75$\\$[{-}.02,1]$} & \shortstack{${-}0.46$\\$[{-}1,.65]$} & \shortstack{${-}0.14$\\$[{-}.78,.88]$} & \shortstack{${-}0.36$\\$[{-}1,.76]$} & \shortstack{${+}0.39$\\$[{-}.53,.88]$} & \shortstack{${-}0.71$\\$[{-}1,.11]$} & \shortstack{${-}0.43$\\$[{-}1,.48]$}\\
\bottomrule
\end{tabular}

\vspace{6pt}
(b) Roughness, leak, input Jacobian, and the composite\\[2pt]
\begin{tabular}{l*{4}{c}}
\toprule
Setting & Rough. & Leak & Jac. & G+C+R\\
\midrule
CIFAR-10 / ResNet-34 & \shortstack{${+}0.93$\\$[.29,1]$} & \shortstack{\revb{${+}0.96$}\\\revb{$[.56,1]$}} & \shortstack{\revb{${+}0.96$}\\\revb{$[.56,1]$}} & \shortstack{\revb{${+}0.93$}\\\revb{$[.29,1]$}}\\
CIFAR-10 / ViT-B/16 ($n=5$) & \shortstack{\revb{${-}0.20$}\\\revb{$[{-}1,.71]$}} & \shortstack{${+}0.80$\\$[.00,1]$} & \shortstack{${+}0.80$\\$[.00,1]$} & \shortstack{\revb{${-}0.70$}\\\revb{$[{-}1,.50]$}}\\
CIFAR-100 / ResNet-18 & \shortstack{\revb{${+}0.39$}\\\revb{$[{-}.41,1]$}} & \shortstack{${+}0.96$\\\revb{$[.47,1]$}} & \shortstack{\revb{${+}0.86$}\\\revb{$[{-}.20,1]$}} & \shortstack{\revb{${+}0.64$}\\\revb{$[{-}.29,1]$}}\\
CIFAR-100 / ResNet-34 & \shortstack{${+}0.18$\\$[{-}.65,.60]$} & \shortstack{\revb{${+}0.96$}\\\revb{$[.56,1]$}} & \shortstack{\revb{${+}0.93$}\\\revb{$[.29,1]$}} & \shortstack{\revb{${+}0.68$}\\\revb{$[{-}.29,1]$}}\\
TinyImageNet / ResNet-18 & \shortstack{\revb{${+}0.64$}\\$[{-}.29,1]$} & \shortstack{${+}0.89$\\$[.29,1]$} & \shortstack{${+}0.32$\\$[{-}1,1]$} & \shortstack{\revb{${+}0.46$}\\\revb{$[{-}.65,1]$}}\\
CIFAR-10 / ResNet-20 & \shortstack{${-}0.43$\\$[{-}1,.67]$} & \shortstack{${-}0.36$\\$[{-}1,.65]$} & \shortstack{${-}0.57$\\$[{-}1,.37]$} & \shortstack{${+}0.61$\\$[{-}.25,1]$}\\
CIFAR-10 / ResNet-50 ($n=5$) & \shortstack{${+}0.90$\\$[.00,1]$} & \shortstack{${+}0.80$\\$[.00,1]$} & \shortstack{${+}0.90$\\$[.00,1]$} & \shortstack{${+}0.40$\\$[{-}.50,1]$}\\
CIFAR-10 / ResNet-56 & \shortstack{${-}0.39$\\$[{-}.78,.47]$} & \shortstack{${+}0.93$\\$[.29,1]$} & \shortstack{${+}0.54$\\$[{-}.37,.88]$} & \shortstack{${+}0.36$\\$[{-}.65,.88]$}\\
CIFAR-10 / WRN-28-10 & \shortstack{${+}0.86$\\$[{-}.14,1]$} & \shortstack{${+}0.96$\\$[.56,1]$} & \shortstack{${+}1.00$\\$[1,1]$} & \shortstack{${+}0.86$\\$[.22,1]$}\\
CIFAR-100 / ResNet-20 & \shortstack{${-}0.79$\\$[{-}1,.06]$} & \shortstack{${-}0.46$\\$[{-}1,.33]$} & \shortstack{${-}0.29$\\$[{-}.76,.65]$} & \shortstack{${+}0.96$\\$[.56,1]$}\\
CIFAR-100 / ResNet-56 & \shortstack{${+}0.71$\\$[{-}.25,1]$} & \shortstack{${-}0.32$\\$[{-}1,1]$} & \shortstack{${-}0.86$\\$[{-}1,{-}.18]$} & \shortstack{${+}0.57$\\$[{-}.37,1]$}\\
\bottomrule
\end{tabular}
\end{table*}

\begin{table*}[!ht]
\centering
\scriptsize
\setlength{\tabcolsep}{2.2pt}
\ifrevhl\color{blue}\fi
\caption{\textbf{Per-setting significance for all 13 measures} (last-epoch accuracy gap, one model per activation; the $\tau$ values are those of Table~\ref{tab:kendall-full}).
Exact two-sided permutation $p$ over all $n!$ orderings of the gaps ($n{=}7$; $n{=}5$ where marked, where the smallest attainable $p$ is $0.017$);
for G+C+R the composite is refit for every ordering. Bold: $p<0.05$ with $\tau>0$; the last row counts these settings. Column abbreviations as
in Table~\ref{tab:kendall-full}.}
\label{tab:kendall-pvals}
\begin{tabular}{l*{13}{c}}
\toprule
Setting & R\'enyi & Trace & Param. & F--R & PAC-B. & SAM$_2$ & SAM$_\infty$ & ASAM$_2$ & ASAM$_\infty$ & Rough. & Leak & Jac. & G+C+R\\
\midrule
CIFAR-10 / ResNet-34 & \revb{1.000} & \revb{\textbf{.003}} & .136 & \revb{\textbf{.030}} & \revb{.381} & \textbf{\revb{${<}.001$}} & \textbf{.003} & \textbf{${<}.001$} & \textbf{.003} & \textbf{.011} & \revb{\textbf{.003}} & \revb{\textbf{.003}} & \revb{\textbf{.038}}\\
CIFAR-10 / ViT-B/16 ($n=5$) & .233 & .233 & \revb{.233} & \revb{.817} & \revb{.083} & \revb{.483} & \revb{.083} & .233 & \revb{.083} & .817 & .233 & .233 & \revb{.292}\\
CIFAR-100 / ResNet-18 & \revb{.381} & \revb{\textbf{.011}} & \textbf{.003} & \revb{\textbf{.011}} & \revb{\textbf{.003}} & \revb{\textbf{.003}} & \revb{\textbf{.003}} & \revb{\textbf{.003}} & \textbf{\revb{${<}.001$}} & \revb{.381} & \textbf{.003} & \revb{\textbf{.030}} & \revb{.273}\\
CIFAR-100 / ResNet-34 & \revb{.381} & \textbf{.011} & \textbf{${<}.001$} & \revb{\textbf{.011}} & \revb{.562} & \textbf{\revb{${<}.001$}} & \revb{\textbf{.003}} & \revb{\textbf{.003}} & \textbf{\revb{${<}.001$}} & 1.000 & \revb{\textbf{.003}} & \revb{\textbf{.011}} & \revb{.275}\\
TinyImageNet / ResNet-18 & \revb{.562} & \textbf{.011} & \textbf{.011} & \revb{.069} & \textbf{.030} & \textbf{.003} & \textbf{.011} & \textbf{.003} & \textbf{.011} & \revb{.239} & \textbf{.011} & .773 & \revb{.503}\\
CIFAR-10 / ResNet-20 & .136 & .239 & 1.000 & .562 & .562 & .381 & .562 & .562 & .562 & .381 & .562 & .239 & .225\\
CIFAR-10 / ResNet-50 ($n=5$) & .483 & \textbf{.017} & .083 & .233 & .483 & .083 & .083 & .083 & .083 & .083 & .233 & .083 & .533\\
CIFAR-10 / ResNet-56 & .773 & \textbf{.003} & .069 & .136 & .136 & \textbf{.011} & \textbf{.030} & \textbf{.011} & \textbf{.011} & .562 & \textbf{.011} & .381 & .680\\
CIFAR-10 / WRN-28-10 & .381 & \textbf{.011} & \textbf{.011} & \textbf{.003} & .239 & \textbf{.011} & \textbf{.030} & \textbf{.011} & \textbf{.011} & \textbf{.030} & \textbf{.003} & \textbf{${<}.001$} & .089\\
CIFAR-100 / ResNet-20 & .381 & .381 & .773 & .239 & .030 & .030 & .030 & .011 & .011 & .030 & .239 & .773 & \textbf{.015}\\
CIFAR-100 / ResNet-56 & .562 & .773 & .069 & .381 & 1.000 & .562 & .562 & .069 & .381 & .136 & .773 & .030 & .340\\
\midrule
Significant, $\tau>0$ & 0 & 7 & 4 & \revb{4} & \revb{2} & 6 & \revb{6} & 6 & \revb{6} & 2 & 6 & 4 & \revb{2}\\
\bottomrule
\end{tabular}
\end{table*}

\revb{\subsection{Architecture axis}
\label{app:archaxis}
To isolate the architecture, we fix the activation and the optimizer and vary only depth or only width. Depth: ResNet-20, -32, -44, -56
and -110 (the CIFAR ResNets of the grid, $n{=}5$ per setting). Width: WRN-16-$k$ with $k\in\{1,2,4,8\}$ ($n{=}4$ per setting). Each is
trained with each of the seven activations on CIFAR-10 and CIFAR-100 with the grid recipe (raw activations, SGD, learning rate $0.1$,
weight decay $5\times10^{-4}$, 200 epochs, seed 0, last-epoch checkpoint), giving 126 models and 28 settings (7 activations, 2 datasets,
2 families). The activations are in their standard form, as in the correlation grid (\S\ref{sec:kendall}), so that the 28 ResNet-20 and
ResNet-56 models are the grid models themselves and the architecture axis is directly comparable with the activation axis; the gate and
the output standardization belong to the intervention experiments (\S\ref{sec:leakcontrol}). One model (seed 0) is trained per
architecture, following the seed rule of the grid (Appendix~\ref{app:protocol}). All 13 measures are computed in one pass per model with the grid estimators, and $\tau$ is computed within each setting
across the architectures, with the selection rules of Table~\ref{tab:kendall-full}. ReLU has zero leak in every network, so the leak's
$\tau$ is undefined there. For ResNet-110/CIFAR-10/SELU the stochastic Lanczos estimate of the Hessian trace is negative
(${-}2447.02$), so R\'enyi sharpness is undefined for that model; its setting uses $n{=}4$ for R\'enyi and has no G+C+R value.
Table~\ref{tab:archaxis} summarizes the 14 depth and 14 width settings for both targets, and Table~\ref{tab:archaxis-full} gives every
setting for the accuracy gap. With $n{=}4$ or $5$ per setting, the smallest attainable two-sided permutation $p$ is $0.083$ or $0.017$,
so the evidence lies in the consistency of $\tau$ across the 14 settings of each axis rather than in single settings.}

\begin{table*}[!ht]
\centering
\scriptsize
\setlength{\tabcolsep}{2.2pt}
\ifrevhl\color{magenta}\fi
\caption{\textbf{Architecture axis: summary.} Mean Kendall $\tau$ over the 14 settings of each family (7 activations $\times$ 2 datasets),
with the activation and SGD fixed and only depth (ResNet-20/32/44/56/110) or width (WRN-16-1/2/4/8) varying, and the number of
settings with $\tau>0$. Accuracy gap: last-epoch train minus test accuracy; loss gap: last-epoch test minus train loss. Leak: 12
settings (zero for ReLU). G+C+R: 13 depth settings (Appendix~\ref{app:archaxis}). Columns as in Table~\ref{tab:kendall-full}.}
\label{tab:archaxis}
\begin{tabular}{l*{13}{c}}
\toprule
& R\'enyi & Trace & Param. & F--R & PAC-B. & SAM$_2$ & SAM$_\infty$ & ASAM$_2$ & ASAM$_\infty$ & Rough. & Leak & Jac. & G+C+R\\
\midrule
Depth, accuracy gap: mean $\tau$ & ${-}0.15$ & ${-}0.16$ & ${-}0.19$ & ${+}0.07$ & ${-}0.29$ & ${-}0.23$ & ${-}0.06$ & ${-}0.20$ & ${-}0.24$ & ${+}0.26$ & ${+}0.27$ & ${+}0.40$ & ${-}0.18$\\
\quad settings with $\tau>0$ & 5/14 & 4/14 & 5/14 & 7/14 & 3/14 & 5/14 & 6/14 & 5/14 & 5/14 & 10/14 & 7/12 & 10/14 & 2/13\\
Width, accuracy gap: mean $\tau$ & ${-}0.07$ & ${+}0.50$ & ${+}0.60$ & ${+}0.12$ & ${+}0.17$ & ${+}0.29$ & ${+}0.12$ & ${+}0.17$ & ${+}0.36$ & ${-}0.29$ & ${+}0.11$ & ${+}0.64$ & ${+}0.07$\\
\quad settings with $\tau>0$ & 7/14 & 10/14 & 13/14 & 5/14 & 7/14 & 9/14 & 8/14 & 8/14 & 9/14 & 1/14 & 4/12 & 14/14 & 4/14\\
\midrule
Depth, loss gap: mean $\tau$ & ${-}0.30$ & ${-}0.59$ & ${-}0.13$ & ${+}0.10$ & ${-}0.53$ & ${-}0.66$ & ${+}0.03$ & ${-}0.70$ & ${-}0.61$ & ${+}0.29$ & ${+}0.62$ & ${+}0.40$ & ${+}0.25$\\
\quad settings with $\tau>0$ & 4/14 & 1/14 & 5/14 & 7/14 & 1/14 & 1/14 & 7/14 & 1/14 & 2/14 & 10/14 & 12/12 & 10/14 & 7/13\\
Width, loss gap: mean $\tau$ & ${-}0.02$ & ${+}0.45$ & ${+}0.55$ & ${+}0.02$ & ${+}0.07$ & ${+}0.26$ & ${+}0.07$ & ${+}0.17$ & ${+}0.36$ & ${-}0.19$ & ${+}0.06$ & ${+}0.69$ & ${+}0.02$\\
\quad settings with $\tau>0$ & 7/14 & 10/14 & 13/14 & 5/14 & 6/14 & 9/14 & 8/14 & 8/14 & 9/14 & 1/14 & 4/12 & 14/14 & 3/14\\
\bottomrule
\end{tabular}
\end{table*}

\begin{table*}[!ht]
\centering
\scriptsize
\setlength{\tabcolsep}{2.2pt}
\ifrevhl\color{magenta}\fi
\caption{\textbf{Architecture axis: every setting} (last-epoch accuracy gap). Each row fixes the dataset and the activation and varies
depth ($n{=}5$) or width ($n{=}4$); one model (seed 0) per architecture. --: undefined (zero leak for ReLU; no G+C+R where R\'enyi is
undefined for one model). Columns as in Table~\ref{tab:kendall-full}.}
\label{tab:archaxis-full}
\begin{tabular}{l*{13}{c}}
\toprule
Setting & R\'enyi & Trace & Param. & F--R & PAC-B. & SAM$_2$ & SAM$_\infty$ & ASAM$_2$ & ASAM$_\infty$ & Rough. & Leak & Jac. & G+C+R\\
\midrule
Depth / CIFAR-10 / ReLU & ${+}0.80$ & ${+}1.00$ & ${-}0.80$ & ${+}0.80$ & ${+}0.20$ & ${+}0.80$ & ${-}0.80$ & ${+}0.80$ & ${+}0.80$ & ${+}0.40$ & -- & ${+}1.00$ & ${-}0.60$\\
Depth / CIFAR-10 / LeakyReLU & ${-}0.20$ & ${+}1.00$ & ${-}1.00$ & ${+}0.20$ & ${-}0.11$ & ${+}1.00$ & ${+}1.00$ & ${+}1.00$ & ${+}1.00$ & ${+}0.40$ & ${+}0.20$ & ${+}1.00$ & ${-}0.20$\\
Depth / CIFAR-10 / GELU & ${+}0.40$ & ${+}0.80$ & ${+}0.00$ & ${-}0.20$ & ${+}0.11$ & ${+}0.40$ & ${-}0.40$ & ${+}0.80$ & ${+}0.40$ & ${-}0.20$ & ${-}0.20$ & ${+}0.40$ & ${-}0.20$\\
Depth / CIFAR-10 / SiLU & ${+}0.20$ & ${+}0.40$ & ${+}0.00$ & ${+}0.00$ & ${+}0.40$ & ${+}0.40$ & ${+}0.20$ & ${+}0.60$ & ${+}0.60$ & ${+}0.00$ & ${-}0.40$ & ${-}0.20$ & ${+}0.40$\\
Depth / CIFAR-10 / Mish & ${-}0.40$ & ${-}0.40$ & ${-}0.80$ & ${+}0.20$ & ${-}0.60$ & ${-}0.60$ & ${-}0.20$ & ${-}0.80$ & ${-}0.80$ & ${+}0.40$ & ${+}0.40$ & ${+}0.60$ & ${-}0.60$\\
Depth / CIFAR-10 / ELU & ${+}0.80$ & ${-}0.20$ & ${+}0.00$ & ${+}0.20$ & ${+}0.00$ & ${+}0.40$ & ${+}0.60$ & ${+}0.60$ & ${+}0.40$ & ${+}0.20$ & ${+}0.00$ & ${+}0.00$ & ${-}0.20$\\
Depth / CIFAR-10 / SELU ($n{=}4$ for R\'enyi) & ${-}0.67$ & ${-}0.20$ & ${-}0.20$ & ${+}0.00$ & ${-}0.20$ & ${-}0.80$ & ${-}0.60$ & ${-}0.40$ & ${-}0.80$ & ${-}0.20$ & ${+}0.00$ & ${+}0.20$ & --\\
Depth / CIFAR-100 / ReLU & ${-}0.80$ & ${-}0.60$ & ${+}0.20$ & ${-}0.60$ & ${-}0.60$ & ${-}0.60$ & ${-}0.80$ & ${-}0.60$ & ${-}0.60$ & ${+}0.60$ & -- & ${+}0.00$ & ${-}0.20$\\
Depth / CIFAR-100 / LeakyReLU & ${-}0.40$ & ${-}0.40$ & ${+}0.40$ & ${-}0.40$ & ${-}0.40$ & ${-}0.40$ & ${+}0.40$ & ${-}0.60$ & ${-}0.40$ & ${+}0.20$ & ${-}0.40$ & ${+}0.20$ & ${-}0.40$\\
Depth / CIFAR-100 / GELU & ${+}0.60$ & ${-}0.60$ & ${+}0.40$ & ${-}0.60$ & ${-}0.60$ & ${-}0.60$ & ${+}1.00$ & ${-}0.60$ & ${-}0.60$ & ${+}0.80$ & ${+}0.60$ & ${+}0.40$ & ${-}0.60$\\
Depth / CIFAR-100 / SiLU & ${-}0.80$ & ${-}0.40$ & ${+}0.60$ & ${+}0.40$ & ${-}0.40$ & ${-}0.40$ & ${+}0.80$ & ${-}0.74$ & ${-}0.60$ & ${+}0.60$ & ${+}0.60$ & ${+}0.40$ & ${+}1.00$\\
Depth / CIFAR-100 / Mish & ${-}0.60$ & ${-}0.80$ & ${+}0.40$ & ${-}0.40$ & ${-}0.60$ & ${-}1.00$ & ${-}0.80$ & ${-}1.00$ & ${-}1.00$ & ${+}0.40$ & ${+}0.60$ & ${+}0.00$ & ${-}0.20$\\
Depth / CIFAR-100 / ELU & ${-}0.60$ & ${-}1.00$ & ${-}1.00$ & ${+}0.60$ & ${-}0.60$ & ${-}1.00$ & ${-}0.40$ & ${-}1.00$ & ${-}1.00$ & ${+}0.40$ & ${+}1.00$ & ${+}0.80$ & ${-}0.60$\\
Depth / CIFAR-100 / SELU & ${-}0.40$ & ${-}0.80$ & ${-}0.80$ & ${+}0.80$ & ${-}0.60$ & ${-}0.80$ & ${-}0.80$ & ${-}0.80$ & ${-}0.80$ & ${-}0.40$ & ${+}0.80$ & ${+}0.80$ & ${+}0.00$\\
\midrule
Width / CIFAR-10 / ReLU & ${+}0.33$ & ${+}0.67$ & ${+}1.00$ & ${+}1.00$ & ${+}0.00$ & ${+}0.67$ & ${-}1.00$ & ${+}1.00$ & ${+}0.67$ & ${+}0.00$ & -- & ${+}1.00$ & ${+}0.00$\\
Width / CIFAR-10 / LeakyReLU & ${+}1.00$ & ${+}1.00$ & ${+}1.00$ & ${+}0.67$ & ${+}0.00$ & ${+}0.67$ & ${-}1.00$ & ${+}1.00$ & ${+}1.00$ & ${-}0.67$ & ${+}0.00$ & ${+}1.00$ & ${+}0.67$\\
Width / CIFAR-10 / GELU & ${+}0.67$ & ${+}1.00$ & ${+}0.67$ & ${+}0.67$ & ${-}0.33$ & ${+}0.67$ & ${-}0.67$ & ${+}0.67$ & ${+}0.67$ & ${-}1.00$ & ${-}0.67$ & ${+}0.67$ & ${+}1.00$\\
Width / CIFAR-10 / SiLU & ${+}0.67$ & ${+}0.67$ & ${+}1.00$ & ${+}0.67$ & ${+}0.33$ & ${+}1.00$ & ${-}0.67$ & ${+}1.00$ & ${+}1.00$ & ${-}0.67$ & ${-}0.67$ & ${+}0.33$ & ${+}0.00$\\
Width / CIFAR-10 / Mish & ${+}0.67$ & ${+}0.67$ & ${+}0.67$ & ${+}0.67$ & ${+}0.67$ & ${+}1.00$ & ${-}0.67$ & ${+}1.00$ & ${+}1.00$ & ${-}1.00$ & ${-}0.67$ & ${+}0.67$ & ${+}0.67$\\
Width / CIFAR-10 / ELU & ${-}1.00$ & ${-}0.33$ & ${+}1.00$ & ${-}0.33$ & ${+}0.33$ & ${-}1.00$ & ${+}1.00$ & ${-}1.00$ & ${-}1.00$ & ${-}0.67$ & ${+}1.00$ & ${+}1.00$ & ${+}0.00$\\
Width / CIFAR-10 / SELU & ${-}1.00$ & ${+}0.67$ & ${-}0.33$ & ${+}0.00$ & ${+}0.67$ & ${+}0.33$ & ${+}1.00$ & ${-}0.33$ & ${-}0.33$ & ${+}0.00$ & ${+}1.00$ & ${+}0.67$ & ${-}0.67$\\
Width / CIFAR-100 / ReLU & ${-}0.67$ & ${+}0.00$ & ${+}0.33$ & ${+}0.00$ & ${-}0.33$ & ${-}0.33$ & ${-}0.33$ & ${+}0.00$ & ${-}0.33$ & ${+}0.00$ & -- & ${+}0.33$ & ${-}0.33$\\
Width / CIFAR-100 / LeakyReLU & ${-}0.67$ & ${+}0.00$ & ${+}0.33$ & ${+}0.00$ & ${+}0.00$ & ${-}0.33$ & ${+}0.33$ & ${+}0.00$ & ${+}0.00$ & ${+}0.00$ & ${-}0.67$ & ${+}0.33$ & ${-}0.67$\\
Width / CIFAR-100 / GELU & ${+}0.33$ & ${+}0.33$ & ${+}0.33$ & ${+}0.00$ & ${-}0.33$ & ${-}0.33$ & ${+}0.67$ & ${+}0.33$ & ${-}0.33$ & ${-}0.33$ & ${+}0.00$ & ${+}0.33$ & ${-}0.33$\\
Width / CIFAR-100 / SiLU & ${+}0.00$ & ${+}0.33$ & ${+}0.67$ & ${-}0.33$ & ${+}0.33$ & ${+}0.67$ & ${+}0.67$ & ${+}0.33$ & ${+}0.33$ & ${-}0.33$ & ${+}0.00$ & ${+}0.33$ & ${+}0.00$\\
Width / CIFAR-100 / Mish & ${+}0.33$ & ${+}0.00$ & ${+}0.33$ & ${-}0.33$ & ${-}0.33$ & ${+}0.67$ & ${+}0.33$ & ${+}0.33$ & ${+}1.00$ & ${+}0.00$ & ${+}0.00$ & ${+}0.33$ & ${-}0.33$\\
Width / CIFAR-100 / ELU & ${-}1.00$ & ${+}1.00$ & ${+}1.00$ & ${-}1.00$ & ${+}0.67$ & ${-}0.67$ & ${+}1.00$ & ${-}1.00$ & ${+}1.00$ & ${+}0.67$ & ${+}1.00$ & ${+}1.00$ & ${+}1.00$\\
Width / CIFAR-100 / SELU & ${-}0.67$ & ${+}1.00$ & ${+}0.33$ & ${+}0.00$ & ${+}0.67$ & ${+}1.00$ & ${+}1.00$ & ${-}1.00$ & ${+}0.33$ & ${+}0.00$ & ${+}1.00$ & ${+}1.00$ & ${+}0.00$\\
\bottomrule
\end{tabular}
\end{table*}

\section{Full Activation-Intervention Results}
\label{app:gated}
Full gated-family and cross-architecture gating tables. The leak-versus-slope-jump control that separates the
negative-branch leak from the slope jump at the origin is promoted to the main text
(Table~\ref{tab:grid}, \S\ref{sec:mechanism}). Table~\ref{tab:leak-xarch} gives the cross-architecture
setting dependence summarized in \S\ref{sec:leakcontrol}.

\begin{table}[!ht]
\centering
\small
\setlength{\tabcolsep}{3pt}
\caption{\textbf{Setting dependence of negative-branch gating (CIFAR-100, SGD).} Clean test accuracy
(mean$\pm$SD, three seeds) at $a{=}0$ (shut) versus $a{=}1$ (original) on ResNet-20 and WRN-28-10;
$\Delta = a{=}0$ minus $a{=}1$, bold\,$\uparrow$ marks $a{=}0$ above $a{=}1$. ReLU is the zero-leak reference. \rev{On WRN-28-10, ELU and SELU at $a{=}1$ reach only $82$ to $91\%$ training accuracy (every $a{=}0$ run exceeds $99.9\%$), so their gain at $a{=}0$ includes better fitting.} \revb{ReLU (ref) is ReLU without output standardization. At $a{=}0$, ELU and SELU are the same function, standardized ReLU (SELU is a scaled ELU), and their accuracies agree within seed variation.}}
\label{tab:leak-xarch}
\begin{tabular}{ll ccc}
\toprule
Arch & Activation & \shortstack{Test acc.\ (\%)\\$a{=}0$} & \shortstack{Test acc.\ (\%)\\$a{=}1$} & $\Delta$ (\%) \\
\midrule
ResNet-20 & GELU & $69.19_{\scriptscriptstyle\pm0.14}$ & $69.47_{\scriptscriptstyle\pm0.25}$ & $-$0.28 \\
ResNet-20 & ELU & $69.43_{\scriptscriptstyle\pm0.14}$ & $69.46_{\scriptscriptstyle\pm0.09}$ & $-$0.02 \\
ResNet-20 & SELU & \textbf{\boldmath $69.05_{\scriptscriptstyle\pm0.46}$}\,$\uparrow$ & $68.20_{\scriptscriptstyle\pm0.26}$ & \textbf{+0.86}\,$\uparrow$ \\
ResNet-20 & ReLU (ref) & $69.20_{\scriptscriptstyle\pm0.36}$ & n/a & n/a \\
\midrule
WRN-28-10 & GELU & \textbf{\boldmath $81.04_{\scriptscriptstyle\pm0.31}$}\,$\uparrow$ & $78.70_{\scriptscriptstyle\pm0.27}$ & \textbf{+2.34}\,$\uparrow$ \\
WRN-28-10 & ELU & \rev{\textbf{\boldmath $80.81_{\scriptscriptstyle\pm0.37}$}\,$\uparrow$} & $72.75_{\scriptscriptstyle\pm0.43}$ & \rev{\textbf{+8.06}\,$\uparrow$} \\
WRN-28-10 & SELU & \textbf{\boldmath $81.17_{\scriptscriptstyle\pm0.11}$}\,$\uparrow$ & $70.32_{\scriptscriptstyle\pm0.39}$ & \textbf{+10.85}\,$\uparrow$ \\
WRN-28-10 & ReLU (ref) & $81.32_{\scriptscriptstyle\pm0.06}$ & n/a & n/a \\
\bottomrule
\end{tabular}
\end{table}

\paragraph{Interior values do not change the picture here.}
\rev{On ResNet-18 the validation-selected small leak performs like the closed branch ($a{=}0$) (Table~\ref{tab:gatednat}). On the
CIFAR-100 settings in this table the interior likewise gives no gain over $a{=}0$ and $a{=}1$.} For ResNet-20/GELU the coarse test sweep places the optimum at
$a{=}0.001$ (test accuracy $69.23$), within seed noise of $a{=}0$ ($69.19$) and $a{=}1$ ($69.47$); the validation
search instead selects $a{=}0.026$, the value used in the component ablation (Table~\ref{tab:ablation}) and the
RSAM transfer (Table~\ref{tab:rsam-transfer}). The
validation-based per-setting search (Appendix~\ref{app:hpo}), run for GELU across configurations, finds the
interior $a$-curve flat on the other two backbones for CIFAR-100: ResNet-20 stays near $69.0$ validation accuracy across
the searched range, and WRN-28-10 stays within $79.7$ to $80.8$ for every $a$. We swept the interior for GELU
on these backbones; for ELU and SELU we report the endpoints. The interior optimum is therefore
setting-dependent\rev{, and on every architecture the main effect is the gain at $a{=}0$ for the high-leak activations}.

\paragraph{Standard-activation gating.}
Beyond the Softplus control in the main text, we apply the gate of Eq.~\eqref{eq:gate} to the standard
activations on ResNet-18/CIFAR-10 (Table~\ref{tab:gatednat}). Closing the negative branch drives the measured
leak to zero. The input Jacobian decreases substantially for SiLU, Mish, ELU, and SELU, while GELU is
approximately unchanged ($35.8$ to $35.9$), and clean accuracy is preserved or slightly improved. These results support the same mechanism in the standard
activation families while showing that the magnitude of the response is activation-dependent.

\begin{table}[!ht]
\centering
\caption{Gating the standard activations on ResNet-18/CIFAR-10 (SGD; clean accuracy 3-seed mean$\pm$SD). As the negative-branch coefficient $a$ is reduced from $1$ (base activation) to $0$ (shut branch), the leak falls to zero and the input Jacobian decreases substantially for SiLU, Mish, ELU, and SELU while GELU is approximately unchanged; clean accuracy is preserved or improved. Input Jacobian values are the 3-seed mean$\pm$SD. Mean corruption accuracy on CIFAR-10-C \citep{hendrycks2019benchmarking} (mCA, single seed) is approximately unchanged by shutting the leak, consistent with corruption robustness coming from the input-Jacobian term rather than the leak (\S\ref{sec:robust}). \rev{The $a{=}0.013$ rows use the coefficient selected on a held-out validation split (the same value selected on CIFAR-100), with clean accuracy over three seeds. A small leak at this value is within $0.25$ points of the closed branch ($a{=}0$) for every activation. It improves on $a{=}1$ by $+1.03$ for ELU and $+1.23$ for SELU.} \rev{Training accuracy exceeds $99.9\%$ in every run.} Dashes mark quantities not measured at that setting. The Jacobian trend mirrors CIFAR-100 (Table~\ref{tab:jac-c100}).}
\label{tab:gatednat}
\begin{tabular}{llcccc}
\toprule
Activation & $a$ & Leak ($z{<}0$) & Input Jacobian & Clean (\%) & CIFAR-10-C mCA (\%)\\
\midrule
GELU & $1.0$ & $0.131$ & $35.8{\pm}0.7$ & $94.72{\pm}0.23$ & $43.84$\\
     & $0.0$ & $0.000$ & $35.9{\pm}0.3$ & $94.83{\pm}0.10$ & $43.69$\\
     & \rev{$0.013$ (val.)} & $<10^{-3}$ & -- & \rev{$94.87{\pm}0.05$} & --\\
\addlinespace
SiLU & $1.0$ & $0.213$ & $43.7{\pm}1.0$ & $94.52{\pm}0.10$ & $43.85$\\
     & $0.0$ & $0.000$ & $37.7{\pm}0.8$ & $94.92{\pm}0.05$ & $43.67$\\
     & \rev{$0.013$ (val.)} & $<10^{-3}$ & -- & \rev{$94.79{\pm}0.06$} & --\\
\addlinespace
Mish & $1.0$ & $0.226$ & $43.9{\pm}0.5$ & $94.54{\pm}0.12$ & $43.72$\\
     & $0.0$ & $0.000$ & $37.6{\pm}0.2$ & $94.96{\pm}0.10$ & $43.57$\\
     & \rev{$0.013$ (val.)} & $<10^{-3}$ & -- & \rev{$94.71{\pm}0.18$} & --\\
\addlinespace
ELU  & $1.0$ & $0.538$ & $62.6{\pm}0.8$ & $93.74{\pm}0.14$ & $43.07$\\
     & $0.0$ & $0.000$ & $42.8{\pm}0.8$ & $94.71{\pm}0.16$ & $42.59$\\
     & \rev{$0.013$ (val.)} & $<10^{-3}$ & -- & \rev{$94.77{\pm}0.13$} & --\\
\addlinespace
SELU & $1.0$ & $1.029$ & $73.1{\pm}0.4$ & $93.53{\pm}0.12$ & $42.51$\\
     & $0.0$ & $0.000$ & $42.6{\pm}0.3$ & $94.86{\pm}0.13$ & $43.23$\\
     & \rev{$0.013$ (val.)} & $<10^{-3}$ & -- & \rev{$94.76{\pm}0.23$} & --\\
\bottomrule
\end{tabular}
\end{table}

\begin{table}[t]
\centering
\small
\setlength{\tabcolsep}{6pt}
\caption{\textbf{Input Jacobian under negative-branch gating (ResNet-18/CIFAR-100, SGD).} Frobenius norm of the
input-to-output Jacobian $\|\partial f/\partial x\|_F$ (single seed) at $a{=}1$ (original), $a{=}0$ (shut), and
the best interior $a$. Reducing the leak lowers the input Jacobian most for the high-leak activations
(ELU, SELU) and leaves the low-leak ones roughly unchanged, mirroring the CIFAR-10 trend
(Table~\ref{tab:gatednat}) and motivating the input-Jacobian penalty of \S\ref{sec:method}.}
\label{tab:jac-c100}
\begin{tabular}{lccc}
\toprule
Activation & Jac $a{=}1$ & Jac $a{=}0$ & Jac best-$a$ \\
\midrule
GELU & $93.1$ & $93.6$ & $85.9$ \\
SiLU & $91.3$ & $83.7$ & $89.7$ \\
Mish & $90.3$ & $87.4$ & $92.7$ \\
ELU  & $169.8$ & $109.0$ & $110.2$ \\
SELU & $224.8$ & $108.6$ & $109.8$ \\
ReLU (ref) & \multicolumn{3}{c}{$70.6$} \\
\bottomrule
\end{tabular}
\end{table}

\subsection{Layer-wise decomposition of the input Jacobian}
\label{app:jacdecomp}
\begingroup\ifrevhl\color{blue}\fi
To locate where gating changes input sensitivity, we decompose the input Jacobian of the trained ResNet-18/CIFAR-100 networks
(the models of Table~\ref{tab:leak-r18}, last-epoch checkpoints, seeds 0 and 1) layer by layer. For each of $1{,}000$ test images and
$4$ random unit input directions $v$, we compute the Jacobian-vector product along $v$ layer by layer. The ratio of its norms after
and before each module gives that module's realized gain. The gains of the activation layers and of all other modules (input convolution,
convolution and normalization between activations, residual additions) sum in log space, with the classifier head, exactly to
$\log\|Jv\|$. Two independent estimates of $\|J\|_F$, from Jacobian-vector and from vector-Jacobian products, agree within $1.3\%$ for all $38$ models. The last
three columns compare the mean squared slope of the standardized activation, $\mathbb E[\tilde\varphi'(z)^2]$, under a standard-normal
pre-activation with its value on the real pre-activations. They also report the fraction of negative pre-activations.

\begin{table}[!ht]
\ifrevhl\color{blue}\fi
\centering
\scriptsize
\setlength{\tabcolsep}{3pt}
\caption{\textbf{Where gating changes input sensitivity} (ResNet-18/CIFAR-100, SGD; seed 0 / seed 1). $\|J\|_F$: input-Jacobian
Frobenius norm. $\sum\log$ gain: summed log realized gain of the activation layers (act.) and of all other modules except the
classifier head (rest). Closing the branch ($a{=}1\to0$) raises the activation-layer gain for every smooth activation, and the
learned layers lower theirs by more. The net Jacobian falls by $33$--$52\%$ for ELU and SELU and changes by less than $10\%$ for GELU,
SiLU, and Mish. $a{=}0.013$ is indistinguishable from $a{=}0$. ELU, SELU, and LeakyReLU at $a{=}0$ and standardized ReLU are the same
function and give the same statistics. Real pre-activations are not standard normal ($P(z{<}0)$ from $0.55$ to $0.75$).}
\label{tab:jac-decomp}
\begin{tabular}{llcccccc}
\toprule
 & & & \multicolumn{2}{c}{$\sum\log$ gain} & \multicolumn{2}{c}{$\mathbb E[\tilde\varphi'(z)^2]$} & \\
\cmidrule(lr){4-5}\cmidrule(lr){6-7}
Activation & $a$ & $\|J\|_F$ & act. & rest & $\mathcal N(0,1)$ & real $z$ & $P(z{<}0)$ \\
\midrule
GELU      & $1$     & 82.4 / 82.9   & $-$1.65 / $-$1.47 & +3.73 / +3.56 & 1.32 & 0.72 & 0.63 \\
          & $0.013$ & 88.7 / 92.6   & $-$0.17 / +0.02 & +2.44 / +2.30 & 1.44 & 0.82 & 0.55 \\
          & $0$     & 89.5 / 90.0   & $-$0.25 / $-$0.10 & +2.53 / +2.40 & 1.44 & 0.81 & 0.56 \\
\addlinespace
SiLU      & $1$     & 102.0 / 100.7 & $-$1.47 / $-$1.52 & +3.81 / +3.83 & 1.21 & 0.73 & 0.64 \\
          & $0.013$ & 94.3 / 94.6   & $-$0.17 / $-$0.18 & +2.59 / +2.60 & 1.43 & 0.80 & 0.56 \\
          & $0$     & 96.9 / 96.2   & $-$0.14 / $-$0.11 & +2.59 / +2.57 & 1.43 & 0.81 & 0.56 \\
\addlinespace
Mish      & $1$     & 96.4 / 96.7   & $-$1.48 / $-$1.43 & +3.62 / +3.58 & 1.21 & 0.76 & 0.66 \\
          & $0.013$ & 96.8 / 99.9   & +0.29 / +0.40 & +2.05 / +1.98 & 1.43 & 0.87 & 0.57 \\
          & $0$     & 95.3 / 99.5   & +0.30 / +0.41 & +2.04 / +1.97 & 1.44 & 0.87 & 0.57 \\
\addlinespace
ELU       & $1$     & 172.0 / 172.7 & $-$0.41 / $-$0.39 & +2.91 / +2.90 & 1.08 & 0.97 & 0.71 \\
          & $0.013$ & 113.9 / 116.1 & +2.33 / +2.37 & +0.11 / +0.08 & 1.46 & 1.16 & 0.60 \\
          & $0$     & 116.2 / 115.4 & +2.43 / +2.49 & +0.03 / $-$0.03 & 1.47 & 1.18 & 0.60 \\
\addlinespace
SELU      & $1$     & 223.2 / 236.2 & +0.48 / +0.46 & +2.17 / +2.26 & 1.07 & 1.21 & 0.75 \\
          & $0.013$ & 112.1 / 116.7 & +2.25 / +2.29 & +0.16 / +0.17 & 1.45 & 1.15 & 0.60 \\
          & $0$     & 113.6 / 114.4 & +2.44 / +2.48 & +0.01 / $-$0.02 & 1.47 & 1.17 & 0.60 \\
\addlinespace
LeakyReLU & $1$     & 117.3 / 114.7 & +2.36 / +2.35 & +0.10 / +0.09 & 1.46 & 1.17 & 0.60 \\
          & $0.013$ & 113.6 / 111.5 & +2.49 / +2.38 & $-$0.04 / +0.05 & 1.47 & 1.19 & 0.59 \\
          & $0$     & 114.0 / 115.5 & +2.44 / +2.49 & +0.01 / $-$0.03 & 1.47 & 1.19 & 0.59 \\
\addlinespace
ReLU (std.) & --    & 108.7 / 117.0 & +2.37 / +2.49 & +0.04 / $-$0.01 & 1.47 & 1.18 & 0.60 \\
\bottomrule
\end{tabular}
\end{table}
\endgroup

\subsection{Negative vs positive branch control}
\label{app:branch}
\begin{table}[h]
\centering
\small
\ifrevhl\color{magenta}\fi
\caption{\textbf{Negative vs positive branch control.} ResNet-18/CIFAR-100, SGD, best-epoch test accuracy (\%), mean$\pm$SD over three
seeds, configuration of Table~\ref{tab:leak-r18}. By Proposition~\ref{prop:branch}, scaling the positive branch by $b_+$ is the gate at
\revb{$a{=}1/b_+$}; muting it is the limit $a\to\infty$. Training accuracy exceeds \revb{$99.9\%$} in every run except muted GELU, which fails to
train. --: not run.}
\label{tab:branch}
\setlength{\tabcolsep}{4pt}
\begin{tabular}{lcccccc}
\toprule
 & \revb{$a{=}0$} & \revb{$a{=}\tfrac12$} & \revb{$a{=}1$} & \revb{$a{=}2$} & \revb{$a{=}3$} & $a\to\infty$ \\
Positive branch & & \revb{$\times2$} & original & \revb{$\times\tfrac12$} & \revb{$\times\tfrac13$} & muted \\
\midrule
ELU  & \revb{$76.67_{\scriptscriptstyle\pm0.33}$} & \revb{$76.39_{\scriptscriptstyle\pm0.41}$} & \revb{$75.27_{\scriptscriptstyle\pm0.17}$} & \revb{$73.66_{\scriptscriptstyle\pm0.15}$} & \revb{$73.75_{\scriptscriptstyle\pm0.07}$} & \revb{$73.13_{\scriptscriptstyle\pm0.17}$} \\
SELU & \revb{$76.46_{\scriptscriptstyle\pm0.13}$} & \revb{$75.26_{\scriptscriptstyle\pm0.14}$} & \revb{$74.19_{\scriptscriptstyle\pm0.32}$} & \revb{$73.09_{\scriptscriptstyle\pm0.31}$} & \revb{$73.25_{\scriptscriptstyle\pm0.25}$} & \revb{$73.55_{\scriptscriptstyle\pm0.16}$} \\
GELU & \revb{$76.65_{\scriptscriptstyle\pm0.13}$} & -- & \revb{$76.88_{\scriptscriptstyle\pm0.12}$} & \revb{$76.67_{\scriptscriptstyle\pm0.28}$} & -- & \revb{$7.11_{\scriptscriptstyle\pm3.25}$} \\
SiLU & \revb{$76.47_{\scriptscriptstyle\pm0.69}$} & -- & \revb{$76.33_{\scriptscriptstyle\pm0.09}$} & \revb{$76.19_{\scriptscriptstyle\pm0.20}$} & -- & -- \\
\bottomrule
\end{tabular}
\end{table}

\begin{table}[h]
\centering
\small
\ifrevhl\color{magenta}\fi
\caption{\textbf{Negative vs positive branch control on three more settings.} SGD, best-epoch test accuracy (\%), mean$\pm$SD over three
seeds; ELU and SELU, standardized as in Table~\ref{tab:branch}. For ResNet-18/CIFAR-10, $a{=}0$ and $a{=}1$ are the runs of
Table~\ref{tab:gatednat}, which reports them at the last epoch.}
\label{tab:branch-xarch}
\setlength{\tabcolsep}{3pt}
\begin{tabular}{llcccccc}
\toprule
 & & $a{=}0$ & $a{=}\tfrac12$ & $a{=}1$ & $a{=}2$ & $a{=}3$ & $a\to\infty$ \\
Setting & & & $\times2$ & original & $\times\tfrac12$ & $\times\tfrac13$ & muted \\
\midrule
ResNet-18 / CIFAR-10 & ELU & \revb{$94.82_{\scriptscriptstyle\pm0.14}$} & \revb{$94.51_{\scriptscriptstyle\pm0.20}$} & \revb{$93.91_{\scriptscriptstyle\pm0.12}$} & \revb{$93.49_{\scriptscriptstyle\pm0.13}$} & \revb{$93.14_{\scriptscriptstyle\pm0.11}$} & \revb{$93.74_{\scriptscriptstyle\pm0.06}$} \\
 & SELU & \revb{$94.95_{\scriptscriptstyle\pm0.15}$} & \revb{$93.97_{\scriptscriptstyle\pm0.07}$} & \revb{$93.67_{\scriptscriptstyle\pm0.06}$} & \revb{$93.18_{\scriptscriptstyle\pm0.29}$} & \revb{$93.38_{\scriptscriptstyle\pm0.12}$} & \revb{$93.65_{\scriptscriptstyle\pm0.11}$} \\
\midrule
ResNet-20 / CIFAR-10 & ELU & \revb{$92.74_{\scriptscriptstyle\pm0.13}$} & \revb{$92.32_{\scriptscriptstyle\pm0.11}$} & \revb{$91.65_{\scriptscriptstyle\pm0.22}$} & \revb{$90.60_{\scriptscriptstyle\pm0.01}$} & \revb{$91.14_{\scriptscriptstyle\pm0.05}$} & \revb{$90.29_{\scriptscriptstyle\pm0.31}$} \\
 & SELU & \revb{$92.76_{\scriptscriptstyle\pm0.14}$} & \revb{$91.97_{\scriptscriptstyle\pm0.25}$} & \revb{$90.71_{\scriptscriptstyle\pm0.12}$} & \revb{$91.21_{\scriptscriptstyle\pm0.10}$} & \revb{$91.34_{\scriptscriptstyle\pm0.09}$} & \revb{$90.06_{\scriptscriptstyle\pm0.32}$} \\
\midrule
ResNet-20 / CIFAR-100 & ELU & \revb{$69.43_{\scriptscriptstyle\pm0.14}$} & \revb{$69.33_{\scriptscriptstyle\pm0.37}$} & \revb{$69.46_{\scriptscriptstyle\pm0.09}$} & \revb{$67.21_{\scriptscriptstyle\pm0.34}$} & \revb{$66.98_{\scriptscriptstyle\pm0.39}$} & \revb{$64.92_{\scriptscriptstyle\pm0.43}$} \\
 & SELU & \revb{$69.05_{\scriptscriptstyle\pm0.46}$} & \revb{$69.37_{\scriptscriptstyle\pm0.23}$} & \revb{$68.20_{\scriptscriptstyle\pm0.26}$} & \revb{$66.93_{\scriptscriptstyle\pm0.14}$} & \revb{$66.78_{\scriptscriptstyle\pm0.17}$} & \revb{$65.16_{\scriptscriptstyle\pm0.36}$} \\
\bottomrule
\end{tabular}
\end{table}

\subsection{Interior leak-coefficient sweep}
\label{app:asweep}
\rev{For completeness we report a finer grid of GELU coefficients on ResNet-18/CIFAR-10, evaluated on the test set. It shows a broad
small-leak regime ($a$ from $0.001$ to $0.5$ all within $0.25$ points of each other). This grid is not used to select any
reported coefficient: validation-based selection gives $a{=}0.013$ in this setting ($94.87\pm0.05$, Table~\ref{tab:gatednat}).}

\begin{table}[h]
\centering
\small
\caption{\textbf{Replicated points from the GELU leak-coefficient sweep.} ResNet-18/CIFAR-10, SGD. Clean
test accuracy is mean$\pm$SD over three seeds for the replicated points. \rev{Test-set grid, reported for completeness; not used
for selection.}}
\label{tab:a-fine}
\begin{tabular}{lcc}
\toprule
$a$ & Clean accuracy (\%) & Generalization gap (\%)\\
\midrule
$0$ & $94.83\pm0.10$ & $5.17$\\
$0.001$ & $94.96\pm0.19$ & $5.04$\\
$0.003$ & $\mathbf{95.06\pm0.07}$ & $\mathbf{4.94}$\\
$0.5$ & $94.86\pm0.11$ & --\\
$1$ & $94.72\pm0.23$ & $5.28$\\
\bottomrule
\end{tabular}
\end{table}

\subsection{Architectural control and leak loss do not simply stack}
\label{app:stack}
On ResNet-18/CIFAR-100 with GELU and SGD, combining the validation-selected architectural coefficient
$a=0.013$ with the leak penalty ($\mu{=}0.115$) gives $76.00\pm0.10$ clean test accuracy over three seeds. This is below
the architectural intervention alone (\rev{$76.51$}), the $a=1$ baseline (\rev{$76.88$}), and complete shutoff
(\rev{$76.65$}). The two controls therefore do not show an additive benefit in this matched setting. In the rows
that combine a fixed gate coefficient $a$ with the leak penalty, the penalty is evaluated on the base
activation's slope rather than the gated slope; at fixed $a$ the two are proportional, so the penalty drives
the same quantity and the choice affects only the numerical scale of the coefficient $\mu$ (which is set by
validation search).

\section{Optimizer Transfer of the Activation Intervention}
\label{app:rsamtransfer}
To test whether the negative-branch control is specific to plain SGD, we repeat the leak-gate protocol of
Table~\ref{tab:leak-r18} on ResNet-20/CIFAR-100 with RSAM~\citep{renyi2026} in place of SGD, keeping the base
configuration otherwise identical (three seeds; best interior $a{=}0.026$ from the same validation search).
Table~\ref{tab:rsam-transfer} shows the same qualitative pattern as the SGD results on the same backbone
(Table~\ref{tab:leak-xarch}): SELU improves most under both optimizers ($+0.86$ under SGD, $+1.30$ under RSAM),
while GELU and ELU change by less than $0.3$ points under both, so the control transfers across optimizers.

\begin{table}[t]
\centering
\small
\setlength{\tabcolsep}{5pt}
\caption{\textbf{Leak control transfers to RSAM.} Clean test accuracy (\%, mean$\pm$SD, $n{=}3$) on
ResNet-20/CIFAR-100 trained with RSAM, at $a{=}0$ (shut), the best interior $a{=}0.026$, and $a{=}1$
(original); $\Delta = a{=}0$ minus $a{=}1$, bold\,$\uparrow$ marks $a{=}0$ above $a{=}1$. ReLU is the
zero-leak reference.}
\label{tab:rsam-transfer}
\begin{tabular}{lcccc}
\toprule
Activation & $a{=}0$ & $a{=}0.026$ & $a{=}1$ & $\Delta$\\
\midrule
GELU & $69.48_{\scriptscriptstyle\pm0.34}$ & $69.25_{\scriptscriptstyle\pm0.10}$ & $69.44_{\scriptscriptstyle\pm0.67}$ & $+0.04$\\
SiLU & $69.02_{\scriptscriptstyle\pm0.15}$ & $69.09_{\scriptscriptstyle\pm0.48}$ & $69.26_{\scriptscriptstyle\pm0.44}$ & $-0.24$\\
Mish & \textbf{\boldmath $69.84_{\scriptscriptstyle\pm0.15}$}\,$\uparrow$ & $69.15_{\scriptscriptstyle\pm0.44}$ & $69.17_{\scriptscriptstyle\pm0.33}$ & \textbf{+0.67}\,$\uparrow$\\
ELU & $69.26_{\scriptscriptstyle\pm0.29}$ & $69.28_{\scriptscriptstyle\pm0.17}$ & $69.35_{\scriptscriptstyle\pm0.36}$ & $-0.09$\\
SELU & \textbf{\boldmath $69.11_{\scriptscriptstyle\pm0.38}$}\,$\uparrow$ & $69.15_{\scriptscriptstyle\pm0.18}$ & $67.81_{\scriptscriptstyle\pm0.05}$ & \textbf{+1.30}\,$\uparrow$\\
LeakyReLU & $69.06_{\scriptscriptstyle\pm0.31}$ & $69.25_{\scriptscriptstyle\pm0.56}$ & $69.23_{\scriptscriptstyle\pm0.48}$ & $-0.17$\\
ReLU (ref) & $69.25_{\scriptscriptstyle\pm0.71}$ & n/a & n/a & n/a\\
\bottomrule
\end{tabular}
\end{table}

\section{Input Sensitivity and Corruption Robustness}
\label{app:cifar10c}
Mean corruption accuracy (mCA) of the ResNet-18 leak sweep of Table~\ref{tab:leak-r18}, evaluated on
CIFAR-10-C and CIFAR-100-C (13 of the 15 standard corruptions, omitting glass blur and fog, $\times$ 5 severities, evaluation only on the trained
$a{=}0$/$a{=}1$ checkpoints). These are the numbers summarized in \S\ref{sec:leakcontrol}: shutting the leak
is near-neutral on average on both benchmarks\rev{; on CIFAR-100-C the clear gains are for ELU and SELU ($+0.69$, $+0.73$), the two activations whose input
Jacobian it lowers most}, so the leak is not the main corruption-robustness lever.
Table~\ref{tab:leak-mca} compares the maximal leak-reduction intervention ($a{=}0$) with the original
activation ($a{=}1$). This endpoint comparison tests whether complete negative-branch suppression improves
corruption robustness; it does not characterize the interior best-$a$ settings, whose corruption behavior we
do not evaluate here.
$\Delta = a{=}0$ minus $a{=}1$; bold with $\uparrow$ marks a case where shutting the leak improves mCA.

\begin{table}[!ht]
\centering
\small
\caption{ResNet-18 leak sweep, mean corruption accuracy (mCA, \%). Left: CIFAR-10-C. Right: CIFAR-100-C.
\rev{CIFAR-10-C: seed-0 checkpoints. CIFAR-100-C: mean over three seeds, each trained for 200 epochs (SD $0.07$ to $0.45$).}
ReLU is the zero-leak reference (no $a{=}0$; seed 0).}
\label{tab:leak-mca}
\begin{tabular}{lccc c ccc}
\toprule
 & \multicolumn{3}{c}{CIFAR-10-C} & & \multicolumn{3}{c}{CIFAR-100-C} \\
\cmidrule(lr){2-4}\cmidrule(lr){6-8}
Activation & $a{=}0$ & $a{=}1$ & $\Delta$ & & $a{=}0$ & $a{=}1$ & $\Delta$ \\
\midrule
GELU      & 43.69 & 43.84 & $-$0.15 & & \rev{21.96} & \rev{22.20} & \rev{$-$0.24} \\
SiLU      & 43.67 & 43.85 & $-$0.18 & & \rev{\textbf{21.88}\,$\uparrow$} & \rev{21.85} & \rev{\textbf{+0.03}\,$\uparrow$} \\
Mish      & 43.57 & 43.72 & $-$0.15 & & \rev{\textbf{22.03}\,$\uparrow$} & \rev{21.93} & \rev{\textbf{+0.10}\,$\uparrow$} \\
ELU       & 42.59 & 43.07 & $-$0.49 & & \rev{\textbf{21.96}\,$\uparrow$} & \rev{21.27} & \rev{\textbf{+0.69}\,$\uparrow$} \\
SELU      & \textbf{43.23}\,$\uparrow$ & 42.51 & \textbf{+0.72}\,$\uparrow$ & & \rev{\textbf{22.15}\,$\uparrow$} & \rev{21.42} & \rev{\textbf{+0.73}\,$\uparrow$} \\
LeakyReLU & 42.93 & 44.06 & $-$1.12 & & \rev{21.99} & \rev{22.24} & \rev{$-$0.25} \\
\midrule
\emph{Average (6 activations)} & 43.28 & 43.51 & $-$0.23 & & \rev{\textbf{21.99}\,$\uparrow$} & \rev{21.82} & \rev{\textbf{+0.17}\,$\uparrow$} \\
ReLU (ref) & -- & 43.92 & n/a & & -- & 22.60 & n/a \\
\bottomrule
\end{tabular}
\end{table}

The input-Jacobian penalty is the corruption-robustness lever on both datasets. Table~\ref{tab:robust} reports
the cross-dataset ResNet-20/GELU result under plain SGD: adding the Jacobian penalty ($+J$) raises mean
corruption accuracy by about $+6$ points on CIFAR-10-C and $+3$ on CIFAR-100-C over the base model, and the
combined Jacobian$+$leak ($+J{+}\leak$) retains that improvement.

\begin{table}[!ht]
\centering
\caption{\textbf{Input-Jacobian regularization improves corruption robustness, and Jacobian$+$leak keeps
it.} ResNet-20 / GELU under plain SGD, mean corruption accuracy (mCA, \%; 13 corruptions $\times$ 5
severities) on CIFAR-10-C and CIFAR-100-C. base $=$ SGD alone; $+J =$ base $+$ input-Jacobian penalty;
$+J{+}\leak =$ base $+$ Jacobian$+$leak. Three-seed mean$\pm$SE; bold marks a gain over base.}
\label{tab:robust}
\setlength{\tabcolsep}{8pt}
\begin{tabular}{lcc}
\toprule
Setting (ResNet-20) & CIFAR-10-C mCA & CIFAR-100-C mCA \\
\midrule
SGD, base            & $40.84_{\scriptscriptstyle\pm0.59}$ & $18.87_{\scriptscriptstyle\pm0.27}$ \\
SGD, $+J$            & \textbf{\boldmath $46.86_{\scriptscriptstyle\pm0.14}$} & \textbf{\boldmath $22.12_{\scriptscriptstyle\pm0.23}$} \\
SGD, $+J{+}\leak$    & \textbf{\boldmath $47.49_{\scriptscriptstyle\pm0.14}$} & \textbf{\boldmath $22.32_{\scriptscriptstyle\pm0.32}$} \\
\bottomrule
\end{tabular}
\end{table}

\section{Training Objectives and Optimizer Interaction}
\label{app:lossvariants}
This section gives the breadth results behind the compact training-objective tables in the main paper.
Table~\ref{tab:main} reports the leak-only penalty ($+\ell$) across six optimizers, and
Table~\ref{tab:jac-r18-c} reports the available optimizer breadth for corruption robustness, with the seed
counts given in its caption. These breadth results are supporting evidence; the main text uses matched,
fully replicated cells for its headline comparisons.

\begin{table}[!ht]
\centering
\caption{\textbf{The leak term added on top of every optimizer.} Clean test accuracy (\%) on CIFAR-10 and
CIFAR-100; each optimizer has a base row and a $+\ell$ (leak) row, GELU throughout. \revb{Best-epoch mean$\pm$SE over three seeds, with SE the sample standard deviation divided by $\sqrt{3}$ in every cell.}
FSAM/SSAM are from \citet{kim2022fishersam,mi2022sparsesam}.
The right column mean~$\Delta\ell$ is the average leak effect ($+\ell$ minus base); corruption robustness is
in \S\ref{sec:robust}. Bold marks $+\ell$ at least tied with its base: mean above base ($\uparrow$), or a
shortfall within one standard error (the larger of the two cells). Average rows have no standard error, so
bold there marks a mean above base.}
\label{tab:main}
\ifrevhl\color{magenta}\fi
\small\setlength{\tabcolsep}{5pt}
\begin{tabular}{ll cccc c}
\toprule
 & & \multicolumn{2}{c}{CIFAR-10} & \multicolumn{2}{c}{CIFAR-100} & \\
\cmidrule(lr){3-4}\cmidrule(lr){5-6}
Optimizer & & ResNet-20 & ResNet-56 & ResNet-20 & ResNet-56 & $\Delta\ell$\\
\midrule
SGD  & base     & \revb{$92.99_{\scriptscriptstyle\pm0.09}$} & \revb{$93.48_{\scriptscriptstyle\pm0.13}$} & \revb{$69.79_{\scriptscriptstyle\pm0.18}$} & \revb{$72.74_{\scriptscriptstyle\pm0.10}$} & \\
     & $+\ell$  & \revb{\textbf{\boldmath $93.11_{\scriptscriptstyle\pm0.04}$}}\,$\uparrow$ & \revb{\textbf{\boldmath $93.84_{\scriptscriptstyle\pm0.14}$}}\,$\uparrow$ & \revb{\textbf{\boldmath $69.98_{\scriptscriptstyle\pm0.32}$}}\,$\uparrow$ & \revb{$72.38_{\scriptscriptstyle\pm0.13}$} & \revb{$+0.08$}\\
\addlinespace
SAM  & base     & \revb{$93.73_{\scriptscriptstyle\pm0.09}$} & \revb{$94.20_{\scriptscriptstyle\pm0.16}$} & \revb{$70.74_{\scriptscriptstyle\pm0.18}$} & \revb{$73.31_{\scriptscriptstyle\pm0.15}$} & \\
     & $+\ell$  & \revb{\textbf{\boldmath $93.60_{\scriptscriptstyle\pm0.14}$}} & \revb{\textbf{\boldmath $94.25_{\scriptscriptstyle\pm0.18}$}}\,$\uparrow$ & \revb{\textbf{\boldmath $71.10_{\scriptscriptstyle\pm0.16}$}}\,$\uparrow$ & \revb{$73.14_{\scriptscriptstyle\pm0.02}$} & \revb{$+0.03$}\\
\addlinespace
ASAM & base     & \revb{$93.74_{\scriptscriptstyle\pm0.08}$} & \revb{$94.69_{\scriptscriptstyle\pm0.09}$} & $71.42_{\scriptscriptstyle\pm0.16}$ & $73.92_{\scriptscriptstyle\pm0.20}$ & \\
     & $+\ell$  & \revb{\textbf{\boldmath $93.77_{\scriptscriptstyle\pm0.03}$}}\,$\uparrow$ & \revb{\textbf{\boldmath $94.55_{\scriptscriptstyle\pm0.17}$}} & \revb{$71.04_{\scriptscriptstyle\pm0.16}$} & \revb{\textbf{\boldmath $74.13_{\scriptscriptstyle\pm0.12}$}}\,$\uparrow$ & \revb{$-0.07$}\\
\addlinespace
FSAM & base     & \revb{$93.64_{\scriptscriptstyle\pm0.04}$} & \revb{$94.34_{\scriptscriptstyle\pm0.07}$} & $71.14_{\scriptscriptstyle\pm0.13}$ & $73.92_{\scriptscriptstyle\pm0.17}$ & \\
     & $+\ell$  & \revb{\textbf{\boldmath $93.78_{\scriptscriptstyle\pm0.09}$}}\,$\uparrow$ & \revb{$94.23_{\scriptscriptstyle\pm0.02}$} & \revb{\textbf{\boldmath $71.27_{\scriptscriptstyle\pm0.18}$}}\,$\uparrow$ & \revb{\textbf{\boldmath $73.90_{\scriptscriptstyle\pm0.10}$}} & \revb{$+0.03$}\\
\addlinespace
SSAM & base     & \revb{$93.74_{\scriptscriptstyle\pm0.14}$} & \revb{$94.36_{\scriptscriptstyle\pm0.11}$} & $70.36_{\scriptscriptstyle\pm0.01}$ & $73.26_{\scriptscriptstyle\pm0.10}$ & \\
     & $+\ell$  & \revb{$93.54_{\scriptscriptstyle\pm0.09}$} & \revb{\textbf{\boldmath $94.33_{\scriptscriptstyle\pm0.14}$}} & \revb{\textbf{\boldmath $70.59_{\scriptscriptstyle\pm0.06}$}}\,$\uparrow$ & \revb{\textbf{\boldmath $73.10_{\scriptscriptstyle\pm0.18}$}} & \revb{$-0.04$}\\
\addlinespace
RSAM & base     & \revb{$93.18_{\scriptscriptstyle\pm0.08}$} & $93.60_{\scriptscriptstyle\pm0.02}$ & \revb{$69.67_{\scriptscriptstyle\pm0.18}$} & \revb{$72.14_{\scriptscriptstyle\pm0.23}$} & \\
     & $+\ell$  & \revb{\textbf{\boldmath $93.12_{\scriptscriptstyle\pm0.17}$}} & \revb{\textbf{\boldmath $93.76_{\scriptscriptstyle\pm0.19}$}}\,$\uparrow$ & \revb{$69.47_{\scriptscriptstyle\pm0.10}$} & \revb{\textbf{\boldmath $72.25_{\scriptscriptstyle\pm0.04}$}}\,$\uparrow$ & \revb{$+0.00$}\\
\midrule
Average & base    & $93.50$ & $94.11$ & \revb{$70.52$} & \revb{$73.22$} & \\
        & $+\ell$ & \revb{$93.49$} & \revb{\textbf{\boldmath $94.16$}}\,$\uparrow$ & \revb{\textbf{\boldmath $70.57$}}\,$\uparrow$ & \revb{$73.15$} & \revb{$+0.01$}\\
\bottomrule
\end{tabular}
\end{table}

\textbf{Corruption robustness on ResNet-18.}
The available optimizer-breadth evaluation is shown in Table~\ref{tab:jac-r18-c}. The input-Jacobian penalty
increases mean corruption accuracy for ASAM, FSAM, and RSAM in the reported checkpoints. The combined
$+J{+}\leak$ cells are single-seed, as noted in the table caption; they are
not used for a general cross-optimizer claim in the main text.

\begin{table}[t]
\centering
\small
\setlength{\tabcolsep}{5pt}
\caption{\textbf{Input-Jacobian robustness on ResNet-18 across optimizers.} Mean corruption accuracy (mCA,
\%) on CIFAR-10-C and CIFAR-100-C for base, base$+$Jacobian ($+J$), and base$+$Jacobian$+$leak
($+J{+}\leak$), evaluated on the trained checkpoints. The $+J{+}\leak$ cells are single-seed, and the RSAM
CIFAR-100-C base and $+J$ cells use two seeds; all other cells use three seeds. The ASAM $+J{+}\leak$
CIFAR-10-C entry is a single run that diverged, and its last valid checkpoint is shown. Bold\,$\uparrow$ marks
a mean above base.}
\label{tab:jac-r18-c}
\begin{tabular}{l ccc c ccc}
\toprule
 & \multicolumn{3}{c}{CIFAR-10-C mCA} & & \multicolumn{3}{c}{CIFAR-100-C mCA} \\
\cmidrule(lr){2-4}\cmidrule(lr){6-8}
Optimizer & base & $+J$ & $+J{+}\leak$ & & base & $+J$ & $+J{+}\leak$ \\
\midrule
ASAM & 45.77 & \textbf{51.62}\,$\uparrow$ & 42.14 & & 24.85 & \textbf{27.90}\,$\uparrow$ & \textbf{27.61}\,$\uparrow$ \\
FSAM & 44.00 & \textbf{50.02}\,$\uparrow$ & \textbf{44.10}\,$\uparrow$ & & 23.48 & \textbf{26.57}\,$\uparrow$ & \textbf{26.65}\,$\uparrow$ \\
RSAM & 43.55 & \textbf{50.28}\,$\uparrow$ & \textbf{49.07}\,$\uparrow$ & & 23.29 & \textbf{26.93}\,$\uparrow$ & \textbf{27.34}\,$\uparrow$ \\
\bottomrule
\end{tabular}
\end{table}

\section{Depth and Stability Boundary}
\label{app:r56div}
On ResNet-56, shutting the negative branch destabilizes training, so the gated ($a{=}0$) runs do not produce
valid models. With GELU, the three CIFAR-100 seeds of $a{=}0$ reach $1.0$, $1.0$, and $59.14$ test accuracy
(two collapse to chance, the third far below the $a{=}1$ baseline of \revb{$72.74$}; Table~\ref{tab:main}); on CIFAR-10 the seeds split
with high variance (mean $68.0$, standard deviation $15.7$), and an interior $a{=}0.003$ run also collapses
($17.41$). The instability is not a configuration error: our ReLU baseline on ResNet-56 reproduces the SGD
accuracy reported by \citet{renyi2026} within seed noise (CIFAR-10 $94.45_{\pm0.14}$ vs.\ $94.24_{\pm0.23}$;
CIFAR-100 $72.53_{\pm0.21}$ vs.\ $72.60_{\pm0.34}$), and the identical gating code and
protocol are stable on ResNet-18 and ResNet-20. The same failure appears independently in the
validation-based $a$-search (Appendix~\ref{app:hpo}): $4$ of $12$ trials diverge on CIFAR-10 and $7$ of $12$
on CIFAR-100, concentrated at the small-$a$ end. We therefore treat ResNet-56 as a depth-dependent training-stability boundary of aggressive negative-branch suppression. The precise failure mechanism is unresolved by the present measurements; investigating this phenomenon in more detail is a direction for future work.

\section{Extended Discussion and Interpretation}
\label{app:extdisc}
This appendix expands the Discussion of the main text.

\textbf{Interpretation.} Our results support a view of activation-induced generalization in which no single
geometric quantity is predictive across all sources of model variation. With the optimizer fixed and the
activation varied, R\'enyi sharpness is less consistent across the evaluated settings, while the input
Jacobian and the activation-level negative-branch leak show stronger associations than R\'enyi sharpness in several settings, and
the controlled gating experiments connect the activation-level leak to input sensitivity. This does not
replace weight-space geometry with input-space or activation-level geometry; it shows that which geometric signal tracks the gap can depend on which component of the model is varied (optimizer or activation), and that the informative measure may live at a different level of the network: the weights $\theta$,
the input $x$, or the internal pre-activations $z_l$.

\textbf{Setting dependence.} The activation-level effect is itself setting-dependent. ResNet-18 shows a clear \rev{gain for the high-leak activations}, whereas ResNet-20 shows smaller and mixed changes and WRN-28-10 shows a larger improvement
for GELU; on ResNet-56, aggressively suppressing the negative branch can destabilize training. The relatively
flat response in some settings indicates that the leak is not a sufficient statistic for generalization: it
is a mechanism that becomes predictive when activation variation produces meaningful changes in input
sensitivity. Reducing the leak is therefore best viewed as a controllable intervention rather than a
universally optimal setting. Detailed per-architecture grids and the ResNet-56 stability analysis are in
Appendices~\ref{app:gated} and~\ref{app:r56div}.

\textbf{What the evidence establishes.} The gating intervention provides causal evidence connecting the
gated negative branch, the measured leak, and input sensitivity. Yet it does not imply that the leak alone
determines generalization; other activation- and architecture-dependent factors remain relevant. The
ResNet-56 results indicate a depth-dependent stability boundary under aggressive leak suppression. The
correlation analysis spans five to seven activations per setting, so the exact ordering among measures should not be
overinterpreted; we do not establish a universal ordering among weight-space, input-space, and
activation-level measures. The training objective combines established input-Jacobian regularization with the
mechanism-derived leak term; our contribution is the latter and the empirical characterization of their
complementary effects. The two leak controls also need not combine additively: a matched architectural-gating
plus leak-penalty ablation is reported in Appendix~\ref{app:stack}.

\section{Limitations, Scope, and Future Directions}
\label{app:limits}
This appendix expands the Limitations of the main text.

\textbf{Scope.} The experiments span several commonly used activations, convolutional architectures, CIFAR-10
and CIFAR-100 (with TinyImageNet in the correlation analysis), a ViT setting, and multiple optimizers. We do
not claim a universal geometry predictor or a universally optimal leak level; broader activation families,
architectures, and a systematic study of depth would help establish how general the leak-sensitivity
relationship is and why aggressive leak suppression becomes unstable in some regimes.

\textbf{Future work.} In our experiments the leak penalty interacts differently with different optimizers,
including sharpness-aware optimizers such as SAM and RSAM;
characterizing why these interactions differ, rather than establishing that they occur, is a natural next
step. Understanding the depth-dependent stability seen on ResNet-56 and testing whether the mechanism extends
beyond the standard activations studied here are additional directions.

\section{Training and Hyperparameter Optimization Details}
\label{app:hpo}

\subsection{Enriched-loss training procedure}
\label{app:trainstep}
Algorithm~\ref{alg:step} writes out the enriched-loss training step of \S\ref{sec:method}. The two penalties
are added to the cross-entropy loss before the parameter update, so the step wraps any base optimizer and any
architecture $f_\theta$ without further changes.

\begin{algorithm}[!ht]
\caption{Enriched-loss training step. The penalties are added to the loss before the update, so the step is
optimizer-agnostic (any base optimizer) and architecture-agnostic (any $f_\theta$).}
\label{alg:step}
\begin{algorithmic}[1]
\State Sample minibatch $(x,y)$; set $x.\text{requires\_grad}$ if $\lambda>0$
\State $\hat y \gets f_\theta(x)$;\quad capture negative-branch pre-activations $\{z_l\}$
\State $L \gets \text{CE}(\hat y,y)$
\If{$\lambda>0$}\Comment{input-Jacobian penalty, one Rademacher projection}
  \State draw $v\sim\text{Rademacher}$;\ $L \mathrel{+}= \lambda\,\lVert \partial (v^\top \hat y)/\partial x\rVert^2$
\EndIf
\If{$\mu>0$}\Comment{leak penalty, analytic $\varphi'$, no extra backward}
  \State $L \mathrel{+}= \mu\,\frac{1}{|\mathcal{A}|}\sum_{l\in\mathcal{A}} \operatorname{mean}_{z_l<0}[\varphi'(z_l)^2]$
\EndIf
\State $L.\text{backward}()$;\ optimizer step
\end{algorithmic}
\end{algorithm}

\subsection{Hyperparameter search}
\label{app:hposearch}
The experiments follow the base training configurations of \citet{renyi2026}, including the TinyImageNet,
ResNet-50, and ViT settings; all per-setting values are listed in Table~\ref{tab:hpo-base}. Our only deviation
from the reference is the ResNet-18 negative-branch gating weight decay \rev{($1\times10^{-4}$), which differs from their paper but is the value in the ResNet-18 training command of their released code}.
Table~\ref{tab:hpo-tuned} lists the per-setting regularizer strengths selected by the validation search
(Algorithm~\ref{alg:hpo}), which we run with Optuna \citep{akiba2019optuna}. Sharpness-aware
optimizers wrap SGD with perturbation radius $\rho$ (SAM/RSAM/SSAM $0.05$, FSAM $0.1$, ASAM $0.5$; RSAM
$\alpha{=}2.0$, the optimizer's order, distinct from the R\'enyi measure's $\alpha$ of \S\ref{sec:measures}), following the reference, and reuse the tuned $(\lambda,\mu)$ winners. The negative-branch
gate coefficient $a$ is selected per setting by the same validation search: the best interior $a$ is
\rev{$0.013$ on ResNet-18 for both CIFAR-10 and CIFAR-100}, $0.026$ on ResNet-20/CIFAR-100, and
$\approx0.006$ on WRN-28-10 \rev{(Appendix~\ref{app:protocol})}.

\begin{table}[h]
\centering\small
\caption{Base training configuration (all rows follow \citet{renyi2026}; our only deviation is the ResNet-18 gating weight decay below): SGD with momentum
$0.9$, cosine schedule after a $10$-epoch linear warm-up. The ResNet-18 negative-branch gating runs
(Table~\ref{tab:leak-r18}, Table~\ref{tab:gatednat}) use weight decay $1\times10^{-4}$\rev{, which differs from their paper but is the value in the ResNet-18 training command of their released code}; all other runs use
$5\times10^{-4}$.}
\label{tab:hpo-base}
\begin{tabular}{lccccc}
\toprule
Setting & optimizer & lr & weight decay & epochs & batch \\
\midrule
ResNet-18/20/34/50/56, CIFAR-10/100 & SGD & $0.1$ & $5\times10^{-4}$ & $200$ & $128$ \\
WRN-28-10, CIFAR-10/100 & SGD & $0.1$ & $5\times10^{-4}$ & $200$ & $64$ \\
ResNet-18, TinyImageNet & SGD & $0.2$ & $1\times10^{-4}$ & $200$ & $128$ \\
ViT-B/16 (pretrained), CIFAR-10/100 & SGD & $0.01$ & $5\times10^{-4}$ & $20$ & $128$ \\
\bottomrule
\end{tabular}
\end{table}

\begin{table}[h]
\centering\small
\caption{Regularizer strengths selected by the per-setting validation search (Algorithm~\ref{alg:hpo}), on
SGD: leak weight $\mu$ (leak-only loss), input-Jacobian weight $\lambda$ (Jacobian-only loss), and the
jointly-tuned $(\lambda,\mu)$ for the combined objective. The sharpness-aware optimizer runs reuse these
winners. A dash marks a setting with no separately tuned leak-only strength. The repeated $\lambda\,{\approx}\,1.15{\times}10^{-4}$ on CIFAR-100 is the validation optimum, near the lower end of the search range.}
\label{tab:hpo-tuned}
\begin{tabular}{lccc}
\toprule
Dataset / architecture & leak $\mu$ & Jacobian $\lambda$ & combined $(\lambda,\mu)$ \\
\midrule
CIFAR-10 / ResNet-20 & $0.0112$ & $0.00187$ & $(0.00205,\,0.162)$ \\
CIFAR-10 / ResNet-56 & $0.0229$ & $0.00431$ & $(0.00187,\,0.0398)$ \\
CIFAR-100 / ResNet-18 & -- & $0.000115$ & $(0.000115,\,0.115)$ \\
CIFAR-100 / ResNet-20 & $0.0311$ & $0.000115$ & $(0.000115,\,0.00523)$ \\
CIFAR-100 / ResNet-56 & $0.0112$ & $0.000115$ & $(0.000115,\,0.00112)$ \\
\bottomrule
\end{tabular}
\end{table}

\begin{algorithm}[!ht]
\caption{Per-dataset hyperparameter search for $(\lambda,\mu)$ with Optuna. TPE is the sampler that proposes trials; MedianPruner stops a trial early if it falls below the
running median.}
\label{alg:hpo}
\begin{algorithmic}[1]
\State Fix base config (SGD lr$0.1$, wd$5\!\times\!10^{-4}$, cosine, batch $128$); tune only $\lambda,\mu$
\State Hold out a $10\%$ no-augmentation validation split
\For{trial $=1\dots N$}\Comment{TPE sampler, MedianPruner}
  \State sample $\lambda\!\in\![10^{-4},10^{-1}]$, $\mu\!\in\![10^{-3},3\!\times\!10^{-1}]$ (log-uniform)
  \State train a short proxy; report val accuracy each epoch; prune below the running median
\EndFor
\State retrain top-3 $(\lambda,\mu)$ at full epochs ($200$); pick winner on val
\State retrain winner on full train; report test accuracy, best trial, best epoch, time, peak memory
\end{algorithmic}
\end{algorithm}

\section{Evaluation Protocol}
\label{app:protocol}
\begingroup\ifrevhl\color{blue}\fi
\textbf{Seeds.} Unless a caption states otherwise, every accuracy cell reports the mean $\pm$ SD over three independent runs (seeds 0, 1, 2), each trained to
completion (200 epochs, or the early-stopping rule where stated). Runs that did not complete are retrained, not averaged. The
geometry correlations of Figure~\ref{fig:kendall} and Table~\ref{tab:kendall-full} use one model (seed 0) per activation and
setting. \revb{This follows the correlation experiments of \citet{renyi2026}, which correlate the measures across trained models, one per
hyperparameter configuration (their Appendix~J.3.1). To check that one model per activation suffices, CIFAR-100/ResNet-18 is repeated
with seeds 1 and 2 (Table~\ref{tab:kendall-seeds-opt}); the seed effect is small compared with the spread across activations (caption of
Figure~\ref{fig:kendall}). The architecture axis of Appendix~\ref{app:archaxis} uses the same rule.}

\textbf{Correlation grid.} Every model of the correlation grid (Figure~\ref{fig:kendall}, Table~\ref{tab:kendall-full}) is trained for the full
schedule without early stopping: 200 epochs, or 20 fine-tuning epochs for ViT-B/16. Every measure is computed on the last-epoch checkpoint.
The leak is read on the pre-activation $z$ of each activation layer, before the activation is applied. It uses the analytic derivative
$\varphi'$ of each of the seven activations, which we checked against automatic differentiation (maximum absolute difference $2.4\times10^{-7}$).

\textbf{Selection of the leak coefficient $a$.} The interior coefficient is chosen by the validation search of
Appendix~\ref{app:hposearch}: $10\%$ of the training set is held out (no augmentation), models are trained on the remaining $90\%$, and
the coefficient with the highest validation accuracy is kept (12 trials on ResNet-18). The search selects $a{=}0.013$ on ResNet-18 for both
CIFAR-10 (Table~\ref{tab:gatednat}) and CIFAR-100 (Table~\ref{tab:leak-r18}), $a{=}0.026$ on ResNet-20/CIFAR-100
(Tables~\ref{tab:ablation} and \ref{tab:rsam-transfer}), and $a{\approx}0.006$ on WRN-28-10. The finer test-set grid of
Table~\ref{tab:a-fine} is reported for completeness and is not used to select any coefficient. The regularization strengths
$\lambda,\mu$ are selected by the same validation protocol (Table~\ref{tab:hpo-tuned}).

\textbf{Checkpoints.} Final runs train on the full training set. The correlation analysis, the layer-wise decomposition
(Table~\ref{tab:jac-decomp}), and Table~\ref{tab:gatednat} use the last-epoch checkpoint. The other accuracy and corruption tables use
the best-epoch checkpoint saved during training. Because no validation split is held out in final runs, that epoch is the one with the
highest test accuracy. To show that this choice does not drive the results, Table~\ref{tab:leak-r18-last} repeats
Table~\ref{tab:leak-r18} at the last epoch, which involves no selection. The conclusions are unchanged: the average gain of $a{=}0.013$
over $a{=}1$ is $+0.77$ (best epoch: $+0.72$), carried by ELU ($+1.58$) and SELU ($+2.52$). \revb{The $a{=}2$ runs of \S\ref{sec:leakcontrol} give at the last epoch ELU $73.45\pm0.29$ and SELU $72.89\pm0.35$, again below
$a{=}1$ ($75.04$, $73.96$).}

\begin{table}[!ht]
\centering
\small
\setlength{\tabcolsep}{4pt}
\ifrevhl\color{blue}\fi
\caption{\textbf{Table~\ref{tab:leak-r18} at the last epoch} (ResNet-18/CIFAR-100, SGD; mean $\pm$ SD over three seeds; no checkpoint
selection). $\Delta$ is $a{=}0.013$ minus $a{=}1$.}
\label{tab:leak-r18-last}
\begin{tabular}{lcccc}
\toprule
Activation & $a{=}0$ & $a{=}1$ & $a{=}0.013$ & $\Delta$ \\
\midrule
GELU      & $76.53_{\scriptscriptstyle\pm0.19}$ & $76.65_{\scriptscriptstyle\pm0.11}$ & $76.33_{\scriptscriptstyle\pm0.32}$ & $-$0.32 \\
SiLU      & $76.29_{\scriptscriptstyle\pm0.80}$ & $76.03_{\scriptscriptstyle\pm0.09}$ & $76.53_{\scriptscriptstyle\pm0.15}$ & +0.50 \\
Mish      & $76.55_{\scriptscriptstyle\pm0.24}$ & $76.31_{\scriptscriptstyle\pm0.45}$ & $76.55_{\scriptscriptstyle\pm0.12}$ & +0.24 \\
ELU       & $76.61_{\scriptscriptstyle\pm0.39}$ & $75.04_{\scriptscriptstyle\pm0.24}$ & $76.62_{\scriptscriptstyle\pm0.35}$ & +1.58 \\
SELU      & $76.38_{\scriptscriptstyle\pm0.16}$ & $73.96_{\scriptscriptstyle\pm0.31}$ & $76.48_{\scriptscriptstyle\pm0.15}$ & +2.52 \\
LeakyReLU & $76.48_{\scriptscriptstyle\pm0.24}$ & $76.45_{\scriptscriptstyle\pm0.20}$ & $76.54_{\scriptscriptstyle\pm0.22}$ & +0.09 \\
\midrule
\emph{Average (6 activations)} & 76.47 & 75.74 & 76.51 & +0.77 \\
ReLU (ref) & $76.25_{\scriptscriptstyle\pm0.24}$ & n/a & n/a & n/a \\
\bottomrule
\end{tabular}
\end{table}

\textbf{Corruption benchmarks.} The public CIFAR-10-C and CIFAR-100-C files could not be downloaded in our environment, so we generate
both benchmarks from the respective test sets with the \texttt{imagecorruptions} package, which implements the corruptions of \citet{hendrycks2019benchmarking}:
13 of the 15 corruptions (glass blur and fog are omitted, as they do not run at $32{\times}32$ in this implementation), five severities,
and $2{,}000$ test images per corruption and severity, generated once and cached so that every model is evaluated on the same images. Mean corruption
accuracy (mCA) is the average over the $13\times5$ conditions. Absolute mCA values are therefore not directly comparable to numbers
computed on the public files, but all comparisons in this paper are made on the same generated sets.
\endgroup

\section{Reproduction of ``R\'enyi Sharpness: A Novel Sharpness That Strongly Correlates with Generalization''}
\label{app:repro}
Before changing the activation axis, we reproduce the base (SGD) configuration of \citet{renyi2026} as a setup
check. We follow their reported SGD training recipe for the ResNet-20 sharpness-aware-minimization setting
(their Table~1 and Appendix~J): SGD with momentum $0.9$, initial learning rate $0.1$ with cosine decay after a
$10$-epoch linear warm-up, weight decay $5\times10^{-4}$, $200$ epochs, batch size $128$, standard augmentation
(random crop with $4$-pixel padding, horizontal flip, and channel normalization), and no label smoothing.
Table~\ref{tab:repro} places their reported SGD configuration and test accuracy beside our reproduction. Our
accuracies match theirs within one standard error on both datasets (three seeds, ReLU),
confirming that the training setup is faithful before we vary the activation function. This is a configuration
check on the setup, not a new benchmark result.

\begin{table}[H]
\centering\small
\caption{Reproduction of the SGD base configuration of \citet{renyi2026} on ResNet-20. The configuration rows
follow their reported recipe; the accuracy rows report SGD test accuracy from Table~1 of \citet{renyi2026}
(average $\pm$ standard error over five runs) beside our reproduction (ReLU, three-seed mean $\pm$ standard error) under the same configuration.}
\label{tab:repro}
\begin{tabular}{lcc}
\toprule
 & \citet{renyi2026} & Ours (reproduction) \\
\midrule
\multicolumn{3}{l}{\emph{Base configuration (ResNet-20)}}\\
Optimizer              & SGD, momentum $0.9$            & SGD, momentum $0.9$ \\
Initial LR / schedule  & $0.1$, cosine, $10$-ep warm-up & $0.1$, cosine, $10$-ep warm-up \\
Weight decay           & $5\times10^{-4}$               & $5\times10^{-4}$ \\
Epochs / batch size    & $200$ / $128$                  & $200$ / $128$ \\
Augmentation           & crop(pad $4$)+flip+norm        & crop(pad $4$)+flip+norm \\
Label smoothing        & none                           & none \\
\midrule
\multicolumn{3}{l}{\emph{SGD test accuracy (\%)}}\\
CIFAR-10               & $92.68_{\pm0.25}$              & $92.68_{\pm0.11}$ \\
CIFAR-100              & $69.12_{\pm0.17}$              & $69.20_{\pm0.21}$ \\
\bottomrule
\end{tabular}
\end{table}

\section{Extended Conclusion}
\label{app:extended-conclusion}
\begingroup\ifrevhl\color{blue}\fi
Reducing the leak through the activation raises clean accuracy by up to $2.45$ points (SELU, Table~\ref{tab:leak-r18}),
and the input-Jacobian term raises CIFAR-100-C corruption accuracy by $3.25$ points over the base model (Table~\ref{tab:ablation}).
Rather than proposing another universal measure, our results position weight-space, input-space, and
activation-level geometry as complementary views whose usefulness depends on the source of model variation.
\endgroup

\end{document}